\documentclass[12pt]{article}

\usepackage{amsmath}
\usepackage{newtxtext,newtxmath}
\usepackage{graphicx}
\usepackage{xcolor}
\usepackage{float}
\usepackage{array}
\usepackage{multirow}
\usepackage{longtable}
\usepackage{booktabs}
\usepackage[most]{tcolorbox}

\usepackage[letterpaper,margin=1in]{geometry}

\renewenvironment{abstract}
	{\quotation}
	{\endquotation}

\date{}

\makeatletter
\renewcommand{\fnum@figure}{\textbf{Figure \thefigure}}
\renewcommand{\fnum@table}{\textbf{Table \thetable}}
\let\scienceoriginalmakecaption\@makecaption
\long\def\@makecaption#1#2{%
    \begingroup
    \def\sciencefiguretype{figure}%
    \ifx\@captype\sciencefiguretype
        \fontsize{7.5}{9}\selectfont
    \fi
    \scienceoriginalmakecaption{#1}{#2}%
    \endgroup
}
\makeatother

\ifdefined\ScienceSupplementOnly
  \usepackage{../scicite}
  \ExplSyntaxOn
  \ior_new:N \g_science_bib_aux_ior
  \ior_open:Nn \g_science_bib_aux_ior {../science_template.aux}
  \ior_map_inline:Nn \g_science_bib_aux_ior
    { \tl_if_head_eq_meaning:nNT {#1} \bibcite {#1} }
  \ior_close:N \g_science_bib_aux_ior
  \ExplSyntaxOff
\else
  \usepackage{scicite}
\fi

\usepackage{url}

\def\scititle{
	{Testable knowledge from past evaluations guides anomaly detector selection across processes}
}
\title{\bfseries \boldmath \scititle}

\newcommand{\sciauthorblock}{%
	Ziyang~Wang$^{1\dagger}$,
	Gengyuan~Xu$^{1\dagger}$,
	Haotian~Yang$^{1\dagger}$,
	Chongyang~Pan$^{1}$,
	Tianchi~Yuan$^{1}$,
	Chunhui~Zhao$^{1\ast}$\par
	\vspace{0.6em}
	{\small
	$^{1}$College of Control Science and Engineering, Zhejiang University, Hangzhou, China.\par
	$^{\ast}$Corresponding author. Email: chhzhao@zju.edu.cn\par
	$^{\dagger}$These authors contributed equally to this work.\par}
}
\author{\parbox{0.95\textwidth}{\centering\sciauthorblock}}

\begin{document}

\ifdefined\ScienceSupplementOnly
\else

% Insert the title and author list
\maketitle

% Abstract, in bold
% There are strict length limits, and not all formats have abstracts.
% Consult the journal instructions to authors for details.
% Do not cite any references in the abstract.
\begin{abstract} \bfseries \boldmath
{No single anomaly detector performs best across industrial processes, and rankings from past evaluations record which detector worked without indicating when it will work again.We show that past evaluations and the published literature can be converted into testable claims about which temporal patterns and relationships among variables favor particular detectors. Each claim is linked to its supporting evidence and the conditions under which it holds. On 213 cases from 16 industrial datasets, language model agents test these claims by evaluating at most five of 122 configurations per case, and revise them when measurements conflict. Experience accumulated across cases raised the top-five selection rate from 39.9\% to 54.5\% in all 10 folds, with a mean selection rank of 12.16, and the framework achieved the best mean rank among seven selectors on 50 nonindustrial cases without domain-specific knowledge. Detector-selection experience can thus be tested and revised, not merely stored.}
\end{abstract}

\newpage

% Science Advances uses an Introduction heading.
% Use the official template heading command without redefining its style.
\subsection*{INTRODUCTION}
\noindent
In industrial monitoring, health care, and environmental sensing,
the choice of an anomaly detector sets both the risk of a missed
anomaly and the rate of false alarms.
A detector that tracks individual sensor readings performs well
when a fault shifts signal magnitudes; one that models dependencies
among variables performs well when a fault leaves each variable
within its normal range but breaks their
relationships~\cite{Deng2021GDN,Zhu2025Fuzzy}.
Deep learning~\cite{LeCun2015DeepLearning} and time series foundation
models~\cite{Goswami2024MOMENT} have widened the pool of available
detectors~\cite{Song2023MEMTO,Lai2023Nominality,Wang2023Drift,Park2025Delving},
which differ in how they represent temporal
patterns~\cite{Shen2020THOC,Xu2022AnomalyTransformer,Li2025CrossAD}
and intervariable
dependence~\cite{Chen2025MixedTimeSeriesCausality,Wu2025CATCH}.
No detector is best across datasets~\cite{Liu2024TSBAD,mTSBench}.
The practical question is therefore not which detector is strongest,
but which properties of a time series make one detector preferable
to another, and whether that preference can be stated before the
case is measured.

Past evaluations are a natural starting point, but they record
outcomes rather than the conditions that explain them.
A ranking may show that slow feature analysis
(SFA)~\cite{Wiskott2002SFA} outperformed principal component
analysis (PCA)~\cite{Jackson1979PCA} across a set of cases.
It does not explain whether slowly varying correlations among
sensors accounted for this advantage or when the same ordering
will hold.
The hypothesis that SFA outperforms PCA when correlations among
sensors vary slowly makes this experience falsifiable.
A case in which PCA performs better under comparable conditions
would refute the hypothesis as stated and require a narrower
formulation.
Two properties of industrial data make such conditional claims
both necessary and transferable.
Operating conditions alter the relationships among
signals~\cite{Zhao2022NonstationaryProcessMonitoring,Li2024FedRef},
making it necessary to specify when a detector is expected
to perform well.
Similar temporal patterns recur across otherwise dissimilar
systems~\cite{Wu2023TimesNet}, allowing a claim supported by
repeated evaluations to transfer across systems that share
the same pattern despite differences in hardware.

Work on distribution shift~\cite{Koh2021WILDS,Zhou2022DomainGeneralization}
and meta-learning~\cite{Finn2017MAML,Hospedales2022MetaLearning}
has asked when experience transfers across tasks, including
time series forecasting~\cite{METAFORS}.
Automated methods use past evaluations to configure
algorithms~\cite{Feurer2015,Feurer2022}, to predict detector
performance from dataset
characteristics~\cite{MetaOD,IndustrialModelRecommendation},
or, when labels are unavailable, to rank detectors by surrogate
criteria~\cite{Goswami2023Unsupervised}.
What these methods deliver is a ranking.
A ranking, however accurate, leaves implicit the conditions
under which one detector should beat
another~\cite{RobustAlgorithmSelection2025}, and a mapping
from meta-features to scores has no place to store such a
condition, no way to test it on a new case, and no mechanism
for retracting it.
Language model agents supply exactly these operations by
running experiments~\cite{AutoMLAgent,Huang2024MLAgentBench},
revising a decision when feedback contradicts
it~\cite{Yao2023ReAct,Madaan2023SelfRefine,Shinn2023Reflexion},
and extracting reusable lessons from completed
tasks~\cite{Guo2024DSAgent,ExpeL2024}, and they have begun to
guide model selection for forecasting~\cite{Wang2026TimeAgent}.
Whether they can hold detector-selection knowledge in a form
that is stated, tested, and retracted has not been shown.

Here, we show that they can.
In our framework (Fig.~\ref{fig:method-framework}), agents turn
past evaluations and the published literature into claims of a
fixed form stating that under stated conditions on temporal
patterns and intervariable relationships, one model family is
expected to outperform another, and each claim carries the
evidence that supports it, traceable through a three-layer
knowledge base to the passage or the case it came from.
Given a new series, agents retrieve the claims whose conditions
match, test their predictions by evaluating candidates on that
series, and revise the conditions, the recommendation, or both
when the measurements disagree.
Selection and revision therefore occupy one loop in which the
case is decided and what the case taught is written back into
the same knowledge that will be retrieved next time.

We evaluated the framework on 213 cases from 16 industrial
datasets, and tested its transfer on 50 cases drawn from
domains outside the knowledge base.
Every selector drew from the same catalog of 122 configurations,
could evaluate at most five per case, and was scored on held-out
test data.
The study makes three points, in ascending order of what they
demand of the knowledge.

\begin{enumerate}
	\renewcommand{\labelenumi}{\arabic{enumi})}
	
	\item Claims about applicability guide selection on a new series.
	Agents outperformed the best fixed detector in all 10 folds
	and reached a mean selection rank of 12.16 among the 122
	configurations, against 26.53 for the strongest competing
	selector.
	
	\item Experience rewrites the knowledge, and the rewrite is
	measurable.
	Under a fixed budget, integrating case experience raised the
	top-five selection rate from 39.9\% to 54.5\%, with gains
	in all 10 folds.
	
	\item The knowledge travels beyond the domains it was built from.
	Without domain-specific updates, the framework achieved the
	best mean rank and the highest mean AUROC among seven selectors
	on the nonindustrial cases; a paired comparison of two industrial
	datasets indicates that cross-domain experience compensates
	for missing literature, most visibly where coverage is thin.
	
\end{enumerate}

%%%%%%%%%%%%%%%% RESULTS %%%%%%%%%%%%%%%

\subsection*{RESULTS}

\begin{figure}[p]
    \centering
    % Panel letters render at 11 pt at the manuscript text width, matching Figs. 2--5.
    \includegraphics[width=\textwidth,trim=15.00bp 649.72bp 420.52bp 17.00bp,clip]{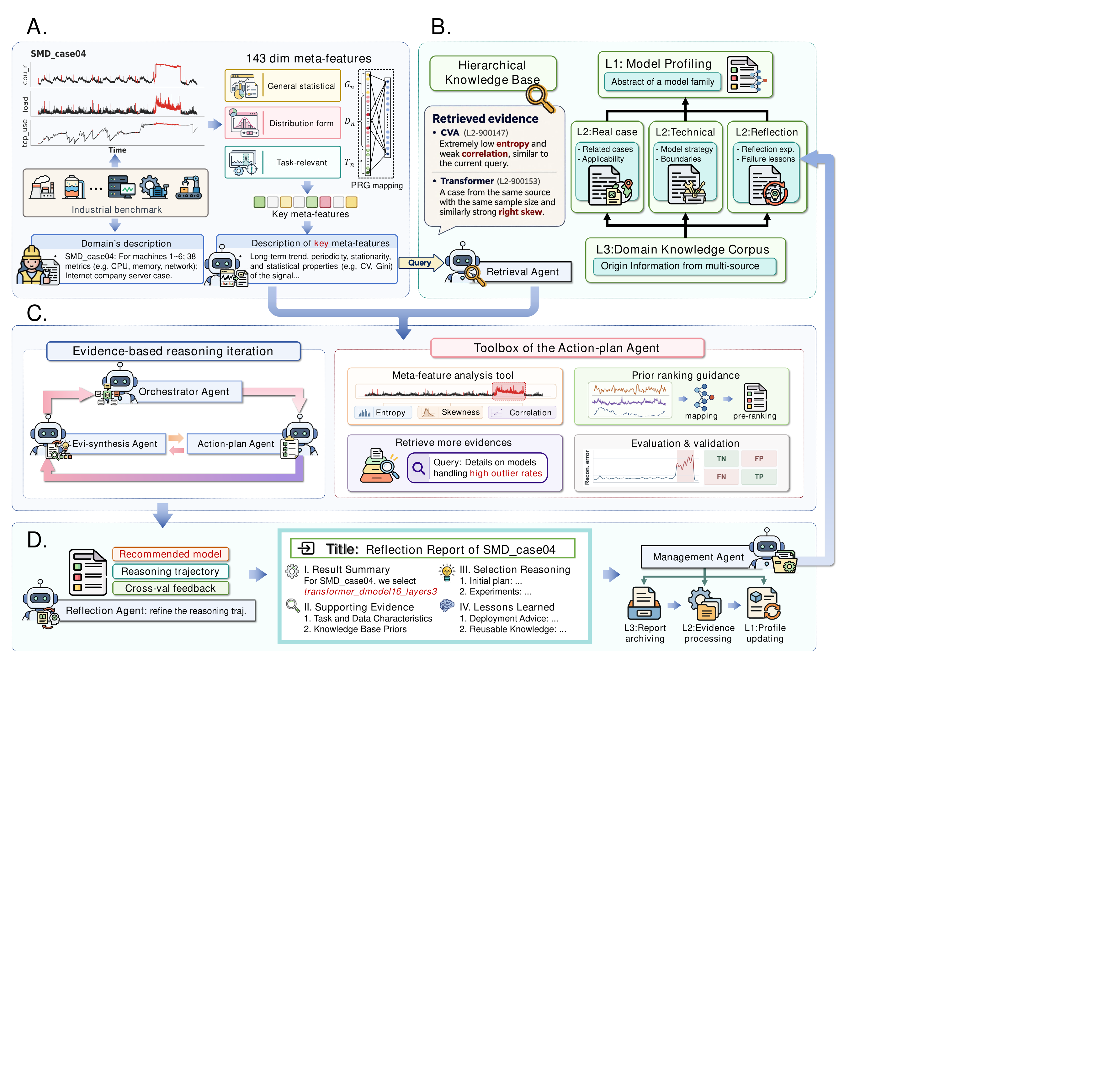}
    \caption{{\textbf{Overview of the framework.}
        \textbf{A. Meta-feature extraction and semantic transformation.} Feature2Semantic Agent extracts 143 meta-features from multivariate time series across 3 dimensions. A prior mapping network identifies key features associated with model performance, which are further translated into LLM-friendly semantic descriptions.
        \textbf{B. Evidence retrieval and hierarchical knowledge base.} Retrieval Agent retrieves relevant evidence based on the user query and semantic descriptions from a 3-layer knowledge base.
        \textbf{C. Evidence-based iterative reasoning.} Orchestrator, Evi-synthesis, and Action-plan Agents collaborate to iteratively optimize model selection by coordinating four categories of tools: meta-feature analysis, prior ranking guidance, evaluation \& validation, and RAG.
        \textbf{D. Knowledge reflection and management.} Reflection Agent generates structured reports documenting selection results and key lessons. Management Agent archives and consolidates these insights into the knowledge base, enabling continuous knowledge evolution and maintenance.}}
    \label{fig:method-framework}
\end{figure}

\subsubsection*{{Overview of the framework}}

Figure~\ref{fig:method-framework} shows the overall design of our method, a multi-agent framework in which agents collaborate to select models for time series anomaly detection.

The framework first extracts meta-features from the target time series and converts them into semantic descriptions. {The Feature2Semantic Agent describes the time series characteristics that are most informative for predicting detector performance (Fig.~\ref{fig:method-framework}A).} These descriptions and the task description guide the Retrieval Agent in finding relevant evidence. The knowledge base links model profiles and case-derived knowledge to original sources so that retrieved conclusions can be traced to their supporting evidence. {These sources include research articles, monographs, and reflection reports from completed cases (Fig.~\ref{fig:method-framework}B).}

{The prior ranking and retrieved evidence inform the first choice. Within each case, the agents use the result of each evaluation to decide what to test next (Fig.~\ref{fig:method-framework}C).} The Orchestrator Agent coordinates the process by managing resource use, recording the reasoning trajectory, and executing tool calls. {The Evi-synthesis Agent compares measured performance with the evidence supporting the current choice. The Action-plan Agent then decides whether to analyze data meta-features, consult the prior ranking, retrieve further evidence, or evaluate another configuration. The agents evaluate candidates using the area under the receiver operating characteristic curve (AUROC) on the development set and {return the highest-scoring configuration.}}

After iterative reasoning is complete, the Reflection Agent summarizes the decision process in a report that includes the selection outcome, supporting evidence, the reasoning behind model selection, and lessons learned {(Fig.~\ref{fig:method-framework}D)}. The original reports are archived in Layer 3 (L3), and the lessons extracted from them are incorporated into Layer 2 (L2). {The Management Agent assesses whether the available evidence warrants an update to a model profile in Layer 1 (L1). Each update links a recommendation to the conditions that support it so that the agents can check whether those conditions hold in later cases.}

\subsubsection*{Detector per{formance varies across cases}}

We evaluated 22 anomaly detection methods comprising 122 configurations on 213 cases from 16 datasets. {The datasets covered six industrial application categories (Fig.~\ref{fig:model-bank-comparison}D). Nine methods ranked first on at least one dataset. Crossformer~\cite{Zhang2023Crossformer} and KNN~\cite{Ramaswamy2000KNN} each ranked first on three datasets (Fig.~\ref{fig:model-bank-comparison}A). Even among server monitoring datasets, the relative rankings of two detectors reversed. KNN ranked first on PSM, whereas KMeansAD~\cite{Liu2024TSBAD} ranked first on SMD. Thus, the application category alone was insufficient to identify the best-performing detector.}

{The potential gain from selecting the best detector also varied across cases.} For each task, we calculated the difference between the highest and median F1 scores. The median gap exceeded 0.500 on both ThermalPlantC and PSM, and several other datasets showed a wide spread of gaps (Fig.~\ref{fig:model-bank-comparison}C). {The corresponding medians were close to zero on TEP and SKAB.}

We used 10-fold cross-validation on 213 industrial cases to compare our method with the best-performing fixed detector. Case-derived knowledge for each held-out fold came from the other nine folds. Cases from the same data source could occur in different folds. Our method outperformed the fixed baseline in every fold, with AUROC gains of 0.024--0.086 and improvements of 11.5--40.0 positions in mean rank among the 122 candidate configurations (Fig.~\ref{fig:model-bank-comparison}F). Both improvements were statistically significant in all 10 folds. In each fold, the mean percentile rank of the selected configurations was in the top 20\%, and the selected configuration ranked in the top 10\% for most cases (Fig.~\ref{fig:model-bank-comparison}E).

Across all 213 cases, the selected configurations represented 20 detection methods (Fig.~\ref{fig:model-bank-comparison}B). PCA~\cite{Jackson1979PCA} was selected most frequently, accounting for 15.0\% of cases. The four most frequently selected methods accounted for 48.8\% of cases, and the other 16 methods accounted for the rest.

\begin{figure}[p]
    % Use the top page whitespace to fit the full-width image and caption.
    \vspace*{-20pt}
    \centering
    % Trim only the unused white margins of the supplied PDF.
    \includegraphics[width=\textwidth,trim=15.00bp 309.72bp 120.52bp 117.00bp,clip]{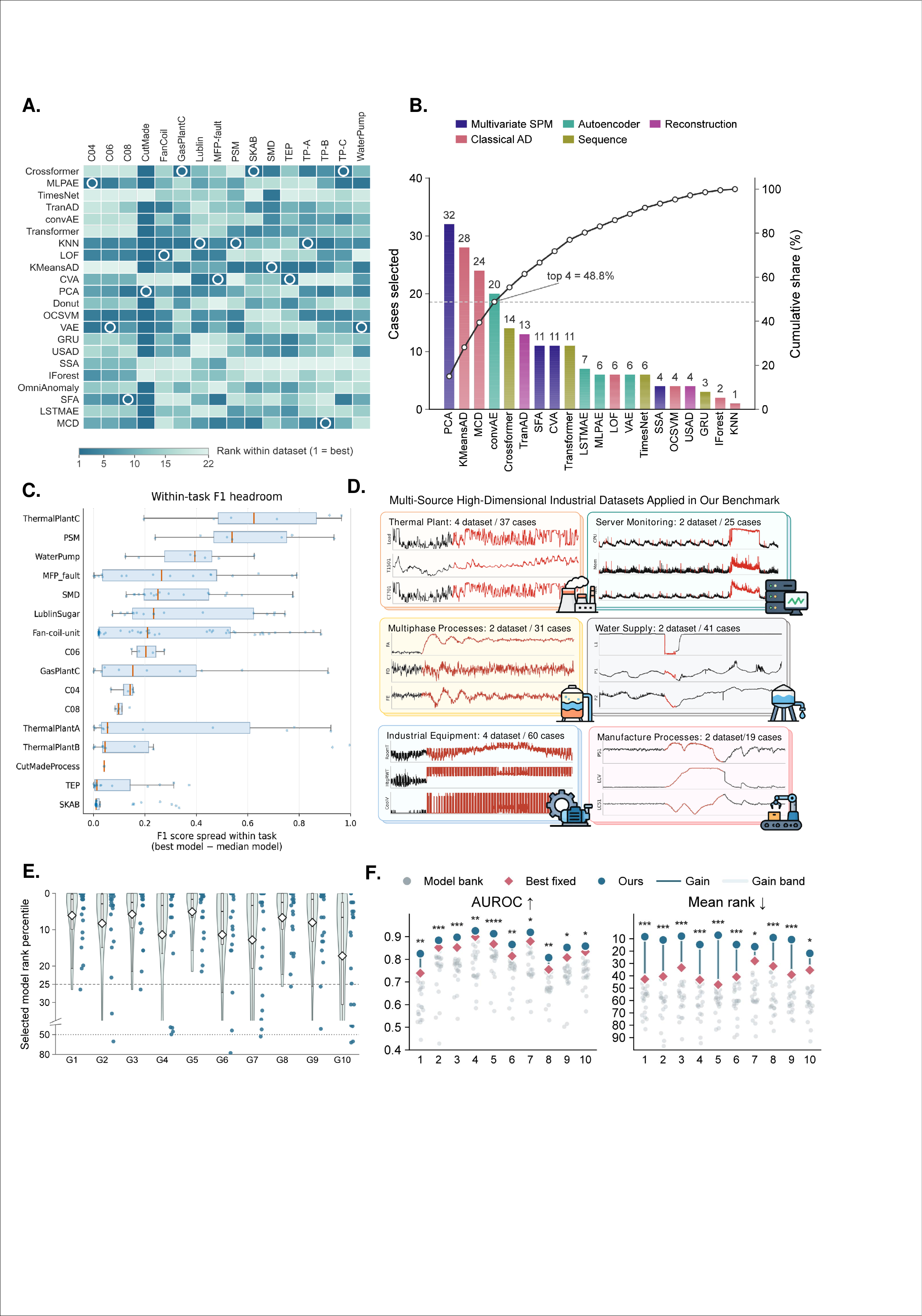}
    \begingroup
    \linespread{1}\selectfont
    \setlength{\abovecaptionskip}{0pt}
    \caption{\textbf{Performance heterogeneity and the benefits of adaptive model selection. (A)} Performance ranks of the detection methods across 16 datasets, aggregated across cases and configurations. The color scale ranges from rank 1 (dark blue, best) to rank 22 (light cyan, worst). White circles mark the best method on each dataset. \textbf{(B)} Distribution of the detection methods selected by our method across 213 cases. Bar height indicates the number of times a method was selected, color indicates the method family, and the line shows the cumulative share of cases. \textbf{(C)} Differences between the highest and median F1 scores within each task, grouped by dataset. {Blue dots represent individual tasks, and orange lines show the median gap within each dataset.} \textbf{(D)} Distribution of datasets and cases across six industrial application categories, with representative time series. \textbf{(E)} Percentile rank distributions of the selected configurations across 10 validation folds. Dots represent individual cases, and diamonds indicate fold means. {Violin plots show the rank distributions. Lower percentile ranks indicate better selections.} \textbf{(F)} Comparison of AUROC and mean rank between our method and the best fixed detector for each metric across 10 validation folds. Gray dots represent candidate configurations, red diamonds represent the best fixed detector, and blue circles represent our method. {Connecting lines show the differences between our method and the fixed detector. Asterisks indicate statistically significant differences.}}
    \label{fig:model-bank-comparison}
    \endgroup
\end{figure}

\subsubsection*{{Comparison with other model selection baselines}}

{We next examined whether the way candidates were chosen affected the outcome under a common evaluation budget.} We compared seven model selection methods on the same 213 industrial cases. Each method drew candidates from the same library of 122 configurations, evaluated up to five per case, and returned the evaluated configuration with the highest development-set AUROC. We then measured that configuration's rank, AUROC, and F1 score on the final test set. {A rank of 1 indicates that the configuration achieved the highest test-set AUROC for that case.}

The four meta-learning baselines ranked the full library and evaluated the five highest-ranked configurations in a single pass. CBF~\cite{Kim2006ContentBased} used model-specific task profiles, Meta-kNN~\cite{GiraudCarrier2005DMA} used model performance on similar tasks, Meta-Regressor~\cite{Leyva2014MetaInstanceSelection} fitted a separate regression model for each configuration, and IndMRec~\cite{IndustrialModelRecommendation} combined meta-features with embeddings of task descriptions. Our group developed IndMRec in earlier work and included it here as a baseline from the same line of research. {Our method also uses BLS-RecMap from that study to generate initial recommendations and mitigate the cold-start problem.} Prompt-only recommends five configurations in a single request using meta-features and a segment of the training time series. TimeCopilot~\cite{TimeCopilot} revises its recommendations in response to evaluation feedback. Our method selects candidates sequentially using the prior ranking, retrieved knowledge, and evaluation feedback. The six baselines are described in section S9 of the Supplementary Materials.

Across the 213 industrial cases, our method achieved a mean rank of 12.16 (Fig.~\ref{fig:baseline-comparison}A and B). IndMRec and TimeCopilot had the best mean ranks among the meta-learning and large language model baselines, respectively, at 27.09 and 26.53. Compared with IndMRec, our method improved the mean rank by 14.92 positions (95\% confidence interval, 10.97--19.12, one-sided Wilcoxon signed-rank \(P = 1.07 \times 10^{-8}\)). Compared with TimeCopilot, it improved the mean rank by 14.37 positions (95\% confidence interval, 10.61--18.18, one-sided Wilcoxon signed-rank \(P = 2.84 \times 10^{-12}\)). Case-paired tests showed that our method significantly outperformed all six baselines in rank (section S9.7 and table~\ref{tab:baseline-paired-ranks}). {Our method selected the top-ranked configuration in 29.1\% of cases and a configuration ranked in the top five in 54.5\% of cases (Fig.~\ref{fig:baseline-comparison}B).}

\begin{figure}[htbp]
    \centering
    % Trim only the unused white margins of the supplied PDF.
    \includegraphics[width=\textwidth,height=0.80\textheight,keepaspectratio,trim=52.00bp 572.72bp 101.52bp 23.00bp,clip]{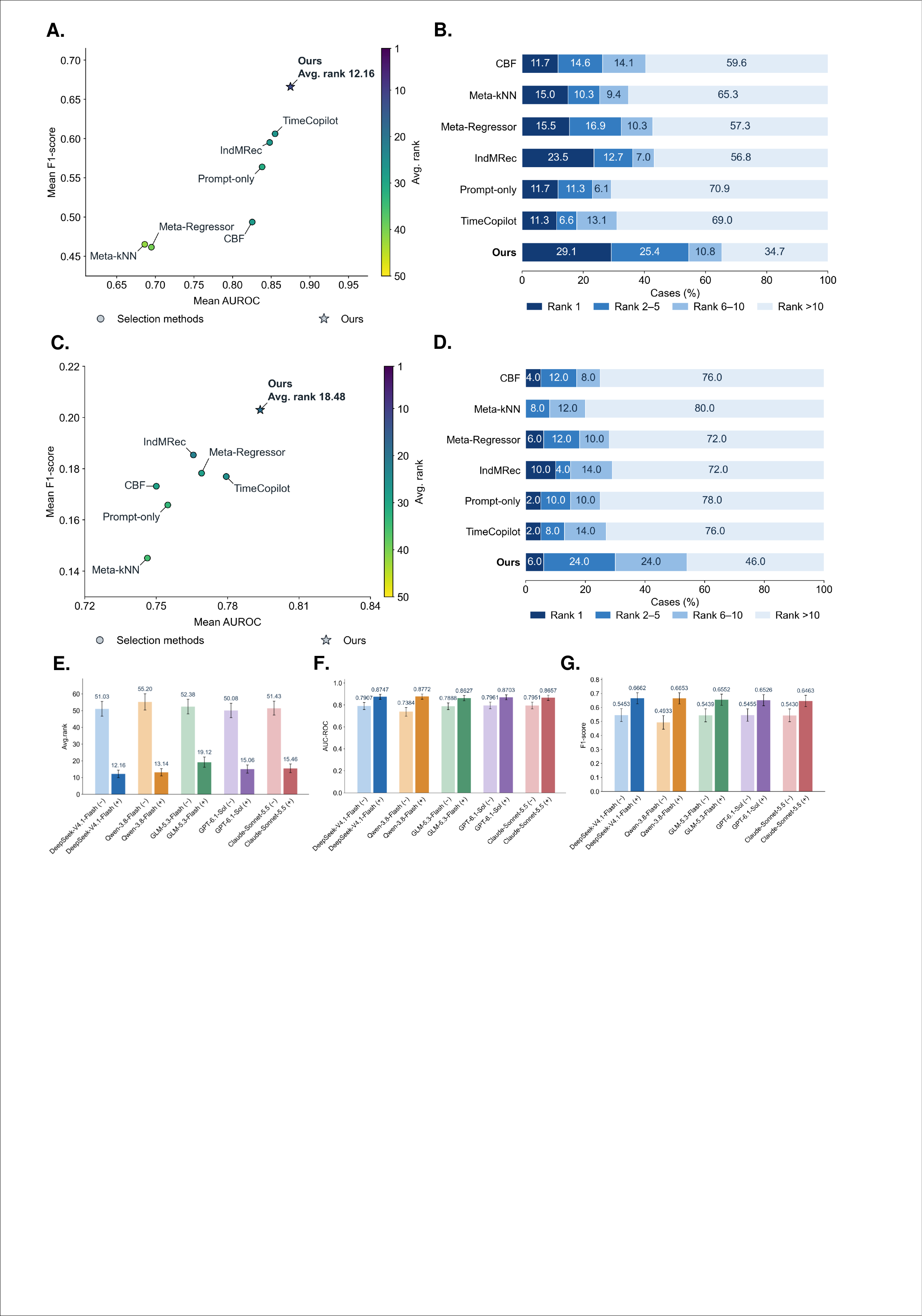}
    \caption{\textbf{Comparison of our method with existing model selection methods. (A and B)} Performance comparison and rank distributions of the selected configurations for industrial anomaly detection cases (\(n = 213\)). \textbf{(C and D)} Performance comparison and rank distributions of the selected configurations for out-of-domain cases (\(n = 50\)). \textbf{(E to G)} Comparison of mean rank, AUROC, and F1 score between our method and Prompt-only on five language model backbones. Bar heights are means across the 213 industrial cases, and error bars show approximate 95\% confidence intervals for the corresponding means.}
    \label{fig:baseline-comparison}
\end{figure}

\subsubsection*{{Model selection performance is consistent across language model backbones}}

{To test whether the advantage of our method over a single set of recommendations depended on the language model, we compared our method with Prompt-only on the same 213 industrial cases. We repeated the comparison with five backbones.} These were DeepSeek V4.1 Flash, Qwen 3.8 Flash, GLM 5.3 Flash, GPT-6.1 Sol, and Claude Sonnet 5.5.

Our method outperformed Prompt-only with every backbone. It achieved a mean rank 33--42 positions better, along with higher AUROC and F1 scores. Figure~\ref{fig:baseline-comparison}E--G shows the comparisons for mean rank, AUROC, and F1 score, respectively. All 15 paired comparisons across the five backbones and three metrics favored our method.

\subsubsection*{{Performance on a nonindustrial benchmark beyond knowledge-base coverage}}

We further evaluated cross-domain transfer on a benchmark drawn from domains outside the coverage of the knowledge base. It comprised 50 time series anomaly detection cases spanning healthcare, human activity, environmental monitoring, energy, and other domains. {To assess cross-domain generalization and the role of domain-specific prior knowledge, we used the existing knowledge base in these experiments and evaluated performance without adapting it to the target domains.}

{On the nonindustrial cases, our method achieved the highest mean AUROC (0.794) and the best mean rank (18.48) among the seven selectors. The framework thus retained its performance advantage in domains beyond the coverage of the knowledge base. This advantage may be partly due to general knowledge in the knowledge base, including how data characteristics relate to detector suitability and how to choose model parameters. Such knowledge gives the agents a basis for screening candidates across domains and helps them use their limited evaluation budget on configurations supported by available evidence, which may help explain our results on this benchmark.}

{Without additional knowledge specific to the target domains, our method achieved a mean rank of 18.48 on the nonindustrial benchmark, 6.32 positions worse than on the industrial benchmark. R@5 was also lower at 30.0\%, a gap of 24.5 percentage points. This result suggests that domain knowledge helps the agents judge which detectors are better suited to the task at hand. Continued accumulation of target-domain knowledge and case experience through knowledge evolution may further improve the accuracy of later selections.}

{F1 scores were low for all selectors on the nonindustrial benchmark. The current thresholding strategy is poorly suited to datasets with very few anomalous time points. Most time points are normal, and under pointwise labeling even a small number of isolated false alarms can substantially affect the F1 score.}

\begin{figure}[htbp]
    \centering
    % Trim only the unused white margins of the supplied PDF.
    \includegraphics[width=\textwidth,height=0.86\textheight,keepaspectratio,trim=15.00bp 323.72bp 102.52bp 116.00bp,clip]{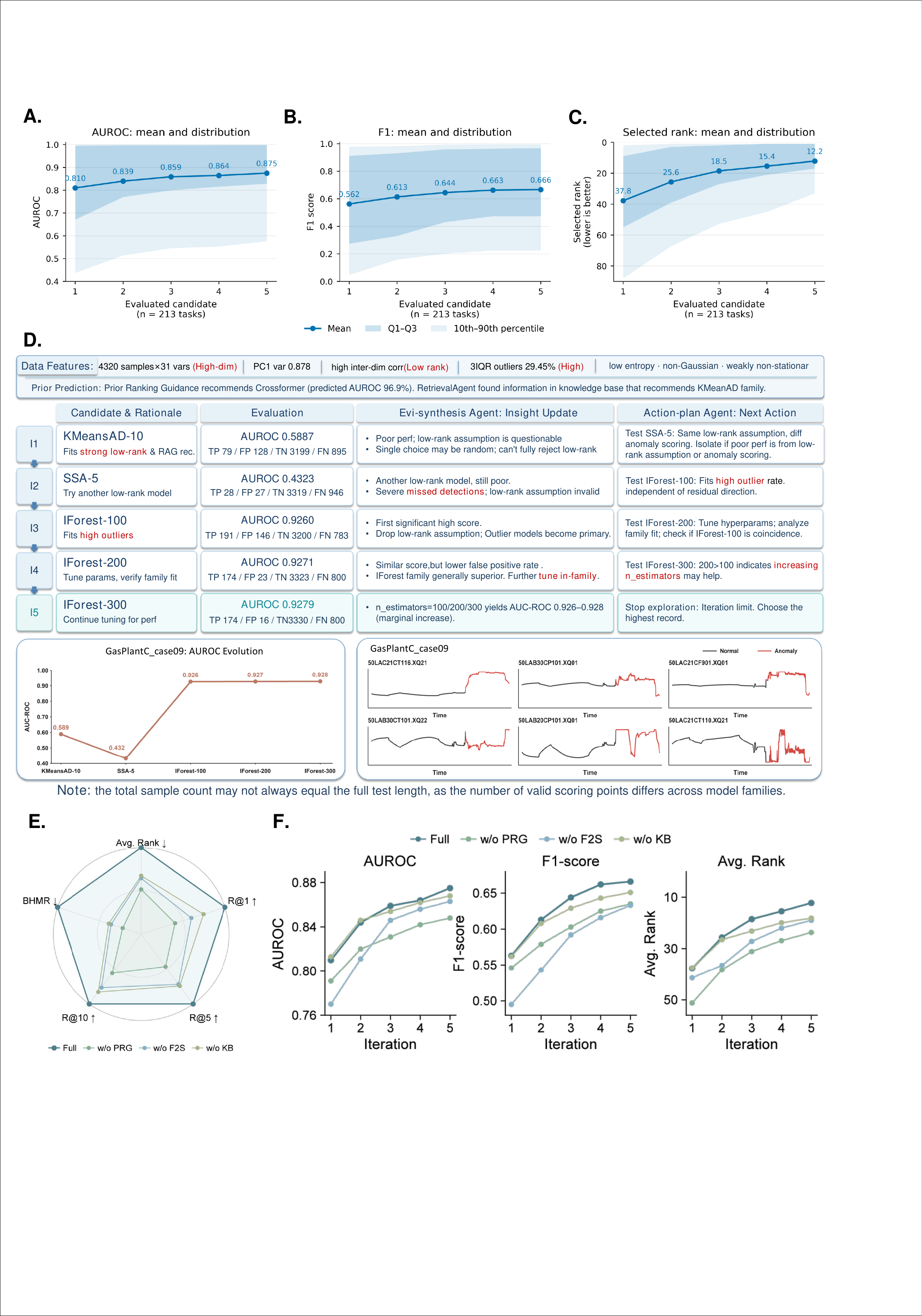}
    \caption{\textbf{Ablation analysis and iterative reasoning. (A to C)} AUROC, F1 score, and mean rank of the selected configurations over five iterations, respectively. Lines show means, dark bands show interquartile ranges, and light bands show the 10th to 90th percentile ranges. \textbf{(D)} Evidence-guided iterative reasoning in GasPlantC\_case09, including candidate evaluation, evidence synthesis, action planning, and changes in performance. \textbf{(E)} Normalized performance of the ablated variants across five metrics. {Higher radial values indicate better performance. Arrows indicate the preferred direction of each metric before normalization. After BHMR is transformed, higher scores indicate fewer selections from the bottom half of the candidate library.} \textbf{(F)} AUROC, F1 score, and mean rank trajectories over five iterations for the full framework and the ablated variants.}
    \label{fig:iterative-reasoning}
\end{figure}

\subsubsection*{{Agents test and revise judgments of detector applicability}}

A single recommendation from our method may be unreliable because the initial task description provides limited information, the candidate space is large, and differences between model families can be subtle. We therefore use an iterative reasoning framework that calls numerical analysis or knowledge retrieval tools over multiple rounds. It gathers different kinds of evidence and incorporates feedback from earlier evaluations to improve the accuracy, stability, and interpretability of model selection.

We compared model selection performance over one to five rounds of reasoning (Fig.~\ref{fig:iterative-reasoning}A--C). Overall, the performance of the selected configurations improved with each additional round. The mean rank improved by 12.12 positions from the first to the second round and by 3.24 positions from the fourth to the fifth round. {Gains diminished over the five rounds tested.}

Figure~\ref{fig:iterative-reasoning}D shows how the agents tested an initial judgment about detector applicability on GasPlantC\_case09. The strong correlations among variables suggested that detectors exploiting low-rank structure would perform well. The poor performance of KMeansAD and SSA challenged this expectation and prompted the agents to explore other detector families. Once the framework identified a well-performing family, the search shifted to configurations within that family. This process illustrates how feedback from evaluations within a single model selection task can prompt the agents to reassess detector suitability and shift from exploring model families to refining configurations within a family.

\subsubsection*{{Framework components contribute at different stages of reasoning}}

{To distinguish which information guided the initial choice and which supported later revisions, we ran ablation experiments that separately removed prior ranking guidance, Feature2Semantic, or the knowledge base.} Removing any one component reduced performance across all five metrics (Fig.~\ref{fig:iterative-reasoning}E). {R@1, R@5, and R@10 denote the proportions of cases in which the selected configuration ranked first, in the top five, and in the top ten, respectively.} The bottom-half mis-selection rate (BHMR) is the proportion of cases in which the selected configuration ranked in the bottom half of the candidate library. In the radar plot in Fig.~\ref{fig:iterative-reasoning}E, we transformed BHMR so that higher scores indicate better performance and then normalized the scores against the full framework.

{As shown in Fig.~\ref{fig:iterative-reasoning}E, each of the three variants lacking prior ranking guidance, Feature2Semantic, or the knowledge base performed worse than the full framework on all five model selection metrics. These results show that all three components contributed to the performance of the full framework.}

Feature2Semantic (F2S) organizes numerical meta-features into a natural-language data profile that the large language model can interpret. Removing this component affects how the agents understand the task. In the ablation experiment in Fig.~\ref{fig:iterative-reasoning}F, removing F2S worsened the first-round mean rank from 37.73 to 47.41 and reduced AUROC from 0.810 to 0.770.

The trajectories in Fig.~\ref{fig:iterative-reasoning}F show how the components contributed to initial selection and later refinement. Removing prior ranking guidance worsened the first-round mean rank from 37.73 to 51.22. Removing the knowledge base had little effect on first-round mean rank, which was 37.73 for the full framework and 37.59 for the ablated variant. The gap between the two settings generally widened over successive rounds. By round five, the mean ranks were 23.70 without prior ranking guidance, 18.13 without the knowledge base, and 12.21 for the full framework. {Before evaluation results are available for the current case, the prior ranking guides the first choice and helps mitigate the cold-start problem. As iterative reasoning progresses, high-quality domain knowledge becomes increasingly important for guiding the ongoing search for candidate configurations.}

\begin{figure}[htbp]
    \centering
    % Trim only the unused white margins of the supplied PDF.
    \includegraphics[width=\textwidth,height=0.9\textheight,keepaspectratio,trim=16.00bp 309.00bp 99.00bp 16.00bp,clip]{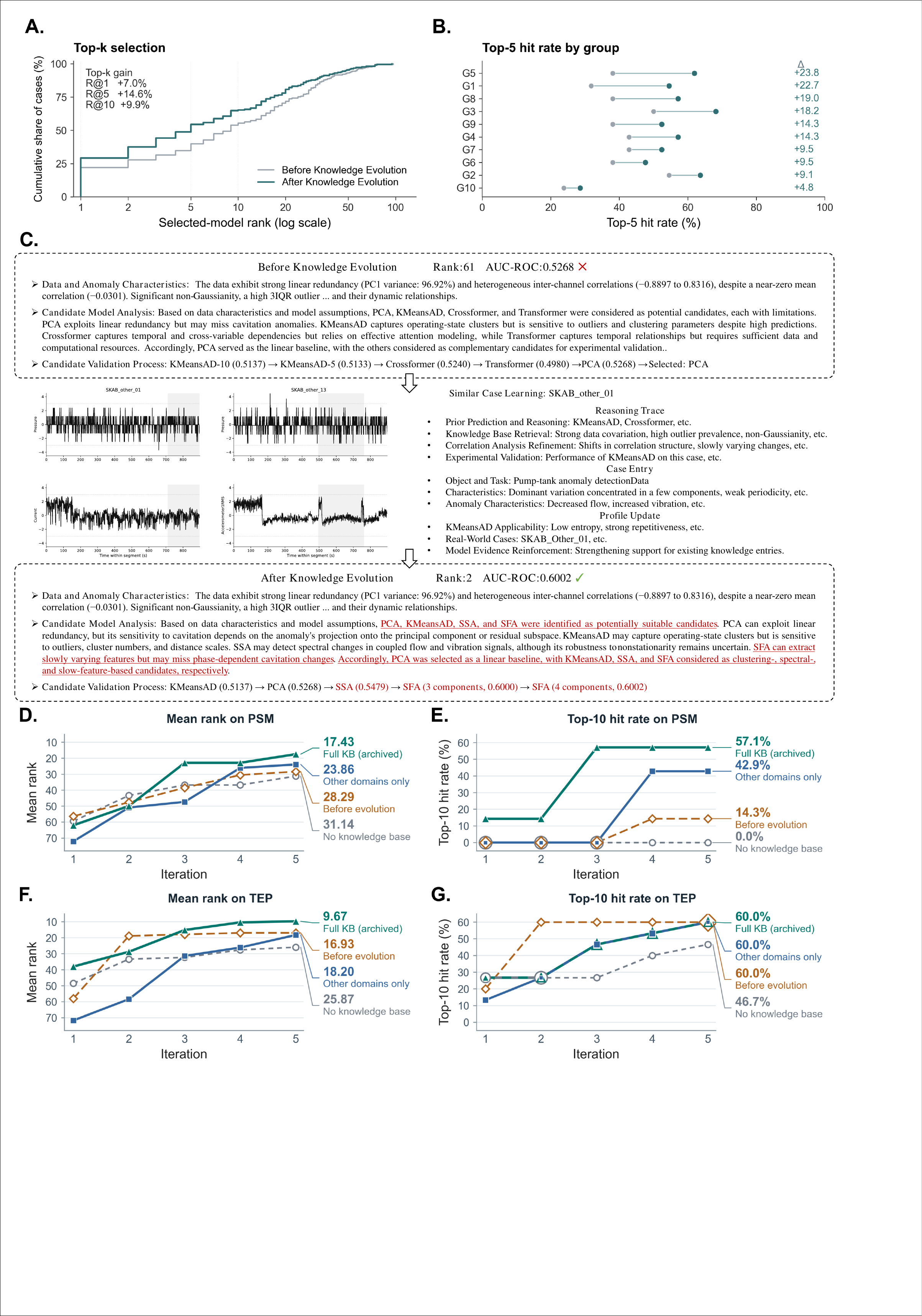}
    \caption{\textbf{Cross-task knowledge evolution refines later selections.} \textbf{(A)} Cumulative distribution of selected-model ranks before (gray) and after (teal) integrating case experience. \textbf{(B)} R@5 improved in all 10 folds, rising from 39.9\% to 54.5\% overall (+14.6 percentage points). \textbf{(C)} Case example showing how experience updates model profiles and guides later selection. {\textbf{(D and E)} Mean rank and top-10 hit rate on PSM across five rounds under four knowledge-base settings. \textbf{(F and G)} Corresponding results on TEP.}}
    \label{fig:knowledge-evolution}
\end{figure}

\subsubsection*{{Knowledge evolution refines later selections}}

{Our knowledge base contains published material as well as case records and reflection reports from previous model selection tasks. To assess the contribution of the case records, we incorporated experience from completed cases into the existing knowledge base and compared selection performance before and after integration (Fig.~\ref{fig:knowledge-evolution}A and B).} Both versions selected candidates from a library of 122 configurations and evaluated up to five per case. Across 213 held-out cases from 16 industrial datasets, incorporating experience from the other nine folds improved the mean rank of the selected configurations from 15.82 to 12.16, a 23.1\% reduction in the rank value.

{R@1 increased by 7.0 percentage points and R@10 by 9.9 percentage points (Fig.~\ref{fig:knowledge-evolution}A). R@5 increased from 39.9\% to 54.5\%, a gain of 14.6 percentage points. R@5 improved in all 10 held-out folds, with gains of 4.8--23.8 percentage points (Fig.~\ref{fig:knowledge-evolution}B).}

{A separate comparison on SKAB\_other\_13 illustrates how evidence from another case changed the search (Fig.~\ref{fig:knowledge-evolution}C). Before the knowledge update, both the prior ranking and the retrieved evidence favored KMeansAD~{\cite{Liu2024TSBAD}}. The agents evaluated KMeansAD, Crossformer~{\cite{Zhang2023Crossformer}}, Transformer~{\cite{Vaswani2017Attention}}, and PCA. PCA achieved the highest AUROC among the five evaluated configurations and was selected (Fig.~\ref{fig:negative}).}

{The report from SKAB\_other\_01 directed the agents' attention to slowly varying correlations between sensor signals. Using the updated case records and model profiles, the agents included stationary subspace analysis (SSA)~\cite{VonBunau2009SSA} and slow feature analysis (SFA)~\cite{Wiskott2002SFA} among the five candidate configurations evaluated on SKAB\_other\_13. The SFA configuration with four components outperformed PCA and achieved the highest AUROC among the five configurations.} After knowledge evolution, AUROC increased from 0.5268 to 0.6002, and the selected configuration improved from 61st to 2nd among the 122 candidates.

{The experience reused across the two SKAB cases concerned how different sensor signals varied together. This observation prompted the agents to explore a different set of detectors and evaluate their suitability on the new case. Across the industrial benchmark, integrating case experience in this way improved the mean rank of the selected configurations and increased the proportion of cases with a top-five selection in every held-out fold.}

\subsubsection*{{Scope of experience transfer in knowledge evolution}}

{To assess the transferability of experience distilled from case reflections, we tracked five rounds of model selection on PSM and the Tennessee Eastman process (TEP) dataset (Fig.~\ref{fig:knowledge-evolution}D--G). We compared four knowledge base settings. The first used no knowledge base. The second used only knowledge drawn from research articles and monographs. The third supplemented the literature-based knowledge base with case experience from outside the target dataset's industrial application category, excluding server operation monitoring cases for PSM and chemical and multiphase flow cases for TEP. The fourth used the full knowledge base, which included case reflections from all domains except for the case being evaluated.}

{The full knowledge base achieved the best mean rank on both datasets, providing further evidence that knowledge evolution can improve model selection.}

{Our results indicate that the benefit of experience from other domains depends on how much information it adds beyond what is already available for the target task. On PSM, adding experience from other domains yielded worse mean ranks than the literature-only setting in the first three rounds and overtook it in the fourth. By the end of the fifth round, the top-10 hit rate had increased from 14.3\% to 42.9\%. This shows that experience from other domains can help the agents identify more suitable detectors in later rounds. On TEP, the literature-only setting reached a top-10 hit rate of 60.0\% in round two. The setting with experience from other domains reached the same rate in round five and finished with a slightly worse mean rank.}

{Differences in literature coverage between the two datasets offer a possible explanation. Literature-derived entries relevant to TEP accounted for 7.63\% of all entries in the knowledge base, compared with 0.51\% for PSM. Where literature coverage was sparse, as on PSM, experience from other domains may have supplied additional evidence for screening detectors. On TEP, which had broader literature coverage, the literature alone guided early selection of highly ranked configurations, and adding experience from other domains yielded no additional top-10 hits over five rounds. This comparison suggests that the scope of case experience transfer is related to the existing knowledge coverage for the target task. Cases from other domains may provide a useful supplement when relevant knowledge is sparse, with smaller gains when existing knowledge suffices for initial screening.}

%%%%%%%%%%%%%%%% DISCUSSION %%%%%%%%%%%%%%%

\subsection*{DISCUSSION}
Our results show that past evaluations and the published literature can yield testable claims about which temporal patterns and relationships among variables favor particular anomaly detectors. These claims guide detector selection across processes and can be revised as evidence accumulates. The framework integrates four key components: time-series feature-to-semantics conversion, a hierarchical domain knowledge base, within-task iterative reasoning, and cross-task contextual memory evolution. {On the industrial benchmark, our method achieved the best average rank, AUROC, and F1 among the selectors compared.} {The gains over Prompt-only persisted across the five tested combinations of backbone and decoding settings.} On the nonindustrial benchmark, our method achieved the best mean rank and the highest mean AUROC among seven selectors without domain-specific updates. {The dataset and model banks developed in this study provide a common benchmark for industrial time-series anomaly detection, and we plan to release both for reuse.}

{Our method uses the long-context comprehension, information integration, and reasoning capabilities of large language models to combine complementary sources of evidence during model selection. Within a task, the agents use candidate evaluation results to decide what additional evidence to seek and revise their judgments about which detectors suit the case (Fig.~\ref{fig:iterative-reasoning}D). Across tasks, the framework consolidates lessons from completed cases in a hierarchical knowledge base that also incorporates knowledge from research articles and monographs. The knowledge base records the conditions under which detectors performed well and the evidence supporting those judgments. When a new case meets the stated conditions, the agents test the prediction by evaluating candidate detectors. If the measurements challenge the prediction, the agents can revise the applicability conditions, the recommendation, or both for subsequent cases (Fig.~\ref{fig:knowledge-evolution}).}

{Our method was developed for model selection in industrial time series anomaly detection, and the framework can be adapted to other domains and tasks. The experiments show that our method can support model selection across domains even when domain-specific knowledge is limited. Adding knowledge about a target domain to the hierarchical knowledge base can help the framework characterize that domain and assess which models are suitable for it. Adapting the prompts could extend the framework to other tasks, such as time series forecasting. Over the longer term, the framework could support systematic model asset management. Profiling the capabilities of existing models, classifying them hierarchically, and analyzing redundancy could link model capabilities to application scenarios and configuration characteristics, providing a basis for organizing, maintaining, and reusing model assets.}

{Despite these promising results, several limitations remain open for further investigation. First, future work could further expand the model bank and knowledge base through automated model discovery and fine-grained capability profiling. Second, data characterization could be extended to capture other operational and temporal characteristics, enabling more context-sensitive model selection that better aligns with practical industrial application requirements. Finally, the evaluation mechanism could incorporate multiple practical criteria, such as computational efficiency, detection latency, and robustness, to better reflect the requirements of industrial deployment.}

%%%%%%%%%%%%%%%% MATERIALS AND METHODS %%%%%%%%%%%%%%%
\subsection*{MATERIALS AND METHODS}
% User-supplied manuscript text; Supplementary Methods is a literal callout
% until the supplementary document is provided.

\subsubsection*{Dataset bank \& candidate models}

To rigorously evaluate our model selection method, we construct a unified benchmark for industrial multivariate time series anomaly detection. 
It comprises 16 industrial datasets and 213 labeled cases. It covers six industrial domains: thermal power generation
(37 cases), server operation monitoring (25 cases), chemical and multiphase flow processes
(31 cases), water supply systems and pump–tank testbeds (41 cases), industrial equipment (60 cases), and
manufacturing processes (19 cases). The data are collected from diverse sources, including
real-world operations, controlled experiments, and simulations. They exhibit substantial
heterogeneity in equipment types, operating conditions, sampling scales, and anomaly mechanisms.

To ensure comprehensive evaluation, the benchmark covers a broad range of temporal scales,
variable dimensions, and anomaly patterns. The number of effective variables ranges from 8 to 374,
sampling intervals span from 1~s to 10~min, and the observation duration of individual cases ranges
from 9.3~min to 219~d. The benchmark also includes diverse anomaly patterns, such as sparse point anomalies, short-lived bursts,
long-duration interval anomalies, and recovery processes. This diversity enables systematic evaluation of model adaptability across different dimensionalities. 

The model library comprises 22 model families and 122 candidate configurations, with five or six
different configurations per family. It covers three major modeling paradigms: multivariate
statistical process monitoring, classical machine learning-based anomaly detection, and deep
learning-based time series reconstruction. Rather than optimizing for a single model, we deliberately include methods
with diverse inductive biases. These include linear dimensionality reduction, tree-based models,
kernel methods, nearest-neighbor and density estimation methods, clustering, fully connected and
convolutional reconstruction, recurrent models, attention mechanisms, and generative models. All candidates share a
unified interface for data preprocessing, training-set fitting, and anomaly score generation. All detectors are trained without labels, while iterative model selection is guided by AUROC scores obtained through candidate evaluation.

\subsubsection*{Knowledge base construction}

{We assembled the corpus from Web of Science, Scopus, IEEE Xplore, Chinese- and English-language patent websites. We conducted broad searches on each platform using predefined keywords to identify potentially relevant documents. The search was limited to English-language journal articles, conference papers, and patents published from 2000 to 2025. The three screening stages were title and abstract screening, full-text review, and evidence extraction. We retained 4,348 pages from 221 documents. Two reviewers screened the records independently, and a third reviewer resolved disagreements. Five reviewers then rated a random sample of 200 knowledge entries for correctness and evidential support. Entries with more than 80\% agreement were retained.} We organized the extracted knowledge into three layers: the model profiling layer, case-based reasoning layer, and domain knowledge corpus layer. These layers are designated L1, L2, and L3, respectively. Related knowledge units were connected through shared higher-level concepts, supporting retrieval and integration across layers that differed in abstraction, granularity, and evidence format.

L3 stored original sources, including papers, monographs, reflection reports, and online resources. L2 comprised three components: Real-case Knowledge (related cases and applicability), Technical Knowledge (model strategies and boundaries), and Reflection Knowledge (reflection experiences and failure lessons). L1 synthesized these knowledge components into structured model profiles covering model families, mechanisms, applicability, limitations, and configurations. Links across layers enabled profile-level conclusions to be traced to supporting cases and original sources.

\subsubsection*{Feature2Semantic agent}

We use an agentic workflow to convert numerical time-series meta-features into interpretable natural language descriptions. This training-free semantic conversion comprises four stages:

(i) \textbf{Meta-feature extraction.} {We extract 143 meta-features from sliding windows of the training segment. Feature definitions and window settings are provided in sections S2.1 and S3.2 of the Supplementary Materials.} Together, they characterize the data for subsequent model selection and reasoning~\cite{Fulcher2017HCTSA}.

(ii) \textbf{Prior model--guided feature analysis.} A prior meta-feature-to-performance mapping model, BLS-RecMap~\cite{IndustrialModelRecommendation}, captures associations between meta-features and model performance. We use its learned weights to guide post hoc interpretability analysis and identify features informative for performance prediction. {This focuses the semantic input on features useful for model selection.}

(iii) \textbf{SHAP-based key feature selection.} We use SHapley Additive exPlanations (SHAP) to quantify the contributions of meta-features to the prior model's predictions~\cite{Lundberg2017SHAP}. We first retain a predefined set of basic meta-features describing the fundamental structure of the data. {We then rank the remaining features by SHAP importance}~\cite{Lundberg2020GlobalSHAP} {and retain the highest-ranked features using the settings in section S2.3 of the Supplementary Materials.} The combined subset forms the input to semantic conversion.

(iv) \textbf{Semantically grounded natural language conversion.} The selected subset describes core temporal properties, including trend, seasonality, stationarity, and irregular variation, with feature coverage and redundancy considered in constructing the semantic input. Following a signals-to-semantics-to-text approach~\cite{Yue2026SignalsToSemantics,Yang2026SemanticCognition}, we define physically grounded interpretation criteria for each feature category. Predefined rules and thresholds map numerical statistics to semantic levels and descriptive labels, which are incorporated into a unified structured prompt template. The LLM organizes these labels within the prescribed template to produce a structured dataset description report, constraining generation to the supplied semantic content. This report provides the natural language input for downstream model selection and reasoning.

\subsubsection*{Knowledge base retrieval}

Fixed-length text segmentation may fragment semantic information or merge unrelated content, while
single-level semantic segmentation limits multigranular retrieval~\cite{Sarthi2024RAPTOR}. To address these limitations, we
developed a hierarchical semantic segmentation mechanism that balances fine-grained retrieval with
contextual integrity. Source documents were first divided into 101,960 sequentially numbered text
units. An LLM then identified semantic boundaries and assigned hierarchical levels to construct a
semantic tree within L3. Parent nodes represent broader, coherent semantic
units, while child nodes represent finer-grained segments contained within their parents.
Parent–child relationships are determined by segmentation levels and text-span containment. To
accommodate variable block lengths, the lowest-level semantic blocks were further subdivided into
200-word segments while preserving their hierarchical associations, yielding 13,466 fine-grained
blocks for vector indexing and evidence retrieval.

Building on this knowledge architecture, we developed a query-driven hierarchical retrieval
mechanism that progressively summarizes candidate model selection through multilevel screening and
evidence tracing. At L1, an agent matches the target data profile
with structured model profiles to identify initial candidates~\cite{Shen2023HuggingGPT}. Retrieval then proceeds through
model-specific indices to L2, where selection trade-offs, parameter
configurations, performance limitations, and application cases are analyzed to refine the candidate
set and identify issues requiring further verification. At L3, cross-layer
associations trace existing conclusions to their original evidence, while similarity-based retrieval
and reranking identify relevant information. Retrieved semantic blocks are further traced to their
parent blocks to verify contextual information, applicability conditions, and limitations.
Integrating evidence across all three layers enables the framework to generate traceable,
evidence-grounded model recommendations and explanations. {The retrieval scoring and layer-specific settings are given in sections S3.5 and S4.5 of the Supplementary Materials. Sections S4.6 and S10 describe knowledge integration and the agent prompt templates.}

\subsubsection*{Evidence-guided iterative model selection}

We formulate anomaly-detection model selection for a target industrial process as a bounded sequential decision process over a fixed catalog of candidate configurations (122 in the industrial benchmark). This process constitutes within-task iteration, in which retrieved knowledge and candidate-evaluation feedback inform successive model-suitability assessments and guide subsequent actions. Each candidate specifies a detector family and a particular hyperparameter configuration. The process is coordinated by an Orchestrator Agent and uses four tools: meta-feature analysis, Prior Ranking Guidance, Evaluation \& validation, and the RAG System~\cite{RAG}. The initial context contains the task description; the structured series description and 143-dimensional meta-features produced by the Feature2Semantic Agent; a prior ranking of untested candidates derived from the meta-features (Prior Ranking Guidance); and an initial retrieval from the hierarchical knowledge base (L1–L3). At each round, the Orchestrator presents the current assessment, the open question, the evaluation history, the available evidence, and the remaining candidates to the Action-plan Agent. The Action-plan Agent selects one of the four tools to invoke or decides to stop.

Meta-feature analysis and Prior Ranking Guidance can be invoked to obtain the data profile and a prior ordering of untested candidates, respectively. Evaluation \& validation evaluates an untested candidate and returns its AUROC. The RAG System retrieves additional evidence through the hierarchical retrieval procedure described above, retaining source metadata and applicability conditions. A claim about relative detector performance is testable when it specifies the conditions under which one detector is expected to outperform another. When those conditions hold and both candidates are evaluated, their development-set AUROCs indicate whether the observed ordering supports or challenges the prediction. Evaluation results and retrieved records are added to the evidence history. The Evi-synthesis Agent forms an initial textual assessment from the available context. Whenever new evidence becomes available, it integrates retrieved knowledge, the complete evaluation history, and the previous assessment to produce an updated assessment within the prescribed length limit. Each update explains how new evidence supports or challenges the preceding assessment and records any resulting revision. It also identifies an unresolved question to guide subsequent action planning~\cite{Yao2023ReAct,Schick2023Toolformer}. {The evaluation, retrieval, and action budgets are specified in section S1.1 of the Supplementary Materials.} The Orchestrator returns the configuration with the highest AUROC among the evaluated candidates. The sequence of textual assessments, actions, retrieved evidence, and evaluation results forms a decision trajectory that is passed to the Reflection Agent after selection for reporting and experience extraction.

\subsubsection*{Retrospective reflection and cross-task knowledge evolution}

After selection, the Reflection Agent converts the decision trajectory into an evidence-grounded case report~\cite{Shinn2023Reflexion}. This retrospective analysis preserves the completed selection while extracting lessons for subsequent tasks. The report is organized into four sections: selection result, supporting evidence, model-selection reasoning, and lessons learned. The selection result identifies the chosen configuration and its measured performance within the evaluation budget. The supporting evidence connects the task context and data characteristics with relevant knowledge-base entries, quantitative priors, and candidate-evaluation results, making their relevance to the selection explicit. The model-selection reasoning traces the key candidate comparisons and explains how new evidence supported earlier assessments or prompted their revision, thereby informing subsequent exploration. The lessons learned section summarizes reusable insights about model suitability, the conditions under which they apply, and unresolved questions requiring further investigation, including potential model complementarity where supported by evidence. Each key comparison cites the corresponding knowledge or evaluation record; empirical observations are distinguished from prior knowledge and from interpretations of model suitability; and the report states the limits imposed by evaluation scope, missing evidence, and untested candidates.

The Management Agent archives the original report in L3~\cite{Wilkinson2016FAIR} and extracts a reflection record that retains the process context, selected configuration, supporting evidence, evaluation conditions, and applicability limits. {The agent parses the record into structured entries and retrieves up to three existing entries ranked by cosine similarity between their conclusions. It excludes a new entry as a duplicate when the similarity to an existing entry exceeds \(\tau_{\mathrm{dup}}=0.80\) and the existing conclusion subsumes the new one. When entries have conflicting conclusions under overlapping applicability conditions, the agent retains both with their conditions and flags the disagreement for review in a subsequent applicable case. An entry is admitted to L2 Reflection Knowledge when its evidence link resolves to the stored source and the source hash matches the recorded hash}~\cite{ExpeL2024}. {The Management Agent decides whether to revise an L1 profile by comparing the new evidence and its scope with the profile's existing applicability conditions and configuration recommendations. The decision does not require a predefined number of independent supporting entries. Section S4.6 describes the integration procedure.} Later tasks can retrieve these records and judge their relevance against the process context and evaluation conditions of the earlier case~\cite{Guo2024DSAgent,Wang2025AWM}. Together, post-selection reflection and knowledge integration constitute cross-task evolution, which consolidates completed selection experiences into reusable case knowledge and updates model profiles when supported by evidence. Within-task iteration revises assessments and guides actions for the current case, while cross-task evolution updates the knowledge that subsequent cases retrieve to inform their initial assessments and later decisions.

%%%%%%%%%%%%%%%% REFERENCES %%%%%%%%%%%%%%%

\clearpage % Clear all remaining figures and tables then start a new page

% The list of references goes after the main text and before the acknowledgements
% When preparing an initial submission, we recommend you use BibTeX, like this:
%
\bibliography{science_template} % for a file named science_template.bib
% Derived from official sciencemag.bst; only author truncation is removed.
% Science Advances requires complete author lists.
\bibliographystyle{scienceadvances}

% After the paper has completed peer review and been revised ready for acceptance,
% you should comment out the lines above and copy-paste the contents of your .bbl
% file here instead. This will help ensure that our conversion software works correctly.
% Remember to re-run BibTeX first - check the timestamp!

%%%%%%%%%%%%%%%% ACKNOWLEDGEMENTS %%%%%%%%%%%%%%%

\clearpage
\subsection*{ACKNOWLEDGMENTS}

\noindent\textbf{Funding}\par
This work was supported by the National Natural Science Foundation of China
(grant nos. 62650005, 62125306, U26A2089, and U25B2050) and the State Key
Laboratory of Industrial Control Technology, China (grant no. ICT2026A01).

\noindent\textbf{Author contributions}\par
Conceptualization, Z.W., G.X., H.Y., and C.Z.; methodology, Z.W., G.X., H.Y., and C.Z.; software, Z.W., G.X., H.Y., and C.Z.; benchmark construction, Z.W., G.X., H.Y., and C.Z.; knowledge base curation, G.X., H.Y., and C.Z.; experimental evaluation, Z.W., G.X., H.Y., and C.Z.; validation, Z.W., C.P., T.Y., and C.Z.; formal analysis, Z.W., G.X., H.Y., C.P., T.Y., and C.Z.; visualization, Z.W., G.X., H.Y., and C.Z.; writing – original draft, Z.W., G.X., H.Y., C.P., T.Y., and C.Z.; writing – review \& editing, Z.W., G.X., H.Y., C.P., T.Y., and C.Z.; supervision, C.Z.

\noindent\textbf{Competing interests}\par
The authors declare that they have no competing interests.

\noindent\textbf{Data and materials availability}\par
All 263 cases, including 213 industrial cases and 50 out-of-domain
cases, were derived from publicly available datasets. The Supplementary
Materials describe their sources. The complete source code for the
proposed framework and all benchmark materials will be publicly
released upon acceptance of this manuscript for publication at
\url{https://github.com/chunhuiz}.
\fi

%%%%%%%%%%%%%%%% SUPPLEMENTARY MATERIALS %%%%%%%%%%%%%%%%

\clearpage
\begingroup
\setlength{\emergencystretch}{2em}
\setlength{\LTcapwidth}{\textwidth}
\setlength{\parindent}{0pt}
\setlength{\parskip}{0.5\baselineskip}
\makeatletter
\let\@makecaption\scienceoriginalmakecaption
\makeatother
\hyphenation{op-tical net-works semi-conduc-tor}

\setcounter{page}{1}
\renewcommand{\thepage}{S\arabic{page}}

% ---------------------------------------------------------------- cover page
\begin{center}
{\Large\bfseries Supplementary Materials for}\\[0.6em]
{\Large\bfseries \scititle}\\[1.2em]
\sciauthorblock
\end{center}

\vspace{1.2em}
\noindent\textbf{This PDF file includes:}
\begin{itemize}
\setlength{\itemsep}{0pt}
\setlength{\parskip}{0pt}
  \item Sections S1 to S11
  \item Tables S1 to {S14}
\item Figures S1 to S4
\end{itemize}

\vspace{0.8em}
\noindent\emph{Figures, tables, equations, and pages of this supplement are
numbered with the prefix S. References cited in this supplement appear in
the main article's reference list.}

% ------------------------------------------------------- S numbering scheme
\setcounter{table}{0}
\renewcommand{\thetable}{S\arabic{table}}
\setcounter{figure}{0}
\renewcommand{\thefigure}{S\arabic{figure}}
\setcounter{equation}{0}
\renewcommand{\theequation}{S\arabic{equation}}

\newpage

\subsection*{S1. Implementation details and computational budget}
% ===== Begin s1_implementation_details.tex =====
% =====================================================================
%  Supplementary Text S1. Implementation details and computational budget
%  Verified against:
%    iterative_inference_module/controller.py   run_selection defaults
%    iterative_inference_module/agent_settings.py  temperature / max_tokens
%    api_config.py                              provider reasoning options
%    reports/llm_backbone_comparison.md         historical decoding settings
%  Body-only fragment: the section heading is supplied by main.tex.
% =====================================================================

\subsubsection*{S1.1 Budget of the selection loop}

Each case is processed under a fixed budget. The selector may evaluate at most
five candidate configurations, and each round allows at most two knowledge
retrievals returning up to three records each. {To limit the length of the reasoning process, the Action-plan Agent may be called at most 40 times per case. This limit is independent of the candidate evaluation budget.} {The Evi-synthesis Agent is
called once before the first action and again when a tool call supplies new
evidence. Re-reading an unchanged data profile or prior ordering uses a
planning call and leaves the assessment unchanged.} The
post-selection report is a single additional call outside this budget and
cannot change the selected configuration.

{\footnotesize
\setlength{\tabcolsep}{4pt}
\begin{table}[htbp]
\centering
\caption{Per-case resource budget of the selection loop.\label{tab:s1_budget}}
\begin{tabular}{@{}>{\raggedright\arraybackslash}p{0.23\textwidth}>{\raggedright\arraybackslash}p{0.25\textwidth}>{\raggedright\arraybackslash}p{0.42\textwidth}@{}}
\toprule
Resource & Per-case bound & Operational meaning \\
\midrule
Candidate evaluations & 5 & At most five detector configurations are tested. \\
Retrieval calls & 2 per round & Each call returns at most three records. \\
Action-plan calls & 40 & Bounds the reasoning trajectory independently of evaluations. \\
{Evi-synthesis calls} & {$1+N_{\mathrm{new}}$} & {One initial call, then one per tool response that supplies new evidence.} \\
Post-selection report & 1, outside cap & Cannot change the selected configuration. \\
\bottomrule
\end{tabular}
\end{table}
}

The corresponding constraints are
\begin{equation}
N_{\mathrm{eval}}\le 5,\qquad
N_{\mathrm{ret}}^{(t)}\le 2,\qquad
N_{\mathrm{action}}\le 40,\qquad
{N_{\mathrm{evis}}=1+N_{\mathrm{new}},}
\label{eq:s1_budget}
\end{equation}
{where $N_{\mathrm{ret}}^{(t)}$ is the number of knowledge retrievals in round $t$
and $N_{\mathrm{new}}$ counts tool responses that supply new evidence after the
initial context has been assembled. Because each planning call can invoke at
most one tool, $N_{\mathrm{new}}\le N_{\mathrm{action}}$. The Orchestrator ends the
loop when either the evaluation or the planning budget is exhausted, or when it
accepts an early stop. An early stop must be permitted by the Orchestrator,
requires a valid incumbent that meets the stopping target specified for the run,
and must cite that incumbent. The final choice is the configuration with the
highest valid development-set AUROC, with ties resolved in favor of the
configuration evaluated first. A run with no valid selection is handled as
described in section S8.3.}

\subsubsection*{S1.2 Language-model settings}

The selection agents are language-model calls over a fixed prompt template
(section S10). In the main experiments the backbone is DeepSeek Flash through its
chat-completion interface, with a request timeout of 3,000~s and up to six
retries on transport failures. The implementation sends a temperature of 0.2
and a token cap of 8,192.

When an experiment enables a reasoning mode, the request carries the provider's
reasoning field instead of a temperature, because some gateways adjust the
temperature internally in that mode: a reasoning-effort value for the GPT
endpoint, and an enabled-thinking flag with a reasoning-effort value for the
Qwen and GLM endpoints. The archived industrial runs were produced with the
historical settings of their own backbones: DeepSeek ran with thinking disabled,
temperature 0, and a 2,048-token cap, whereas the Qwen and GLM Prompt-only runs
used thinking at low effort with an 8,192-token cap. For this reason the backbone
comparison in Fig. 3E–G of the main text describes each current model together
with its interface configuration, and its differences are not attributed to
model weights alone.

The following backbones are compared: DeepSeek V4.1 Flash, Qwen 3.8 Flash, GLM
5.3 Flash, GPT-6.1 Sol, and Claude Sonnet 5.5. Every backbone receives the same
prompts, the same candidate library, and the same case order. The archived
DeepSeek run records store the model identifier without a version suffix; the
version label used in the main text follows the provider's naming at the time of
the experiment.

\subsubsection*{S1.3 Retrieval and determinism}

Retrieval uses a local character n-gram hashing embedding, so no external
embedding service is called and the index is reproducible without network
access. The candidate list presented to the agent is ordered by a deterministic
shuffle keyed on the case identifier, so no model family occupies a fixed
position across cases, and the same case always produces the same order.
Formally, the candidate order is
\begin{equation}
\Pi_d=\operatorname{Shuffle}({\mathcal{C}_d};\;H(d,s)),\qquad s=3407,
\label{eq:s1_candidate_order}
\end{equation}
where {$\mathcal{C}_d$ is the eligible set for case $d$ (section S8.1)} and $H$
is the deterministic keyed hash. Sampling-based baselines use a fixed seed of
3407, and the bootstrap resampling described in section S8 uses the same seed.
Case order, candidate order, prompts, and the knowledge snapshot are recorded
for every run, so a run can be replayed exactly.

{The reported costs are therefore bounded by five detector evaluations and 40
Action-plan Agent calls per case, with at most two knowledge retrievals per
round. The Evi-synthesis Agent has a separate count of $1+N_{\mathrm{new}}$
calls, and the Reflection Agent makes one additional reporting call.} No case
requires a search over the full candidate library, and no per-case
hyperparameter search is performed outside the candidate grid defined in section
S5.

% ===== End s1_implementation_details.tex =====

\subsection*{S2. Details of Feature2Semantic Agent}
\subsubsection*{S2.1 Meta-feature Construction}
%%%%%%%%%%%%%%%% META-FEATURE CONSTRUCTION %%%%%%%%%%%%%%%%

We constructed a 143-dimensional meta-feature set to characterize industrial time-series datasets, which are often abstract, complex, and difficult to use directly for model recommendation. Let any multivariate time-series dataset be {\(X \in \mathbb{R}^{N_r \times n_{\mathrm{ch}}}\)}, where \(N_r\) denotes the number of samples and {\(n_{\mathrm{ch}}\) denotes the number of variables}. The meta-feature construction process is defined as
{
\begin{equation}
	F:\mathbb{R}^{N_r\times n_{\mathrm{ch}}}\to \mathbb{R}^{143}.
	\label{eq:meta_feature_map}
\end{equation}
}

The 143-dimensional meta-features are divided into three families: general statistical features, distribution-form features, and task-related features:
\begin{equation}
	F(X)=[F_{\mathrm{stat}}(X),F_{\mathrm{dist}}(X),F_{\mathrm{task}}(X)].
	\label{eq:meta_feature_families}
\end{equation}
These three families describe data scale, fluctuation structure, probability distribution, and dynamic dependence from different perspectives, jointly forming a model-recommendation profile for industrial time-series data.

\paragraph*{General statistical features.}
{General statistical features describe dataset size, central tendency, dispersion, distribution tails, and coupling among variables. The numbers of samples and variables describe dataset size. The global mean and variance are defined as}
{
\begin{equation}
	\mu = \frac{1}{N_r n_{\mathrm{ch}}}\sum_{i=1}^{N_r}\sum_{j=1}^{n_{\mathrm{ch}}} x_{i,j}, \qquad
	\sigma^2 = \frac{1}{N_r n_{\mathrm{ch}}}\sum_{i=1}^{N_r}\sum_{j=1}^{n_{\mathrm{ch}}}(x_{i,j}-\mu)^2.
	\label{eq:global_mean_var}
\end{equation}
}
On this basis, we further construct statistics such as the median, extrema, standard deviation, quantiles, interquartile range, normalized mean and median, range, and Gini coefficient. Detailed information is provided in Table~\ref{tab:meta_features}.

\paragraph*{Distribution-form features.}
Distribution-form features mainly characterize the degree to which industrial process data deviate from a Gaussian distribution and their higher-order tail characteristics. For normality \(P\) values, significance indicators, skewness, kurtosis, and central moments of various orders, we summarize the minimum, maximum, mean, standard deviation, skewness, and kurtosis across channels. Thus, distribution-form features describe not only the distributional deviation of a single variable but also the overall consistency of multivariate data in terms of tail behavior and higher-order statistical structure.

\paragraph*{Task-related features.}
Task-related features focus on the principal component structure, temporal correlation, and non-stationarity of multivariate time-series data. Compared with general statistical and distribution-form features, these features more directly reflect the dynamic organization of the data-generation mechanism and are therefore important for monitoring-model selection.

\subparagraph*{Principal component structure.}
Principal component analysis is used to extract the main directions of variation in the data. Let the centered data matrix be \(X_c\), and its covariance matrix is
\begin{equation}
	\Sigma_x = \frac{1}{N_r-1} X_c^{\top} X_c = U\Lambda U^{\top},
	\label{eq:pca_cov}
\end{equation}
where {\(\Lambda = \operatorname{diag}(\lambda_1,\lambda_2,\ldots,\lambda_{n_{\mathrm{ch}}})\)} contains the eigenvalues sorted in descending order. The projections onto the first three principal components are
\begin{equation}
	z_{i,k}=u_k^{\top}(x_i-\bar{x}), \quad k=1,2,3.
	\label{eq:pca_proj}
\end{equation}
Based on the first three principal components, we calculate the standard deviation, skewness, and kurtosis of the first principal component, as well as the explained variance ratios and singular values of the first three principal components:
{
\begin{equation}
	r_k=\frac{\lambda_k}{\sum_{j=1}^{n_{\mathrm{ch}}}\lambda_j}, \quad k=1,2,3.
	\label{eq:pca_ratio}
\end{equation}
}
These features jointly characterize the volatility, explanatory power, and structural complexity of the data along the main variation directions.

\subparagraph*{Temporal correlation.}
Industrial time-series data usually exhibit significant dynamic characteristics. We use canonical variate analysis (CVA) to characterize the temporal correlation of the process. {For lag length \(\ell_{\mathrm{CVA}}\), we construct past and future matrices \(X_p\) and \(X_f\) with \(n_{\mathrm{pair}}\) aligned pairs and define their covariance matrices as}
{
\begin{equation}
	\Sigma_{pf}=\frac{X_p X_f^{\top}}{n_{\mathrm{pair}}-1}, \quad
	\Sigma_{pp}=\frac{X_p X_p^{\top}}{n_{\mathrm{pair}}-1}, \quad
	\Sigma_{ff}=\frac{X_f X_f^{\top}}{n_{\mathrm{pair}}-1}.
	\label{eq:cva_cov}
\end{equation}
}
{With CVA projection vectors \(v_p\) and \(v_f\), the objective is}
{
\begin{equation}
	\max_{v_p,v_f} v_p^{\top}\Sigma_{pf}v_f, \quad
	\mathrm{s.t.} \quad v_p^{\top}\Sigma_{pp}v_p=1, \quad v_f^{\top}\Sigma_{ff}v_f=1.
	\label{eq:cva_opt}
\end{equation}
}
This optimization problem can be transformed into the following singular value decomposition:
{
\begin{equation}
	\Sigma_{pp}^{-1/2}\Sigma_{pf}\Sigma_{ff}^{-1/2}=U_{\mathrm{CVA}} S_{\mathrm{CVA}} V_{\mathrm{CVA}}^{\top},
	\label{eq:cva_svd}
\end{equation}
}
where {\(S_{\mathrm{CVA}}=\operatorname{diag}(\sigma_1^{\mathrm{CVA}},\sigma_2^{\mathrm{CVA}},\ldots)\)} contains the singular values sorted in descending order. Larger singular values indicate stronger temporal dependence between the past and the future. We extract the median, mean, and standard deviation of the leading CVA singular values to characterize the temporal correlation of the process.

\subparagraph*{Stationarity.}
Non-stationarity refers to changes in the mean, variance, or probability distribution of a time series over time. We use stationary subspace analysis to evaluate process stationarity. {Let \(B_{\mathrm{SSA}}\) be the projection matrix of a stationary source}, which satisfies the following conditions across different time segments:
{
\begin{equation}
	B_{\mathrm{SSA}}\mu_i=B_{\mathrm{SSA}}\hat{\mu},\qquad B_{\mathrm{SSA}}\Sigma_i B_{\mathrm{SSA}}^{\top}=B_{\mathrm{SSA}}\hat{\Sigma}B_{\mathrm{SSA}}^{\top},
	\label{eq:ssa_proj}
\end{equation}
}
where \(\mu_i\) and \(\Sigma_i\) are the mean vector and covariance matrix of the \(i\)-th time segment, respectively, and \(\hat{\mu}\) and \(\hat{\Sigma}\) are the corresponding global mean and covariance. {We obtain the projection by minimizing the following objective across \(n_{\mathrm{seg}}\) time segments.}
{
\begin{equation}
	\begin{aligned}
	\min_{B_{\mathrm{SSA}}}\frac{1}{n_{\mathrm{seg}}}\sum_{i=1}^{n_{\mathrm{seg}}}\Bigl[
	&\left\|B_{\mathrm{SSA}}(\mu_i-\hat{\mu})\right\|^2\\
	&+2\operatorname{tr}\!\left(
	B_{\mathrm{SSA}}(\Sigma_i-\hat{\Sigma})\hat{\Sigma}^{-1}
	(\Sigma_i-\hat{\Sigma})B_{\mathrm{SSA}}^{\top}\right)\Bigr],
	\end{aligned}
	\label{eq:ssa_obj}
\end{equation}
}
subject to {\(B_{\mathrm{SSA}}\hat{\Sigma}B_{\mathrm{SSA}}^{\top}=I\)}.

Based on the obtained projection matrix, we perform augmented Dickey--Fuller (ADF) tests on the last three non-stationary candidate components:
\begin{equation}
	\Delta z_t = \alpha + \gamma z_{t-1} + \delta_1 \Delta z_{t-1} + \epsilon_t.
	\label{eq:adf}
\end{equation}
We extract the test \(P\) values and their corresponding eigenvalues. Finally, the PCA, CVA, and SSA feature groups together form the 18-dimensional task-related meta-features.
{\footnotesize
\setlength{\tabcolsep}{3pt}\setlength{\LTcapwidth}{\textwidth}
\renewcommand{\arraystretch}{1.15}
\begin{longtable}{@{}>{\raggedright\arraybackslash}p{0.20\textwidth}>{\raggedright\arraybackslash}p{0.25\textwidth}>{\raggedright\arraybackslash}p{0.49\textwidth}@{}}
\caption{Composition of the 143-dimensional meta-features. The meta-features
are grouped into general statistical, distribution-form, and task-related
families.\label{tab:meta_features}}\\
\toprule
Family & Subcategory & Meta-features \\
\midrule
\endfirsthead
\multicolumn{3}{@{}l}{\textit{Table S2 (continued)}}\\
\toprule
Family & Subcategory & Meta-features \\
\midrule
\endhead
\bottomrule
\endfoot
\multirow{8}{*}{General statistical}
& Sample scale & Sample number $(N_r)$\newline {Variable number $(n_{\mathrm{ch}})$} \\
& Location \& spread & Mean/median/std/max/min of sample\newline sample range\newline normalized mean/median\newline sample Gini \\
& Quantiles & Percentile of sample ($q_1,q_{25},q_{50},q_{75}$)\newline Interquartile range (IQR) \\
& Outlier analysis & Percent/Number of outliers outside 1.5 IQR and 3 IQR\newline {Percent/Number of samples below the 1st or above the 99th percentile}\newline Percent/Number of outliers outside 3$\sigma$ \\
& Inter-variable relationships & Mean/max/min/std/skewness/kurtosis of covariance\newline Mean/max/min/std/skewness/kurtosis of correlation \\
& Sparsity & Mean/max/min/std/skewness/kurtosis of sparsity \\
& Entropy & Mean/max/min/std/skewness/kurtosis of entropy \\
& Significance & Mean/max/min/std/skewness/kurtosis of ANOVA \(P\) values \\
\addlinespace
\multirow{4}{*}{Distribution-form}
& Normality assessment & D'Agostino-Pearson normality-test\newline Significance indicators at \(P\) thresholds of 0.05 and 0.01 \\
& Skewness & Mean/max/min/std/skewness/kurtosis of skewness \\
& Kurtosis & Mean/max/min/std/skewness/kurtosis of kurtosis \\
& Higher-order moments & Mean/max/min/std/skewness/kurtosis of 5th to 10th moments \\
\addlinespace
\multirow{3}{*}{Task-related}
& Principal component & Std/skewness/kurtosis of First-PC\newline explained variance ratios of the first three PCs\newline singular values of the first three PCs \\
& Temporal correlation & Median/mean/std of first three CVA singular values \\
& Stationarity & ADF-test \(P\) values of three non-stationary SSA components\newline Eigenvalues of three non-stationary SSA components \\
\bottomrule
\end{longtable}
}

\subsubsection*{S2.2 BLS-RecMap Recommender}

BLS-RecMap is a broad learning system (BLS) that maps meta-features to candidate-model scores. BLS is a flat neural network without deep stacking: it expands the input into mapping feature nodes and enhancement feature nodes via random orthogonal projections, and then obtains the linear transformation from nodes to outputs by a single ridge regression. Because this transformation has a closed-form solution, BLS is efficient to train, requires no deep architecture, and naturally supports incremental learning. BLS-RecMap uses a broad learning system as the backbone connecting dataset meta-features to model performance scores.

{Let \(X_{\mathrm{BLS}}\in\mathbb{R}^{n_{\mathrm{ds}}\times p_{\mathrm{in}}}\) contain the profiles of \(n_{\mathrm{ds}}\) training datasets, with \(p_{\mathrm{in}}\) input features per profile. Let \(Y_{\mathrm{BLS}}\in\mathbb{R}^{n_{\mathrm{ds}}\times M_{\mathrm{BLS}}}\) contain the measured scores for \(M_{\mathrm{BLS}}\) candidate configurations. The mapping layer uses \(n_{\mathrm{grp}}\) groups of \(p_{\mathrm{map}}\) nodes. Each group applies an orthogonal random projection \(W_i\in\mathbb{R}^{(p_{\mathrm{in}}+1)\times p_{\mathrm{map}}}\) and activation \(g_{\mathrm{map}}\) to the input with an appended column of ones.}
{
\begin{equation}
Z_i=g_{\mathrm{map}}\left([X_{\mathrm{BLS}},\mathbf{1}]W_i\right),
\qquad i=1,\ldots,n_{\mathrm{grp}}.
\label{eq:bls_mapping}
\end{equation}
}
{Let \(Z_{\mathrm{map}}=[Z_1,\ldots,Z_{n_{\mathrm{grp}}}]\) concatenate the mapping groups. An orthogonal random projection \(W_h\in\mathbb{R}^{(n_{\mathrm{grp}}p_{\mathrm{map}}+1)\times p_{\mathrm{enh}}}\) and activation \(g_{\mathrm{enh}}\) produce the \(p_{\mathrm{enh}}\) enhancement nodes.}
{
\begin{equation}
Z_{\mathrm{enh}}=g_{\mathrm{enh}}\left([Z_{\mathrm{map}},\mathbf{1}]W_h\right).
\label{eq:bls_enhancement}
\end{equation}
}
{The BLS node matrix concatenates the mapping and enhancement features.}
{
\begin{equation}
\widetilde{Z}=[Z_{\mathrm{map}},Z_{\mathrm{enh}}]
\in\mathbb{R}^{n_{\mathrm{ds}}\times(n_{\mathrm{grp}}p_{\mathrm{map}}+p_{\mathrm{enh}})}.
\label{eq:bls_input}
\end{equation}
}
{We fit the output weights \(W_{\mathrm{out}}\) by ridge regression, with regularization parameter \(\lambda_{\mathrm{BLS}}\) and Frobenius norm \(\lVert\cdot\rVert_F\).}
{
\begin{equation}
\arg\min_{W_{\mathrm{out}}}\;
\lVert\widetilde{Z}W_{\mathrm{out}}-Y_{\mathrm{BLS}}\rVert_F^2
+\lambda_{\mathrm{BLS}}\lVert W_{\mathrm{out}}\rVert_F^2.
\label{eq:bls_objective}
\end{equation}
}
{Its closed-form solution is}
{
\begin{equation}
W_{\mathrm{out}}
=(\widetilde{Z}^{\top}\widetilde{Z}+\lambda_{\mathrm{BLS}}I)^{-1}
  \widetilde{Z}^{\top}Y_{\mathrm{BLS}}.
\label{eq:bls_solution}
\end{equation}
}
{For a new process profile, the predicted candidate scores are \(\widehat{Y}_{\mathrm{new}}=\widetilde{Z}_{\mathrm{new}}W_{\mathrm{out}}\), where \(\widetilde{Z}_{\mathrm{new}}\) is its node vector. The configuration with the highest score is recommended.}

\subsubsection*{S2.3 SHAP-based Meta-feature Contribution Ranking Method}

BLS-RecMap is essentially a nonlinear black-box mapping. Although it provides high information value for in-distribution tasks, the knowledge it encodes cannot be inspected directly. Therefore, attribution analysis serves two purposes. First, it makes the prior model transparent by revealing which task properties drive the recommendation. Second, and more importantly for this framework, it enables attribution-based dimensionality reduction: {the five highest-ranked nonbasic meta-features are retained alongside the basic meta-features for textualization.} This allows the LLM to receive a small, high signal-to-noise evidence set rather than the full 143-dimensional meta-feature vector.

\paragraph*{A Shapley Value-Based Method for Model Interpretation:}
SHAP (Shapley Additive exPlanations) is a model-agnostic post hoc attribution method that fairly decomposes a black-box prediction into feature contributions~\cite{Lundberg2017SHAP}. It treats features as players in a cooperative game and the prediction as the payoff, and assigns each feature its average marginal contribution according to the Shapley value:
{
\begin{equation}
\phi_i = \sum_{S\subseteq \mathcal{F}\setminus\{i\}}
\frac{|S|!\,(m_{\mathrm{feat}}-|S|-1)!}{m_{\mathrm{feat}}!}
\left[g(x_{S\cup\{i\}})-g(x_S)\right],
\label{eq:shap_value}
\end{equation}
}
{Here \(\mathcal{F}\) is the full feature set, \(m_{\mathrm{feat}}=|\mathcal{F}|\), \(S\) is a feature subset excluding \(i\), and \(g\) is the model output being explained. The vector \(x_S\) uses the observed values on \(S\) and a background reference for the remaining features.}

For a single sample, \(\phi_i\) is a local quantity. To obtain a global ranking, the average absolute SHAP value is used as feature importance:
{
\begin{equation}
I_j = \frac{1}{N_{\mathrm{SHAP}}C_{\mathrm{out}}}\sum_{k=1}^{N_{\mathrm{SHAP}}}\sum_{c=1}^{C_{\mathrm{out}}}\left|\phi_{j,c}(x_k)\right|,
\label{eq:shap_global_importance}
\end{equation}
}
{Here \(N_{\mathrm{SHAP}}\) is the number of windows used for SHAP and \(C_{\mathrm{out}}\) is the model output dimension.} In practice, the exact computation of Eq.~\eqref{eq:shap_value} requires {\(2^{m_{\mathrm{feat}}}\) coalition evaluations, which becomes computationally intractable as \(m_{\mathrm{feat}}\) increases.} We therefore adopt Permutation SHAP, which approximates the Shapley value $\phi_i$ with linear computational complexity by averaging over random feature permutations. A fixed random seed is used to guarantee experimental reproducibility.

\paragraph*{Key Meta-Feature Selection:}
{Feature selection retains the basic meta-features and the five highest-ranked additional features.}

\subparagraph*{Basic meta-features.}
Basic meta-features describe the basic structure of the dataset, including {the number of samples \(N_r\) and the number of variables \(n_{\mathrm{ch}}\).} They are usually difficult for SHAP-based feature contribution analysis to identify as key meta-features, but they contain important dataset-level information. Therefore, we always retain them.

\subparagraph*{{SHAP-ranked meta-features.}}
{Among the nonbasic meta-features, we retain the $k_{\mathrm{SHAP}}=5$ features with the highest SHAP importance.}

\subsection*{S3. Tool specifications}
% ===== Begin s2_tool_specifications.tex =====
% =====================================================================
%  Supplementary Text S3. Tool specifications
%  Replaces Appendix B of docs/1_4(1).docx, whose four interfaces
%  (Search / Evaluate / Reflection / Summarize) do not match the framework
%  figure or the revised Methods.
%  Verified against:
%    feature2semantic_module/LLM_meta_features.py   (143 meta-features)
%    feature2semantic_module/bls_check.py           (prior shortlist, SHAP)
%    hierarchical_RAG_module/rag_search.py          (BM25 + vector, top-k)
%    iterative_inference_module/controller.py       (budget and adjudication)
%  Body-only fragment: the section heading is supplied by main.tex.
% =====================================================================

\subsubsection*{S3.1 Four tools in one loop}

The framework exposes four tools. Each answers a different kind of question
about the target case, and each returns evidence of a different status, so the
agents that read the evidence can distinguish what the task looks like, what is
predicted, what has been measured, and what has been reported elsewhere.
Table~\ref{tab:tools} states the interface of each.

{\footnotesize
\setlength{\tabcolsep}{3pt}\setlength{\LTcapwidth}{\textwidth}
\begin{longtable}{@{}>{\raggedright\arraybackslash}p{0.17\textwidth}>{\raggedright\arraybackslash}p{0.20\textwidth}>{\raggedright\arraybackslash}p{0.37\textwidth}>{\raggedright\arraybackslash}p{0.20\textwidth}@{}}
\caption{Interfaces of the four tools. Cost is what one call deducts from
the budget of a case.\label{tab:tools}}\\
\toprule
Tool & Input & Returns & Cost \\
\midrule
\endfirsthead
\toprule
Tool & Input & Returns & Cost \\
\midrule
\endhead
\bottomrule
\endfoot
Meta-feature analysis & Training segment of the target case & A 143-dimensional meta-feature vector and a prose description of the series & {One planning call when requested in the loop} \\
\addlinespace
Prior Ranking Guidance & {The meta-feature vector and remaining eligible candidates} & {An ordering of leading untested candidates with predicted scores} & {One planning call when requested in the loop} \\
\addlinespace
Evaluation \& validation & One configuration identifier & Measured AUROC on the development split, together with audit counts & One evaluation, at most five per case \\
\addlinespace
RAG System & A retrieval question, optionally naming a candidate and its rationale & Up to three records, each with its source metadata and applicability conditions & One retrieval, at most two per round \\
\bottomrule
\end{longtable}
}

{The initial context includes the data profile, the prior ordering, and an
initial knowledge retrieval. During selection, the Action-plan Agent may
request the data profile or the prior ordering of the remaining untested
candidates, evaluate an untested configuration, or retrieve additional evidence.
Each request uses one planning call. Only evaluation and retrieval draw on the
respective tool budgets in section S1.1. The agent may also request a stop
subject to the Orchestrator's stopping rule.}

\subsubsection*{S3.2 Meta-feature analysis}

{For case $d$, let $N_d$ be the total number of time points in the series. The meta-feature window length $L_w$, in samples, is set as follows.}
{
\begin{equation}
L_w =
\begin{cases}
16, & N_d < 200,\\
64, & 200 \le N_d \le 5{,}000,\\
256, & N_d > 5{,}000.
\end{cases}
\end{equation}
}
{Windows are drawn from the training segment, with at most 1,000 windows retained per case.}
For case $d$, let $X_{d,w}^{\mathrm{tr}}$ be its $w$-th training window. The tool computes
{
\begin{equation}
f_d=\operatorname{median}_{w\in\mathcal{W}_d}F\left(X_{d,w}^{\mathrm{tr}}\right),
\qquad f_d\in\mathbb{R}^{143},
\label{eq:meta_vector}
\end{equation}
}
{Here $F(\cdot)$ is the feature map defined in Eq.~\eqref{eq:meta_feature_map} and $\mathcal{W}_d$ is the set of retained training windows.}
The Feature2Semantic Agent then maps
$f_d$ to a short description,
\begin{equation}
u_d=\Psi_{\mathrm{F2S}}(f_d),
\label{eq:meta_semantic}
\end{equation}
covering scale, distribution, variability, and outlier structure.
{Labels and final-test measurements are excluded from the window-level feature calculations and the semantic description.}

\subsubsection*{S3.3 Prior Ranking Guidance}

{BLS-RecMap maps the meta-feature vector to predicted configuration scores. At
round $t$, the tool returns up to three configurations from the set
$\mathcal{U}_{d,t}$ of eligible configurations not yet evaluated:}
{
\begin{equation}
\hat{a}^{\mathrm{prior}}_d=G_{\theta}(f_d),\qquad
\mathcal{P}_{d,t}=\operatorname{Top}_{3,\,m\in\mathcal{U}_{d,t}}\bigl(\hat{a}^{\mathrm{prior}}_{d,m}\bigr).
\label{eq:prior_ranking}
\end{equation}
}
The model is trained on historical meta-feature and measured-AUROC pairs.
{The predicted score \(\hat{a}^{\mathrm{prior}}_{d,m}\) is on a 0--100 scale. Before any candidate has been evaluated, \(\mathcal{U}_{d,t}=\mathcal{C}_d\), the eligible set defined in section S8.1.} SHAP also ranks
the contributions of the eligible features:
{
\begin{equation}
\mathcal{J}^{\mathrm{SHAP}}_d=\operatorname{Top}_{k_{\mathrm{SHAP}},\,j}\bigl|\phi_j(f_d)\bigr|,
\label{eq:shap_topk}
\end{equation}
}
{Here $k_{\mathrm{SHAP}}=5$ and $j$ ranges over the nonbasic features. These five features are passed to the semantic description stage with the basic features described in section S2.3.}
The shortlist orders initial tests; it does not settle the choice. Small score
spreads are treated as weak evidence.

\subsubsection*{S3.4 Evaluation and validation}

For an eligible configuration $m$, the tool evaluates only the development split:
\begin{equation}
a_{d,m}=\mathrm{AUROC}\left(y_d^{\mathrm{dev}},\,s_{d,m}^{\mathrm{dev}}\right).
\label{eq:dev_auroc}
\end{equation}
It never reads final-test labels during selection. Thresholded confusion counts
are returned as audit facts only and do not enter the selection rule. Given the
set {$\mathcal{E}_{d,t}$ of configurations with valid development-set AUROC by
round $t$}, the incumbent is
\begin{equation}
m_{d,t}^{\star}=\arg\max_{m\in\mathcal{E}_{d,t}}a_{d,m},
\label{eq:tool_incumbent}
\end{equation}
with ties retaining the earlier configuration. {An unavailable evaluation is
recorded as a status without a numerical AUROC. Configuration eligibility is
defined in section S8.1, and runs without a valid selection are handled under
the case-level rules in section S8.3.}

\subsubsection*{S3.5 RAG System}

{For retrieval query \(q_{\mathrm{ret}}\), let \(\tilde{r}_i^{\mathrm{lex}}(q_{\mathrm{ret}})\) and \(\tilde{r}_i^{\mathrm{vec}}(q_{\mathrm{ret}})\) be the normalized BM25 and vector relevance of record \(i\) in index \(\mathcal{I}_{\mathrm{RAG}}\).} The fused retrieval score and returned set are
{
\begin{equation}
\begin{aligned}
g_i^{\mathrm{ret}}(q_{\mathrm{ret}})
&=\beta\tilde{r}_i^{\mathrm{lex}}(q_{\mathrm{ret}})
 +(1-\beta)\tilde{r}_i^{\mathrm{vec}}(q_{\mathrm{ret}}),\\
\operatorname{Ret}(q_{\mathrm{ret}})
&=\operatorname{Top}_{3,\,i\in\mathcal{I}_{\mathrm{RAG}}}
\bigl(g_i^{\mathrm{ret}}(q_{\mathrm{ret}})\bigr).
\end{aligned}
\label{eq:rag_retrieval}
\end{equation}
}
{We set $\beta=0.7$, giving normalized BM25 and vector relevance weights of 0.7 and 0.3, respectively. The tool returns up to three records per call, with at most two calls per round (section S1.1).}
Each returned record carries source metadata and applicability conditions. The tool supplies evidence for testing hypotheses;
it never supplies a target-case measurement or determines the final selection.

\subsubsection*{S3.6 The Orchestrator Agent}

Decision-making and decision authority are
deliberately separated. The agents deliberate: they propose candidates,
retrieve evidence, and interpret results. The Orchestrator Agent adjudicates: it
admits an action only if it appears on the permitted list, executes it, charges
it against the budget, and records both the request and the outcome. Three
consequences follow. The evaluation budget cannot be exceeded by an
over-eager Action-plan Agent, because the counter is held outside the model. No
configuration can be selected unless it was actually evaluated on the development split, because the
final choice is an argmax over the recorded evaluations rather than a proposal.
And every trajectory is reconstructable, because each prompt, response, tool
call, and timing is written to the record as it occurs.

Formally, the Orchestrator Agent realizes a bounded transition system. At round $t$
the state is
{
\begin{equation}
q_t=\left(\mathcal{T}_d,\,\mathcal{U}_{d,t},\,\mathcal{P}_{d,t},\,\mathcal{H}_t,\,b_t\right),
\label{eq:state}
\end{equation}
}
{Here \(\mathcal{T}_d\) is the task description, \(\mathcal{U}_{d,t}\) the untested eligible candidates, \(\mathcal{P}_{d,t}\) their prior shortlist, \(\mathcal{H}_t\) the evidence history, and \(b_t\) the remaining budget. The admissible set is}
{
\begin{equation}
\begin{aligned}
A_t={}&\{\text{\textsc{Analyze-Meta-Features}},\,\text{\textsc{Get-Prior-Ranking}},\,\\
     &\phantom{\{}\text{\textsc{Search-Knowledge}},\,\text{\textsc{Evaluate}},\,\text{\textsc{Stop}}\}
       \cap A_{\mathrm{allowed}}(q_t),
\end{aligned}
\label{eq:admissible}
\end{equation}
}
{The set \(A_{\mathrm{allowed}}(q_t)\) applies the budget, candidate eligibility, and stopping conditions in sections S1.1 and S8.1. For a tool action \(\operatorname{act}_t\in A_t\), the transition \(q_{t+1}=\delta(q_t,\operatorname{act}_t)\) records the tool response and updates the applicable counters. If the response supplies new evidence, the Evi-synthesis Agent updates the assessment. An accepted stop ends the loop without a tool call. At the terminal round \(T_{\mathrm{stop}}\), the selected configuration, if one has a valid evaluation, is}
{
\begin{equation}
m_d^{\star}=\arg\max_{m\in\mathcal{E}_{d,T_{\mathrm{stop}}}}a_{d,m},
\label{eq:select}
\end{equation}
}
{Here \(\mathcal{E}_{d,T_{\mathrm{stop}}}\) contains the configurations with valid evaluations by termination and \(a_{d,m}\) is the development-split AUROC. Ties retain the earlier configuration.} No component of $\delta$ is
learned. The model influences the trajectory only through {the choice of \(\operatorname{act}_t\)},
which is why the same protocol can be applied unchanged to a different
language model, as in the backbone comparison of the main text.

% ===== End s2_tool_specifications.tex =====

\subsection*{S4. Hierarchical knowledge base: structure, construction, and update}
% ===== Begin s3_knowledge_base.tex =====
% =====================================================================
%  Supplementary Text S4. Hierarchical knowledge base
%  Counts re-verified against knowledge_base/:
%    L1 profiles 25 (+README), L2 literature entries 393, source PDFs 221,
%    numbered text units 101,960, non-root semantic nodes 5,856,
%    retrieval chunks 13,466, group-9 snapshot 586 L2 entries.
%  Body-only fragment: the section heading is supplied by main.tex.
% =====================================================================

\subsubsection*{S4.1 Three layers of knowledge}

The knowledge base represents model-selection knowledge at three levels of
abstraction. Layer~1 (L1) holds one concise capability profile per model
family. Layer~2 (L2) holds decision-oriented entries: selection trade-offs,
hyperparameter guidance, modeling strategies, performance boundaries,
application cases, and reflections. Layer~3 (L3) retains the source literature
together with its segmented text and identifiers. This organization lets an
agent begin with a compact model hypothesis, examine the conditions under
which that hypothesis is supported, and trace a specific claim back to its
source.

The base collection contains profiles for 25 model families, 393
literature-derived L2 entries, and 221 source documents. The 25 profiles
describe the coverage of the knowledge base and are wider than the
experimental library of 22 families and 122 configurations defined in section
S5; retrieved knowledge never extends the candidate pool available to a run.
Source processing records 101,960 numbered text units, 5,856 non-root semantic nodes, and 13,466 retrieval chunks. These figures count knowledge
artefacts and indexed entries, not distinct industrial faults or deployed
systems.

{\footnotesize
\setlength{\tabcolsep}{4pt}\setlength{\LTcapwidth}{\textwidth}
\begin{longtable}{@{}>{\raggedright\arraybackslash}p{0.15\textwidth}>{\raggedright\arraybackslash}p{0.22\textwidth}>{\raggedright\arraybackslash}p{0.32\textwidth}>{\raggedright\arraybackslash}p{0.26\textwidth}@{}}
\caption{Layers and stored representations in the knowledge base.}\\
\toprule
Layer & Representation & Main contents & Function in selection \\
\midrule
\endfirsthead
\toprule
Layer & Representation & Main contents & Function in selection \\
\midrule
\endhead
\bottomrule
\endfoot
L1: model profiles & One Markdown profile per family & Method, assumptions, suitable and unsuitable conditions, anomaly evidence, executable configurations, data requirements, cost, links to supporting entries & Compact account of a model's capability and applicability boundary \\
\addlinespace
L2: decision knowledge & Individually identified entries and cross-reference indices & Explicit conclusion, question addressed, applicability conditions, decision implication, evidence, limitations, related entries & Supports comparison among models and explains when a prior result may or may not transfer \\
\addlinespace
L3: source material & Source documents, numbered text units, semantic hierarchy, retrieval chunks & Verbatim passages with document, page, unit, node, and chunk identifiers & Allows a decision claim to be checked against its source \\
\addlinespace
Case reflections & Entries linked to L1 and L2 & Task, data properties, tested configurations, outcomes, evaluation scope, reasoning revisions, unresolved limitations & Makes earlier selection experience available while preserving its task-specific conditions \\
\bottomrule
\end{longtable}
}

The layers differ in evidential status. An L1 statement is a synthesis, not an
independent observation. An L2 entry states a narrower claim and records its
scope. L3 supplies the passage against which a literature-derived claim can be
audited. A case reflection records what happened under a particular candidate
set and evaluation protocol; it does not establish a universal ranking of model
families.

\subsubsection*{S4.2 Profiles and decision-oriented entries}

Each L1 profile stores a family's assumptions, applicability conditions,
executable configurations, and evidence links. An L2 entry is represented as
{
\begin{equation}
e=(c_e,q_e,\mathrm{cond}_e,r_e,\ell_e),
\label{eq:l2_entry}
\end{equation}
}
where $c_e$ is the conclusion, $q_e$ the question, {\(\mathrm{cond}_e\) the applicability}
conditions, $r_e$ the evidence references, and $\ell_e$ the stated limitations.
It is applicable to task $d$ only when all mandatory conditions hold:
{
\begin{equation}
\chi_e(d)=\mathbb{1}\left[d\models\mathrm{cond}_e\right].
\label{eq:l2_applicability}
\end{equation}
}
The six entry types in Table~\ref{tab:l2types} keep empirical findings,
modeling guidance, and failure boundaries distinct.

{\footnotesize
\setlength{\tabcolsep}{4pt}\setlength{\LTcapwidth}{\textwidth}
\begin{longtable}{@{}>{\raggedright\arraybackslash}p{0.30\textwidth}>{\raggedright\arraybackslash}p{0.10\textwidth}>{\raggedright\arraybackslash}p{0.55\textwidth}@{}}
\caption{Types of literature-derived L2 knowledge in the base collection.
\label{tab:l2types}}\\
\toprule
Knowledge type & Entries & Question addressed \\
\midrule
\endfirsthead
\toprule
Knowledge type & Entries & Question addressed \\
\midrule
\endhead
\bottomrule
\endfoot
Model-selection trade-offs & 58 & What is gained or lost by choosing one mechanism over another under stated conditions? \\
\addlinespace
Hyperparameter configuration & 23 & Which parameter choices have a defensible interpretation, and what changes when they vary? \\
\addlinespace
Modeling strategy & 76 & How should signals, training data, scores, or model components be combined? \\
\addlinespace
Performance and boundaries & 45 & What outcome or failure mode has been observed, and how far can it be generalized? \\
\addlinespace
Application cases & 162 & How was a method used in a specified industrial setting? \\
\addlinespace
Questions and reflections & 29 & Which assumptions, interpretations, or evaluation practices require caution? \\
\midrule
Total & 393 & \\
\bottomrule
\end{longtable}
}

For example, L2-000001 records GRU and LSTM training times of 84.78~s and
100.96~s under similar predictive fit. Its cost ratio is
\begin{equation}
\rho_{L/G}=\frac{100.96}{84.78}\approx1.19,
\label{eq:gru_lstm_cost}
\end{equation}
which supports GRU as a comparatively cheap candidate, not as a claim about
anomaly-detection quality. The evidence anchor is pages 10--11 of the source.

\newtcolorbox{promptbox}[1][]{
  breakable, colback=black!4, colframe=black!30, boxrule=0.5pt,
  sharp corners, left=8pt, right=8pt, top=6pt, bottom=6pt,
  before skip=8pt, after skip=8pt,
  fontupper=\linespread{1.15}\selectfont\footnotesize\ttfamily\raggedright,
  #1
}

\subsubsection*{S4.3 Source segmentation and evidence linkage}

A source document $s$ is represented by text units, semantic nodes, and
retrieval chunks:
{
\begin{equation}
\mathcal{S}_s=(U_s,N_s,C_s),\qquad
\operatorname{Link}(e)\subseteq U_s\times N_s\times C_s,
\label{eq:source_link}
\end{equation}
}
where {\(\operatorname{Link}(e)\) is the evidence link} of L2 entry $e$. A source hash
$h_s=H(\mathcal{S}_s)$ preserves the link when extraction or segmentation is
updated. A claim is retained only when {\(\operatorname{Link}(e)\neq\varnothing\)} and the stored
hash matches the current source.

For one 14-page document, the record contains 379 text units, 20 semantic nodes,
and 33 retrieval chunks. A training-time claim therefore points to concrete
pages, nodes, and chunks rather than the document title alone.

{The following prompt identifies hierarchical topic boundaries in source documents while preserving the original text.}

\begin{promptbox}
\noindent\textbf{Hierarchical Literature Segmentation}

Examine every complete source unit in units and identify hierarchical thematic
boundaries. Preserve the original source content without rewriting, adding, or
removing text. Generate topic labels solely to facilitate contextual retrieval. Use
existing unit numbers as boundary positions and arrange them in ascending order. Begin the first batch at unit 1 with a level-1
topic. Hierarchical levels must be positive integers without skipped levels. Use
\texttt{hierarchy\_\allowbreak{}context} to maintain thematic continuity across
batches. Batch boundaries do not necessarily correspond to thematic boundaries.
Introduce a new boundary only when the source introduces a new topic. Set
\texttt{is\_\allowbreak{}title} to true only for genuine source headings.
Otherwise, provide a descriptive topic label without introducing unsupported
conclusions. If extraction errors, corrupted tables, disordered columns, or
fragmented content compromise semantic reliability, set quality to
\texttt{needs\_\allowbreak{}review} and report the corresponding issues. Otherwise,
set it to passed. Return an empty points array when no new thematic boundary
occurs.

\textbf{Output.}
\begin{verbatim}
{
  "points": [
    {
      "start": 1,
      "level": 1,
      "is_title": false,
      "title": "<TOPIC_LABEL>"
    }
  ],
  "quality": "passed",
  "issues": []
}
\end{verbatim}
\end{promptbox}

\subsubsection*{S4.4 Case reflections and knowledge evolution}

A case reflection is represented as
{
\begin{equation}
\mathrm{Ref}_d=\left(x_d,H_d,E_d,m_d^{\star},\ell_d\right),
\label{eq:case_reflection}
\end{equation}
}
where $x_d$ is task context, $H_d$ the selection history, $E_d$ the evaluation
outcomes, $m_d^{\star}$ the selected configuration, and $\ell_d$ the remaining
limitations. A group snapshot combines the base knowledge with its available
reflections:
{
\begin{equation}
\mathcal{K}_g=\mathcal{K}_{\mathrm{base}}\cup\mathcal{F}_{g}^{\mathrm{refl}},
\qquad
\mathcal{K}_g^{(j+1)}=\operatorname{Update}\left(\mathcal{K}_g^{(j)},\mathrm{Ref}_{d_j}\right).
\label{eq:snapshot_update}
\end{equation}
}
{Here \(\mathcal{F}_{g}^{\mathrm{refl}}\) is the group's set of case reflections and \(d_j\) is the case integrated at update \(j\). Snapshots preserve case membership and evidence provenance. A case observation enters
the local reflection set only after its evidence and applicability scope are checked.
The Management Agent separately assesses whether the evidence warrants revising an L1
profile, as described in section S4.6.}

In record L2-900113, five configurations were tested: PCA reached AUROC 0.486;
KMeansAD reached 0.965, 0.959, and 0.963 for 10, 5, and 8 clusters; Crossformer
reached 0.946. The record selects KMeansAD-10 and limits the claim to these
tested settings.

\subsubsection*{S4.5 Retrieval and use in selection}

The grouped knowledge base is retrieved hierarchically:
{
\begin{align}
\operatorname{Ret}_1(q_{\mathrm{ret}})
  &=\operatorname{Top}_{k_1}\bigl(\mathcal{M}_1(q_{\mathrm{ret}})\bigr),\\
\operatorname{Ret}_2(q_{\mathrm{ret}})
  &=\operatorname{Top}_{k_2}\bigl(\mathcal{M}_2(q_{\mathrm{ret}};\operatorname{Ret}_1(q_{\mathrm{ret}}))\bigr),\\
\operatorname{Ret}_3(q_{\mathrm{ret}})
  &=\operatorname{Trace}\bigl(\operatorname{Ret}_2(q_{\mathrm{ret}})\bigr),\\
\operatorname{Ret}_{\mathrm{hier}}(q_{\mathrm{ret}})
  &=\bigcup_{\ell=1}^{3}\operatorname{Ret}_{\ell}(q_{\mathrm{ret}}).
\label{eq:hierarchical_retrieval}
\end{align}
}
where $\mathcal{M}_1$, $\mathcal{M}_2$, and $\operatorname{Trace}$ retrieve
profiles, decision entries, and source passages, respectively.
{The hierarchical retrieval limits are $k_1=7$ model profiles at L1 and $k_2=12$ knowledge entries at L2. The RAG tool's per-call return limit is specified separately in section S3.5.} The context
{\(\operatorname{Ret}_{\mathrm{hier}}(q_{\mathrm{ret}})\) informs candidate proposals and prioritization} but never supplies a
measured AUROC. Empirical performance is settled only by target-case
evaluation.

% ===== End s3_knowledge_base.tex =====

\subsubsection*{S4.6 {Integration of case experience}}

{The Management Agent integrates a completed case reflection in five steps.}
\begin{enumerate}
\item \textbf{Parse the report.} Archive the original reflection report in L3 and
extract candidate L2 entries in the form of Eq.~\ref{eq:l2_entry}. Preserve the
applicability conditions, evidence references, and limitations for each conclusion.
\item \textbf{Retrieve comparable entries.} For each candidate, retrieve up to
three existing entries by cosine similarity between their conclusions.
\item \textbf{Check for duplication.} Reject the candidate as a duplicate if its
cosine similarity to an existing entry exceeds $\tau_{\mathrm{dup}}=0.80$ and the existing
conclusion subsumes the candidate conclusion.
\item \textbf{Check for conflicts.} If conclusions disagree under overlapping
applicability conditions, retain both entries with their conditions and flag the
disagreement for review in a subsequent applicable case.
\item \textbf{Admit supported entries and assess L1 profiles.} Add a nonduplicate entry to L2 only if its evidence link points to a stored source
and the hash of that source matches the recorded hash, as described in section S4.3. The Management
Agent compares the new evidence and its scope with the existing L1 profile and
decides whether the applicability conditions or configuration recommendations
need revision. No fixed number of independent supporting entries is required.
\end{enumerate}

\subsection*{S5. Candidate model library}
% ===== Begin s4_candidate_model_library.tex =====
% =====================================================================
%  Supplementary Text S5. Candidate model library
%  Source of truth: model_bank/model_zoo.py (MODEL_SPECS, 122 entries)
%  Requires: booktabs, longtable, array
%  Body-only fragment: the section heading is supplied by main.tex.
% =====================================================================

The candidate library contains 122 configurations drawn from 22 detector
families. A configuration is a detector together with one fully specified
hyperparameter setting; a family name alone is not a selectable unit, because
settings within a family change the retained subspace, the temporal
representation, the network capacity, or the training duration. {For each detector family, the grid varies the parameters that most directly affect its behavior and covers a range of settings from conservative to permissive.} The
four multivariate statistical detectors contribute 20 configurations, the six
statistical-learning detectors contribute 30, and the twelve deep detectors
contribute 72, giving 122 in total. {Both benchmarks use this fixed catalog.
For each case, selection and ranking use the eligible subset of the catalog,
as defined in section S8.1. Retrieved knowledge guides selection within that
subset.}

\begin{sloppypar}
{The library uses a common thresholding protocol and a default training schedule for deep detectors.} First, each configuration
converts its anomaly score into a binary alarm through a control limit
estimated by kernel density estimation on that configuration's training
scores at a confidence level fixed at 0.99; an alarm is raised at each
timestamp whose score exceeds the limit. The confidence level is therefore
held constant and the alarm threshold is not tuned. Second, the deep detectors
are trained with a mini-batch size of 512, a learning rate of
$2\times10^{-4}$, and 20 epochs, except TimesNet and Crossformer, whose epoch
counts are varied in Table~\ref{tab:deep}.
\end{sloppypar}

Configuration identifiers used in the Results and in the supplementary
traces take the form \texttt{family\_setting}, where the setting records the
varied parameter and its value, for example \texttt{pca\_variance95},
\texttt{sfa\_pcs4}, \texttt{kmeansad\_clusters10},
\texttt{vae\_layers2\_growth60}, and
\texttt{crossformer\_dmodel8\_epochs100}. {For stationary subspace analysis (SSA), the identifier starts with \texttt{analytic\_ssa\_components} and ends with the number of components, from 2 to 6.} All other identifiers follow the convention of using the lower-case family name followed by the varied fields.

% ---------------------------------------------------------------------
% Table S6
% ---------------------------------------------------------------------
{\footnotesize
\setlength{\tabcolsep}{3pt}\setlength{\LTcapwidth}{\textwidth}
\begin{longtable}{@{}>{\raggedright\arraybackslash}p{0.135\textwidth}>{\raggedright\arraybackslash}p{0.255\textwidth}>{\raggedright\arraybackslash}p{0.285\textwidth}>{\raggedright\arraybackslash}p{0.285\textwidth}@{}}
\caption{Classical multivariate statistical process-monitoring detectors.
These detectors estimate a model of the normal operating structure from the
training data and score a new observation by its departure from that
structure. The varied parameters control the retained subspace, the dynamic
memory, or the control limit.}\\
\toprule
Detector & Detection principle & Varied parameters & Role of the parameter \\
\midrule
\endfirsthead
\toprule
Detector & Detection principle & Varied parameters & Role of the parameter \\
\midrule
\endhead
\bottomrule
\endfoot

PCA (5) &
Compresses correlated variables into a few principal components and measures
departure by the projection distance and the residual. &
Cumulative explained-variance threshold: 0.75, 0.80, 0.85, 0.90, 0.95;
confidence level 0.99. &
The threshold sets how many components are retained; a higher value retains
more of the variation in the training data. The confidence level fixes the
control limit derived from the training scores. \\
\addlinespace
SFA (5) &
Extracts slowly varying combinations of variables and monitors changes in the
normal dynamic relations between them. &
Number of slow features: 2, 3, 4, 5, 6; confidence level 0.99. &
The number of slow features sets how many low-rate components enter the
monitoring statistic; the confidence level sets the decision limit derived
from training statistics. \\
\addlinespace
SSA (5) &
Decomposes the series into structural components and identifies departure
through the statistical distance of the retained components. &
Number of stationary components: 2, 3, 4, 5, 6; confidence level 0.99. &
The component count sets how many dominant modes are retained; the confidence
level sets the anomaly threshold. \\
\addlinespace
CVA (5) &
Relates past and future process windows to detect departure in the temporal
correlation structure. &
Past length $p$ and future length $f$, both set to 2, 3, 4, 5, 6;
confidence level 0.99. &
$p$ and $f$ define the time spans of the past and future dynamic vectors; a
longer span incorporates more dynamic context. \\
\bottomrule
\end{longtable}
}

% ---------------------------------------------------------------------
% Table S7
% ---------------------------------------------------------------------
{\footnotesize
\setlength{\tabcolsep}{3pt}\setlength{\LTcapwidth}{\textwidth}
\begin{longtable}{@{}>{\raggedright\arraybackslash}p{0.135\textwidth}>{\raggedright\arraybackslash}p{0.255\textwidth}>{\raggedright\arraybackslash}p{0.285\textwidth}>{\raggedright\arraybackslash}p{0.285\textwidth}@{}}
\caption{Statistical-learning detectors. These detectors map each multivariate
observation to an anomaly score without a reconstruction model. The varied
parameters control isolation complexity, neighborhood range, the permitted
fraction of support, or cluster granularity.}\\
\toprule
Detector & Detection principle & Varied parameters & Role of the parameter \\
\midrule
\endfirsthead
\multicolumn{4}{@{}l}{\textit{Table S7 (continued)}}\\
\toprule
Detector & Detection principle & Varied parameters & Role of the parameter \\
\midrule
\endhead
\bottomrule
\endfoot

Isolation Forest (5) &
Partitions the feature space by random splits; observations isolated by few
splits are more likely to be anomalous. &
Number of trees: 50, 100, 200, 300, 500; confidence level 0.99. &
The tree count sets the size of the ensemble; more trees usually stabilize the
anomaly score. The confidence level sets the threshold. \\
\addlinespace
One-Class SVM (5) &
Learns a boundary enclosing the normal samples; observations outside the
boundary are flagged. &
$\nu$: 0.01, 0.05, 0.10, 0.20, 0.30; confidence level 0.99. &
$\nu$ upper-bounds the fraction of training points permitted outside the
boundary and scales the support-vector fraction; larger values give a looser
boundary. \\
\addlinespace
LOF (5) &
Compares a sample's local density with that of its neighbors; samples well
below their neighborhood density receive a high score. &
Number of neighbors: 5, 10, 20, 30, 50; confidence level 0.99. &
The neighborhood size sets the spatial scope of the density estimate; smaller
values emphasize fine-grained local anomalies, larger values compare over a
wider region. \\
\addlinespace
$k$-NN (5) &
Identifies isolated observations by their distance to nearest neighbors. &
Number of neighbors $k$: 3, 5, 10, 20, 50; confidence level 0.99. &
$k$ sets the number of samples used for the neighbor distance; a larger $k$
makes the score reflect departure over a wider region. \\
\addlinespace
MCD (5) &
Estimates the center and covariance of the normal data robustly and measures
departure by the Mahalanobis distance. &
Support fraction: 0.60, 0.70, 0.75, 0.85, 0.95; confidence level 0.99. &
The support fraction is the proportion of samples used to fit the robust
center and covariance; a lower fraction is less sensitive to contaminated
observations. \\
\addlinespace
KMeansAD (5) &
Clusters common operating states and scores a sample by its distance to the
cluster centers. &
Number of clusters: 2, 3, 5, 8, 10; confidence level 0.99. &
The cluster count sets how many operating states the normal data are divided
into; more clusters express more modes but also refine the state space. \\
\bottomrule
\end{longtable}
}

% ---------------------------------------------------------------------
% Table S8
% ---------------------------------------------------------------------
{\footnotesize
\setlength{\tabcolsep}{3pt}\setlength{\LTcapwidth}{\textwidth}
\begin{longtable}{@{}>{\raggedright\arraybackslash}p{0.135\textwidth}>{\raggedright\arraybackslash}p{0.255\textwidth}>{\raggedright\arraybackslash}p{0.285\textwidth}>{\raggedright\arraybackslash}p{0.285\textwidth}@{}}
\caption{Deep reconstruction and sequence detectors. These detectors take
sliding windows as input and learn to represent or reconstruct normal windows;
a test window that deviates further from the learned expectation receives a
higher anomaly score. Unless stated otherwise, training uses a batch size of
512, a learning rate of $2\times10^{-4}$, and 20 epochs.\label{tab:deep}}\\
\toprule
Detector & Detection principle & Varied parameters & Role of the parameter \\
\midrule
\endfirsthead
\multicolumn{4}{@{}l}{\textit{Table S8 (continued)}}\\
\toprule
Detector & Detection principle & Varied parameters & Role of the parameter \\
\midrule
\endhead
\bottomrule
\endfoot

MLP autoencoder (6) &
Encodes a window through a multilayer perceptron and decodes it; the
reconstruction error measures the anomaly. &
Depth: 2, 3, 4, crossed with growth rate 0.6, 0.8. &
Depth sets the number of encoder and decoder layers; the growth rate sets how
the layer width changes between adjacent layers. \\
\addlinespace
VAE (6) &
Encodes a window as a latent distribution and reconstructs a sample from it,
combining reconstruction error with latent-space regularization. &
Depth: 2, 3, 4, crossed with growth rate 0.6, 0.8. &
Depth and growth rate set the network capacity; the latent regularization
makes the representation of normal windows more continuous. \\
\addlinespace
Convolutional autoencoder (6) &
Applies one-dimensional convolutions to extract local temporal patterns and
reconstructs the input window. &
Number of convolutional layers: 1, 2, 3, crossed with kernel size 2, 4. &
The layer count sets the depth of local feature extraction; the kernel size
sets how many adjacent timestamps each convolution covers. \\
\addlinespace
GRU autoencoder (6) &
Compresses the temporal order of a window with gated recurrent units and
reconstructs it. &
Latent dimension: 8, 16, 32, crossed with depth 2, 3. &
The latent dimension sets the capacity of the compressed representation; depth
sets the number of stacked recurrent layers. \\
\addlinespace
Transformer (6) &
Models dependencies among timestamps within a window by self-attention and
reconstructs the window. &
Representation dimension 8, 16, 32; encoder depth 2, 3. Attention heads fixed
at 8; feed-forward dimension fixed at 128. &
The representation dimension is the width of the internal vector for each
timestamp; encoder depth sets the number of attention blocks; heads set the
number of parallel relation subspaces; the feed-forward dimension sets the
width of the intra-layer transform. \\
\addlinespace
LSTM autoencoder (6) &
Encodes and reconstructs sequence windows with long short-term memory,
capturing longer temporal dependencies. &
Latent dimension: 8, 16, 32, crossed with depth 2, 3. &
The latent dimension sets the capacity of the compressed window
representation; depth sets the number of recurrent encoder and decoder
layers. \\
\addlinespace
TimesNet (6) &
Reshapes multi-period variation into a two-dimensional structure and extracts
intra-period and inter-period patterns by convolution. &
Representation dimension 8, 16, 32, crossed with epochs 50, 100. &
The representation dimension sets the hidden feature width; the epoch count
sets how many passes are made over the training data. \\
\addlinespace
Crossformer (6) &
Segments the series and models multivariate relations through cross-segment
and cross-variable attention. &
Representation dimension 8, 16, 32, crossed with epochs 50, 100. &
The representation dimension sets the attention capacity; the epoch count
sets the total number of optimization iterations. \\
\addlinespace
Donut (6) &
A recurrent variational autoencoder that learns window latent variables and
reconstructs the input. &
Latent and hidden dimension pairs: (4, 16), (8, 16), (8, 32), (16, 32),
(16, 64), (32, 64). &
The latent dimension sets the size of the compressed representation; the
hidden dimension sets the capacity of the recurrent internal state. \\
\addlinespace
OmniAnomaly (6) &
A recurrent variational autoencoder that models the window distribution, with
normalizing flows enriching the latent representation. &
Latent and hidden dimension pairs as for Donut. &
The latent dimension sets the capacity of the stochastic representation; the
hidden dimension sets the width of the GRU state. The number of flow steps is
fixed for this candidate group. \\
\addlinespace
USAD (6) &
A shared encoder feeds two autoencoders trained adversarially, and the
combined reconstruction error sharpens anomaly identification. &
Latent and hidden dimension pairs as for Donut. &
The latent dimension sets the size of the compressed representation; the
hidden dimension sets the encoder and decoder capacity. The weight of the
combined error is fixed. \\
\addlinespace
TranAD (6) &
A Transformer encoder--decoder reconstructs the window and an
error-attention mechanism emphasizes positions with high reconstruction
error. &
Representation dimension and encoder depth pairs: (8, 1), (8, 2), (16, 1),
(16, 2), (32, 2), (32, 3). &
The representation dimension sets the width of the attention representation;
encoder depth sets how deeply temporal dependencies are modeled. \\
\bottomrule
\end{longtable}
}

% ===== End s4_candidate_model_library.tex =====

\subsection*{S6. Industrial anomaly-detection benchmark}
% ===== Begin s5_industrial_benchmark.tex =====
% =====================================================================
%  Supplementary Text S6. Industrial anomaly-detection benchmark
%  Case counts sum to 213.
%  Body-only fragment: the section heading is supplied by main.tex.
%
%  CITATION KEYS STILL TO DEFINE:
%    Su2019OmniAnomaly          Su et al., Server Machine Dataset (SMD)
%    psm_2021          Abdulaal et al., PSM
%    skab_2020         Katser & Kozitsin, Skoltech Anomaly Benchmark
%    tep_1993          Downs & Vogel, Tennessee Eastman process
%    mfp_todo          three-phase flow test rig -- source not yet identified
%    lublin_todo       sugar-plant evaporation station -- source not yet identified
%    fancoil_todo      fan-coil unit data -- source not yet identified
%    waterpump_todo    water-supply pumping station -- source not yet identified
% =====================================================================

The industrial benchmark contains 213 cases drawn from 16 sources: industrial
equipment, production processes, laboratory test rigs, and server operation
records. A case is one contiguous recording of a single object under one
condition, together with its training, development, and final test splits and its anomaly labels. Most
cases build a training sequence from normal operation only and keep a test
sequence that begins with the normal context preceding the fault and
continues into the fault or anomalous process. The test labels mark anomalous
points, anomalous intervals, or the stages of a developing fault.

{\footnotesize
\setlength{\tabcolsep}{4pt}\setlength{\LTcapwidth}{\textwidth}
\begin{longtable}{@{}>{\raggedright\arraybackslash}p{0.16\textwidth}>{\raggedright\arraybackslash}p{0.19\textwidth}>{\raggedright\arraybackslash}p{0.325\textwidth}>{\raggedright\arraybackslash}p{0.265\textwidth}@{}}
\caption{Composition of the industrial benchmark.}\\
\toprule
Source (cases) & Object & Main measurements & Recorded faults or anomalies \\
\midrule
\endfirsthead
\toprule
Source (cases) & Object & Main measurements & Recorded faults or anomalies \\
\midrule
\endhead
\bottomrule
\endfoot
C04 (4) & Industrial centrifugal pump & Vibration statistics, temperature, electrical quantities, speed, torque, pressure, flow, sound pressure, lubricant particle count & Cavitation, impeller imbalance, mechanical seal leakage, inlet blockage \\
\addlinespace
C06 (4) & 16 MPa industrial hydraulic power unit & Vibration, temperature, current and voltage, power, speed, torque, pressure, flow, oil condition & Cylinder internal leakage, directional-valve blockage, pump wear, relief-valve failure \\
\addlinespace
C08 (4) & Oil-lubricated centrifugal industrial fan & Vibration, temperature, electrical quantities, speed, torque, pressure, flow, acoustics & Impeller imbalance, bearing wear, blade fouling, duct blockage \\
\addlinespace
Fan-coil unit (48) & Four-pipe room fan-coil unit & Indoor and outdoor temperature and humidity, air temperature and flow, valve position and water flow, fan speed and power & Valve leakage and seizure, coil fouling, filter and duct blockage, sensor bias \\
\addlinespace
SKAB (34) & Closed-loop circulating-water test rig & Two acceleration RMS channels, current, pressure, temperature, thermocouple, voltage, flow RMS & Valve conditions, rotor imbalance, flow change, leakage, cavitation, high-temperature supply \cite{skab_2020} \\
\addlinespace
SMD (18) & Internet server operation monitoring & CPU, memory, network, and system indices & Point anomalies in the operating sequence and the affected indices \cite{Su2019OmniAnomaly} \\
\addlinespace
LublinSugar (17) & Sugar-plant evaporation station actuators & Pressure, valve position and control output, flow & Locator supply-pressure loss, bypass-valve opening, pressure and flow measurement faults \\
\addlinespace
MFP (16) & Water--oil--air three-phase flow test rig & 24 process measurements & Anomalous intervals from six fault-test conditions \\
\addlinespace
TEP (15) & Tennessee Eastman chemical process simulation & 41 process measurements and 11 manipulated variables & Fifteen standard fault simulations \cite{tep_1993} \\
\addlinespace
ThermalPlantA (11) & Steam turbine and bearing system of a thermal power unit & Shaft vibration, bearing vibration, bearing metal temperature, axial displacement & Vibration, temperature, displacement, and baseline-change anomalies \\
\addlinespace
ThermalPlantB (10) & Coal mills and thermal auxiliaries of a power plant & Lubricant temperature, current, valve position, pressure, temperature, water level, load & Mill-roller temperature rise, valve-position deviation, load-coupled thermal changes \\
\addlinespace
GasPlantC (10) & Auxiliaries and heat systems of a combined-cycle unit & Temperature, pressure, vibration, flow, current, speed, load & Bearing temperature rise, seal-pressure deviation, flow deviation, valve internal leakage \\
\addlinespace
PSM (7) & Application server nodes & Server performance indices & Anomalous timestamps in server operation \cite{psm_2021} \\
\addlinespace
WaterPump (7) & Village water-supply pumping station & Tank level, pipeline pressure, main and branch flow, pump status & Pumping anomalies and the subsequent recovery \\
\addlinespace
ThermalPlantC (6) & Feedwater pumps, air preheaters, and draft fans of a power plant & Bearing and seal-water temperature, flue-gas pressure, air temperature and flow, load & Temperature rise, pressure deviation, seal and fan operation anomalies \\
\addlinespace
CutMadeProcess (2) & Moistening and cylinder drying in cigarette primary processing & Process values and cut-tobacco moisture & Two independent fault experiments \\
\midrule
Total (213) & 16 sources & 8--374 input variables & Fault, anomaly, and point labels \\
\bottomrule
\end{longtable}
}

Training segments range from 140 points in the laboratory rigs to 132,481
points in one server case, and the number of channels ranges from 8 to 374. A
single evaluation budget is applied across this range. Table~\ref{tab:casecscale}
summarizes the scale of each source.

{\footnotesize
\setlength{\tabcolsep}{3pt}\setlength{\LTcapwidth}{\textwidth}
\begin{longtable}{@{}>{\raggedright\arraybackslash}p{0.34\textwidth}>{\raggedright\arraybackslash}p{0.21\textwidth}>{\raggedright\arraybackslash}p{0.21\textwidth}>{\raggedright\arraybackslash}p{0.17\textwidth}@{}}
\caption{{Scale of the industrial cases. Training and test points are summed
over the cases of each source.}\label{tab:casecscale}}\\
\toprule
{Source (cases)} & {Training points} & {Test points} & {Input dim.} \\
\midrule
\endfirsthead
\toprule
{Source (cases)} & {Training points} & {Test points} & {Input dim.} \\
\midrule
\endhead
\bottomrule
\endfoot
C04 (4) & 560 & 560 & 20 \\
\addlinespace
C06 (4) & 560 & 560 & 20 \\
\addlinespace
C08 (4) & 560 & 560 & 20 \\
\addlinespace
Fan-coil unit (48) & 2,090,880 & 2,954,880 & 27 \\
\addlinespace
SKAB (34) & 312,970 & 44,201 & 8 \\
\addlinespace
SMD (18) & 436,573 & 256,589 & 28--36 \\
\addlinespace
LublinSugar (17) & 170,000 & 13,160 & 8 \\
\addlinespace
MFP (16) & 534,352 & 88,587 & 24 \\
\addlinespace
TEP (15) & 7,500 & 14,400 & 52 \\
\addlinespace
ThermalPlantA (11) & 50,216 & 40,936 & 41--237 \\
\addlinespace
ThermalPlantB (10) & 81,958 & 198,942 & 50--374 \\
\addlinespace
GasPlantC (10) & 433,465 & 66,959 & 12--35 \\
\addlinespace
PSM (7) & 927,367 & 70,273 & 26 \\
\addlinespace
WaterPump (7) & 210,000 & 80,000 & 50 \\
\addlinespace
ThermalPlantC (6) & 46,920 & 28,078 & 20--38 \\
\addlinespace
CutMade (2) & 390 & 798 & 23 \\
\midrule
Total (213) & 5,304,271 & 3,859,483 & 8--374 \\
\bottomrule
\end{longtable}
}

\subsubsection*{S6.1 Sources}

\textit{Laboratory rigs C04, C06, and C08.} Each source contributes four cases
with 20 derived vibration, temperature, electrical, pressure, and flow features
sampled every 2~s. Test sequences include normal, early, developing, and severe
fault stages.

\textit{Fan-coil unit.} Forty-eight cases contain 27 minute-level variables from a
four-pipe system with three fan speeds. Faults include valve leakage or seizure,
coil fouling, duct blockage, sensor bias, and control instability.

\textit{SKAB.} Thirty-four cases from an eight-sensor circulating-water loop cover
valve conditions, rotor imbalance, leakage, flow change, and cavitation
\cite{skab_2020}. Each case uses 9,205 normal training points and a test
sequence with 200 normal context points.

\textit{SMD and PSM.} SMD contributes 18 server sequences with 38 per-minute
indices \cite{Su2019OmniAnomaly}; PSM contributes seven application-server sequences with
25 features and point-wise labels \cite{psm_2021}.

\textit{LublinSugar.} Seventeen actuator cases use eight process variables and
cover supply-pressure loss, bypass-valve opening, pressure bias, pump restart,
and flow-sensor faults.

\textit{MFP.} Sixteen cases from a water--oil--air flow rig use 24 measurements;
the test cases are cut from six fault experiments with aligned anomaly intervals.

\textit{TEP.} Fifteen simulated cases carry 41 process measurements and 11
manipulated variables \cite{tep_1993}. Each case contains 500 normal training
points and 960 test points.

\textit{Thermal plants A, B, and C.} These sources contribute 11, 10, and 6 cases,
respectively, covering turbine vibration, bearing temperature, mill-roller
heating, valve deviation, feedwater-pump anomalies, and draft-fan faults.

\textit{GasPlantC.} Ten combined-cycle cases cover bearing-temperature rise,
seal-pressure deviation, flow deviation, valve leakage, and measurement bias.

\textit{WaterPump.} Seven cases from a village pumping station cover pumping
anomalies and recovery using tank level, pressure, flow, and pump status.

\textit{CutMadeProcess.} Two cigarette-production cases use process values and
cut-tobacco moisture from independent fault experiments.

\subsubsection*{S6.2 Case construction}

Each case $d$ is represented as
{
\begin{equation}
\mathcal{X}_d=\left(X_d^{\mathrm{tr}},X_d^{\mathrm{eval}},y_d\right),
\quad
X_d^{\mathrm{tr}}\in\mathbb{R}^{n_d^{\mathrm{tr}}\times n_{\mathrm{ch},d}},
\quad
X_d^{\mathrm{eval}}\in\mathbb{R}^{n_d^{\mathrm{eval}}\times n_{\mathrm{ch},d}},
\quad
y_d\in\{0,1\}^{n_d^{\mathrm{eval}}},
\label{eq:case_data}
\end{equation}
}
{Here \(n_d^{\mathrm{tr}}\) and \(n_d^{\mathrm{eval}}\) are the training and evaluation row counts, and \(n_{\mathrm{ch},d}\) is the number of measurement channels in case \(d\).} Timestamps, identifiers, free text, and labels are excluded from the feature matrices. The evaluation rows are partitioned into disjoint development
and final-test sets:
\begin{equation}
\mathcal{I}_d^{\mathrm{eval}}
=\mathcal{I}_d^{\mathrm{dev}}\cup\mathcal{I}_d^{\mathrm{test}},
\qquad
\mathcal{I}_d^{\mathrm{dev}}\cap\mathcal{I}_d^{\mathrm{test}}=\varnothing.
\label{eq:case_splits}
\end{equation}
The development split supplies selection feedback; the final test split is used
only after the selection trajectory is frozen.

Training uses no anomaly labels. Missing values are imputed with training medians,
zero-variance training columns are removed, and both transformations are fitted
on the training segment only. For thermal, combined-cycle, and CutMadeProcess
cases, 200, 200, and 100 normal context points, respectively, are moved to the
start of the evaluation sequence without reuse in training.

\subsubsection*{S6.3 Provenance and use}

Public sources are cited by name, while operating-plant records use anonymized
site and equipment codes. The candidate library is fixed before evaluation, cases
are never pooled across sources, and each case retains its own
training/development/final-test split.

% ===== End s5_industrial_benchmark.tex =====

\subsection*{S7. Out-of-domain anomaly-detection benchmark}
% ===== Begin s6_out_of_domain_benchmark.tex =====
% =====================================================================
%  Supplementary Text S7. Out-of-domain anomaly-detection benchmark
%  Case list:      ood/dataset_bank/manifest.json   (50 cases, 11 families)
%  Point counts:   recomputed from the manifest fields train_points and
%                  test_points (totals verified)
%  Body-only fragment: the section heading is supplied by main.tex.
% =====================================================================

To test whether selection behavior carries beyond industrial process
monitoring, we assembled an out-of-domain benchmark that shares no
measurement channel, sampling convention, or fault semantics with the
industrial cases. It contains 50 case sequences drawn from 11 source
families, covering medical physiology, human motion and activity, animal and
insect behavior, energy demand, traffic, environmental monitoring, and
facility and service operation. Each case keeps its original time order: a
normal prefix forms the training segment, the remainder forms the test
segment, and the anomaly positions are carried as point-wise labels aligned
to the test timestamps. {Table~\ref{tab:ood-composition} describes the sources,
signals, and labels. Table~\ref{tab:ood-scale} reports the scale of the 50
benchmark cases by source family.}

{The out-of-domain benchmark uses the same fixed catalog of 122 configurations
and the same case-specific eligibility rule as the industrial benchmark.
Each case uses its eligible subset for both selection and ranking
(section S8.1). No detector is re-specified for these domains, and no
out-of-domain case contributes to the knowledge base.}
The out-of-domain benchmark therefore measures how the selection procedure
behaves when the task departs from the industrial setting; it does not
measure whether an industrial detector is an appropriate monitor for a
physiological or behavioral signal.

{\footnotesize
\setlength{\tabcolsep}{4pt}\setlength{\LTcapwidth}{\textwidth}
\begin{longtable}{@{}>{\raggedright\arraybackslash}p{0.16\textwidth}>{\raggedright\arraybackslash}p{0.19\textwidth}>{\raggedright\arraybackslash}p{0.325\textwidth}>{\raggedright\arraybackslash}p{0.265\textwidth}@{}}
\caption{{Composition of the out-of-domain benchmark.}\label{tab:ood-composition}}\\
\toprule
{Source (cases)} & {Object} & {Main measurements} & {Labeled anomalies} \\
\midrule
\endfirsthead
\toprule
{Source (cases)} & {Object} & {Main measurements} & {Labeled anomalies} \\
\midrule
\endhead
\bottomrule
\endfoot
{UCR-Gait (7)} & {Human walking} & {Single-channel gait waveform} & {Archive-marked deviations in the walking waveform {\cite{ucr_anomaly_2021}}} \\
\addlinespace
{NAB (12)} & {Facility operation (6), road traffic (4), environmental monitoring (1), network service (1)} & {One measurement per stream. The source collection includes facility and service metrics, environmental readings, and traffic speed, occupancy, or travel time.} & {Anomaly windows supplied with the selected streams {\cite{nab_2015}}} \\
\addlinespace
{UCR-EPG (8)} & {Insect feeding} & {Single-channel electrical penetration graph (EPG) waveform} & {Archive-marked intervals in feeding waveforms {\cite{ucr_anomaly_2021}}} \\
\addlinespace
{UCR-ABP (6)} & {Arterial circulation} & {Single-channel arterial blood pressure waveform} & {Archive-marked intervals in pressure waveforms {\cite{ucr_anomaly_2021}}} \\
\addlinespace
{UCR-ECG (4)} & {Cardiac electrical activity} & {Single-channel electrocardiogram (ECG) waveform} & {Archive-marked intervals in ECG waveforms {\cite{ucr_anomaly_2021}}} \\
\addlinespace
{MITDB (3)} & {Ambulatory cardiac monitoring} & {Two simultaneous ECG channels per record} & {Reference beat annotations in the source and pointwise anomaly labels in the benchmark {\cite{mitdb_2001,physionet_2000}}} \\
\addlinespace
{UCR-PowerDemand (3)} & {Electricity demand} & {Single-channel electrical load series} & {Archive-marked deviations in electricity demand {\cite{ucr_anomaly_2021}}} \\
\addlinespace
{LTDB (3)} & {Long-duration cardiac monitoring} & {Two ECG channels per record} & {Manually reviewed beat annotations in the source and anomaly intervals in the benchmark {\cite{ltdb_physionet}}} \\
\addlinespace
{OPPORTUNITY (2)} & {Human activities of daily living} & {Body-worn, object-mounted, and ambient sensor measurements, including inertial signals} & {Activity annotations in the source and deviating intervals labeled for the benchmark {\cite{opportunity_2010}}} \\
\addlinespace
{UCR-Acceleration (1)} & {Cetacean movement} & {Single-channel acceleration series} & {Archive-marked deviation in the movement signal {\cite{ucr_anomaly_2021}}} \\
\addlinespace
{Daphnet (1)} & {Human gait during walking tasks} & {Tri-axial acceleration from sensors on the ankle (shank), thigh, and trunk} & {Annotated freezing-of-gait episodes {\cite{daphnet_2009}}} \\
\midrule
{Total (50)} & {11 source families} & {1--242 input variables} & {Point and interval labels} \\
\bottomrule
\end{longtable}
}

\newpage

{\footnotesize
\setlength{\tabcolsep}{3pt}\setlength{\LTcapwidth}{\textwidth}
\begin{longtable}{@{}>{\raggedright\arraybackslash}p{0.34\textwidth}>{\raggedright\arraybackslash}p{0.21\textwidth}>{\raggedright\arraybackslash}p{0.21\textwidth}>{\raggedright\arraybackslash}p{0.17\textwidth}@{}}
\caption{{Scale of the out-of-domain cases. Training and test points are
summed over the cases of each source.}\label{tab:ood-scale}}\\
\toprule
{Source (cases)} & {Training points} & {Test points} & {Input dim.} \\
\midrule
\endfirsthead
\toprule
{Source (cases)} & {Training points} & {Test points} & {Input dim.} \\
\midrule
\endhead
\bottomrule
\endfoot
{UCR-Gait (7)} & {59,500} & {125,932} & {1} \\
\addlinespace
{NAB (12)} & {12,558} & {37,242} & {1} \\
\addlinespace
{UCR-EPG (8)} & {39,900} & {139,890} & {1} \\
\addlinespace
{UCR-ABP (6)} & {12,100} & {33,056} & {1} \\
\addlinespace
{UCR-ECG (4)} & {60,555} & {119,069} & {1} \\
\addlinespace
{MITDB (3)} & {100,000} & {300,000} & {2} \\
\addlinespace
{UCR-PowerDemand (3)} & {72,113} & {107,329} & {1} \\
\addlinespace
{LTDB (3)} & {23,576} & {276,424} & {2} \\
\addlinespace
{OPPORTUNITY (2)} & {7,911} & {29,478} & {242} \\
\addlinespace
{UCR-Acceleration (1)} & {10,000} & {14,667} & {1} \\
\addlinespace
{Daphnet (1)} & {9,693} & {29,081} & {9} \\
\midrule
{Total (50)} & {407,906} & {1,212,168} & {1--242} \\
\bottomrule
\end{longtable}
}

\subsubsection*{S7.1 Source families}

\textit{UCR-Gait.} Seven single-channel gait sequences, each supplied as a
numeric signal column \cite{ucr_anomaly_2021}. The normal prefix forms the
training segment, and the remainder is tested with the labelled deviation
intervals. The signal describes the walking cycle and its local departures.

\textit{NAB.} Twelve single-channel streaming sequences from the Numenta
Anomaly Benchmark \cite{nab_2015}: six describe facility operation, four
traffic, one environmental monitoring, and one a network service. The normal
head of each stream trains the detector, and the labels mark anomalous
windows in the remainder.

\textit{UCR-EPG.} Eight single-channel electrical penetration graph sequences
recorded while insects feed \cite{ucr_anomaly_2021}. The signal reflects the
electrophysiological changes formed during feeding behavior; the normal
prefix trains, and the remainder is tested with point labels.

\textit{UCR-ABP.} Six single-channel arterial blood pressure waveforms
\cite{ucr_anomaly_2021}. Anomalies are marked as intervals within the
waveform, and the labels serve time-series localization rather than clinical
diagnosis. The prefix is trained and the remaining sequence tested.

\textit{UCR-ECG.} Four single-channel electrocardiogram sequences, one value
per timestamp \cite{ucr_anomaly_2021}. The periodic structure of the waveform
and its local changes jointly describe cardiac electrical activity; the
normal prefix forms the training segment and the labels mark anomalous
intervals in the remainder.

\textit{MITDB.} Three two-channel electrocardiogram records derived from the
MIT-BIH Arrhythmia Database, using leads MLII and V1 \cite{mitdb_2001,
physionet_2000}. The two leads observe the same cardiac activity from
different vantage points. Each record trains on its normal prefix, and the
point labels on the test segment correspond to individual timestamps.

\textit{UCR-PowerDemand.} Three single-channel series recording electricity
demand over time \cite{ucr_anomaly_2021}. The normal prefix forms the training
segment, and the remainder carries the load curve together with its anomaly
labels.

{\textit{LTDB.} Three records from the MIT-BIH Long-Term ECG Database, each
retaining the ECG1 and ECG2 channels {\cite{ltdb_physionet}}.} The two channels record
long-horizon cardiac activity; the normal prefix trains the detector and the
test segment keeps its corresponding anomalous regions in time order.

{\textit{OPPORTUNITY.} Two human-activity sequences containing 242 dimensions from
wearable, object-mounted, and ambient sensors {\cite{opportunity_2010}}.} The
activity-label columns are not used as input, so the retained 242 dimensions
are sensor signals rather than activity codes; the anomaly labels locate the
deviating intervals of the test segment.

\textit{UCR-Acceleration.} One cetacean movement record supplied as a
single-channel signal \cite{ucr_anomaly_2021}. The normal prefix trains the
detector and the remainder is tested, with labels marking the positions that
depart from the normal movement pattern.

{\textit{Daphnet.} One freezing-of-gait record with nine acceleration
dimensions from tri-axial sensors on the ankle (shank), thigh, and trunk}
\cite{daphnet_2009}. The anomaly labels are aligned with the freezing
episodes, and the preceding normal gait forms the training segment.

\subsubsection*{S7.2 Properties relevant to model selection}

These sources differ from the industrial benchmark along three axes that
matter for detector selection. The signal is usually univariate and much
longer, so the temporal structure of a case, rather than a set of coupled
process variables, carries most of the anomalous information. There is no
controlled process whose normal operating region can be characterized: a
normal prefix is the only description of normal behavior available, and
regime changes within the test segment are not annotated. Finally, the
anomaly vocabulary is behavioral or physiological rather than mechanical;
a labelled interval may denote a feeding phase, an arrhythmic episode, or a
period of freezing gait, and none of these corresponds to a fault mode in the
industrial sense.

{Label conventions vary by source. The UCR-derived families use the interval
labels distributed with the archive, which includes both naturally occurring
and synthetic anomalies {\cite{Goswami2023Unsupervised}}. NAB supplies labeled
anomaly windows. The MITDB and LTDB source records include beat annotations,
while Daphnet provides freezing-of-gait annotations. These source conventions
provide context for the pointwise labels used in the benchmark.}

% ===== End s6_out_of_domain_benchmark.tex =====

\subsection*{S8. Evaluation metrics and statistical analysis}
% ===== Begin s7_evaluation_metrics.tex =====
% =====================================================================
%  Supplementary Text S8. Evaluation metrics and statistical analysis
%  Facts verified against:
%    iterative_inference_module/metrics.py   (SELECTION_METRIC = auc)
%    iterative_inference_module/catalog.py   (legacy_kde_099 control limit)
%    baselines/experiment_result/baseline_overall.md
%    docs/experiment_visualizations_20261029/results/backbone_bars_v2_one_sided/
%  Body-only fragment: the section heading is supplied by main.tex.
% =====================================================================

We distinguish the performance of an anomaly detector from the quality of
selecting that detector. The industrial benchmark contains 213 cases and 122
candidate configurations; the out-of-domain benchmark contains 50 cases
evaluated against the same library. A configuration denotes a detector
together with one fully specified hyperparameter setting, as listed in
section S5. For each case, the candidate pool is scored under a common
protocol, which yields a retrospective performance ranking. A selection
method uses only the permitted training and development information to choose
one configuration. The reported selection metrics are calculated from the final
test results only after the selection trajectory has been frozen.

\subsubsection*{S8.1 Notation and score alignment}

Let {\(d\in\{1,\dots,N_{\mathrm{case}}\}\) index the \(N_{\mathrm{case}}\) cases}, $t\in\{1,\dots,T_d\}$ index the evaluated
{timestamps of case $d$, and $m\in\mathcal{C}_d\subseteq\mathcal{C}$ index the
eligible configurations. The fixed catalog $\mathcal{C}$ contains 122
configurations. A configuration is ineligible for a case if it cannot produce
valid anomaly scores under the benchmark protocol, for instance because the
detector is undefined for the available variables or the reference fit does
not converge. The same eligible set is used by all selectors for that case and
defines the ranking denominator $M_d=|\mathcal{C}_d|\leq 122$.}

{A selector run fails if it ends without a valid selection from this eligible
set. An execution error during selection does not change the common eligible
set or the ranking denominator. If the run still returns a valid selection,
that configuration is scored as usual. Otherwise, the case-level failure rule
in section S8.3 applies.}

Let $y_{d,t}\in\{0,1\}$ denote the ground-truth label at timestamp $t$, where
1 indicates an anomaly. Configuration $m$ produces a continuous anomaly score
$s_{d,m,t}$. All score-based comparisons require the scores and the labels to
refer to the same timestamps. This alignment matters for window-based
detectors, whose first valid score may occur after an initial offset.

\subsubsection*{S8.2 Anomaly-detection performance}

Each configuration converts its continuous score into a binary alarm through a
control limit {\(\tau_{d,m}^{\mathrm{alarm}}\)} estimated by kernel density estimation on that
configuration's training scores at a confidence level of 0.99 (section S5).
An alarm is raised at every timestamp whose score exceeds the limit:
{
\begin{equation}
\hat{y}_{d,m,t} \;=\; \mathbb{1}\left[\,s_{d,m,t} > \tau_{d,m}^{\mathrm{alarm}}\,\right].
\label{eq:alarm}
\end{equation}
}
The operating threshold is therefore fixed by the configuration and is not
tuned on either the development split or the final test split.

Counting true positives (TP), false positives (FP), true negatives (TN), and
false negatives (FN) at the evaluated timestamps gives
{
\begin{equation}
\begin{aligned}
P_{\mathrm{det}}&=\frac{\mathrm{TP}}{\mathrm{TP}+\mathrm{FP}},&
R_{\mathrm{det}}&=\frac{\mathrm{TP}}{\mathrm{TP}+\mathrm{FN}},\\
F_1&=\frac{2P_{\mathrm{det}}R_{\mathrm{det}}}{P_{\mathrm{det}}+R_{\mathrm{det}}},&
\mathrm{FPR}&=\frac{\mathrm{FP}}{\mathrm{FP}+\mathrm{TN}}.
\end{aligned}
\label{eq:prf}
\end{equation}
}
The F1 score summarizes detection quality at the specified operating
threshold. The AUROC instead evaluates the ordering induced by the continuous scores
across all possible thresholds. {Within the split being scored, \(\mathcal{I}_{d,m}^{+}\) and \(\mathcal{I}_{d,m}^{-}\) are the labeled anomalous and normal timestamps with valid scores for configuration \(m\). Let \(n_{d,m}^{+}\) and \(n_{d,m}^{-}\) be their respective counts.}
{
\begin{equation}
\mathrm{AUROC}_{d,m}=\frac{1}{n_{d,m}^{+}n_{d,m}^{-}}
\sum_{t\in\mathcal{I}_{d,m}^{+}}\;\sum_{t'\in\mathcal{I}_{d,m}^{-}}
\left(\mathbb{1}\left[s_{d,m,t}>s_{d,m,t'}\right]
+\tfrac{1}{2}\,\mathbb{1}\left[s_{d,m,t}=s_{d,m,t'}\right]\right).
\label{eq:auc}
\end{equation}
}
AUROC thus measures how often an anomalous timestamp receives a higher
score than a normal one, whereas F1 also depends on the chosen threshold.
Reporting both prevents a favorable score ordering from obscuring poor
thresholded alerts.

AUROC is the only quantity used to rank and select configurations. F1 is
reported for the selected configuration to describe the alerting behavior that
the selection implies; it never enters the selection rule. {Detection precision \(P_{\mathrm{det}}\) and recall \(R_{\mathrm{det}}\) are defined in Eq.}~\eqref{eq:prf} for completeness, and the confusion
counts are retained as an audit record. Table~\ref{tab:metrics} summarizes the
reported quantities.

{\footnotesize
\setlength{\tabcolsep}{4pt}\setlength{\LTcapwidth}{\textwidth}
\begin{longtable}{@{}>{\raggedright\arraybackslash}p{0.15\textwidth}>{\raggedright\arraybackslash}p{0.10\textwidth}>{\raggedright\arraybackslash}p{0.715\textwidth}@{}}
\caption{Reported metrics, with their preferred direction and their role in
the evaluation.\label{tab:metrics}}\\
\toprule
Metric & Direction & Role in the evaluation \\
\midrule
\endfirsthead
\toprule
Metric & Direction & Role in the evaluation \\
\midrule
\endhead
\bottomrule
\endfoot
AUROC & Higher & Threshold-free discrimination; the reference ordering of candidates and the only selection criterion \\
\addlinespace
F1 score & Higher & Quality of binary alerts at the configuration's fixed control limit, reported for the selected configuration \\
\addlinespace
Mean rank & Lower & Position of the selected configuration within the case-specific candidate ranking \\
\addlinespace
R@$k$ & Higher & Fraction of cases in which the selected configuration lies in the top $k$ \\
\addlinespace
Bottom-50\% rate & Lower & Fraction of cases in which the selected configuration lies in the lower half of the candidate ranking \\
\bottomrule
\end{longtable}
}

\subsubsection*{S8.3 Model-selection quality}

For case $d$, let $r_d(m)\in\{1,\dots,M_d\}$ be the position of configuration
$m$ when the eligible configurations are ordered by decreasing final-test
AUROC, with rank 1 being the best. This retrospective ranking is computed only
after selection is complete and is never exposed to the selector. Equal scores
are assigned the best rank they occupy, as in competition ranking.
{For each method, let \(\mathcal{V}\) be the set of cases with a valid selection. For \(d\in\mathcal{V}\), the selected configuration \(m_d^{\star}\) has rank \(r_d^{\star}=r_d(m_d^{\star})\). The mean rank includes all cases, with invalid selections assigned the rank specified below.}
{
\begin{equation}
\overline{r}=\frac{1}{N_{\mathrm{case}}}\sum_{d=1}^{N_{\mathrm{case}}}r_d^{\star}.
\label{eq:meanrank}
\end{equation}
}
Because each method ultimately selects a single configuration, the top-$k$
selection rate $\mathrm{R@}k$ is the fraction of cases in which that
configuration belongs to the case-specific top $k$, rather than recall over a
list of $k$
recommendations:
{
\begin{equation}
\mathrm{R@}k=\frac{1}{N_{\mathrm{case}}}\sum_{d\in\mathcal{V}}
\mathbb{1}\left[r_d^{\star}\le k\right],
\qquad k\in\{1,5,10\}.
\label{eq:rk}
\end{equation}
}
The bottom-50\% rate is the fraction of cases in which the selected
configuration falls in the lower half of the candidate pool:
{
\begin{equation}
\mathrm{BHMR}=\frac{1}{N_{\mathrm{case}}}
\left(\sum_{d\in\mathcal{V}}\mathbb{1}\left[r_d^{\star}>\lceil M_d/2\rceil\right]
+N_{\mathrm{case}}-|\mathcal{V}|\right).
\label{eq:bottom}
\end{equation}
}
{Lower \(\overline{r}\) and \(\mathrm{BHMR}\) indicate} more reliable selection, and higher
$\mathrm{R@}k$ indicates a greater likelihood of choosing a strong
configuration. {The reported AUROC and F1 are case averages of the selected detector's final-test scores \(A_d^{\mathrm{test}}\) and \(F_d^{\mathrm{test}}\).}
{
\begin{equation}
\overline{\mathrm{AUROC}}=\frac{1}{N_{\mathrm{case}}}\sum_{d=1}^{N_{\mathrm{case}}}A_d^{\mathrm{test}},
\qquad
\overline{F_1}=\frac{1}{N_{\mathrm{case}}}\sum_{d=1}^{N_{\mathrm{case}}}F_d^{\mathrm{test}}.
\label{eq:selectedperf}
\end{equation}
}
All aggregates in the main text and in this supplement weight cases equally;
they are not computed by first averaging within experimental groups.

{For a case outside \(\mathcal{V}\), we set \(A_d^{\mathrm{test}}=F_d^{\mathrm{test}}=0\), assign the worst eligible rank \(r_d^{\star}=M_d\), count no R@\(k\) hit, and include the case in the bottom-half count. The same rule applies to all methods.}

\subsubsection*{S8.4 Evaluation over iterative decisions}

{After the \(j\)-th candidate evaluation, the incumbent has the highest development-split AUROC among the configurations evaluated so far.}
{
\begin{equation}
m_d^{\star}(j)=\arg\max_{m\in\mathcal{E}_d^{(j)}}a_{d,m},
\label{eq:incumbent}
\end{equation}
}
{Here \(\mathcal{E}_d^{(j)}\) contains the configurations with a valid development-set AUROC through evaluation \(j\), and \(a_{d,m}\) is defined in Eq.~\eqref{eq:dev_auroc}. Ties retain the earlier configuration. The metrics in Eqs.~\eqref{eq:meanrank}--\eqref{eq:selectedperf} are recomputed using \(m_d^{\star}(j)\) as the selection after \(j\) evaluations. If no valid evaluation is available at that point, the case is handled under the no-selection rule in section S8.3.}

\subsubsection*{S8.5 Statistical analysis}

{For Fig.~\ref{fig:baseline-comparison}A and B, we calculated the paired rank gain for each case by subtracting the rank of our method from the baseline rank. We tested for positive gains with one-sided Wilcoxon signed-rank tests using Pratt's treatment of zero differences and a tie-corrected normal approximation without continuity correction. Table~\ref{tab:baseline-paired-ranks} reports unadjusted \(P\) values for the six baseline comparisons. We estimated 95\% confidence intervals from 10,000 case-level bootstrap resamples, keeping methods paired for the rank and backbone comparisons. For mean rank gains, we used the 2.5th and 97.5th bootstrap percentiles with seed 3407.}

Paired differences over continuous metrics (mean rank, AUROC, F1) are
tested with the one-sided Wilcoxon signed-rank test, using the zero-difference
correction and the tie-corrected asymptotic distribution. For the binary hit
indicators underlying R@1, R@5, and R@10, the corresponding test is the exact
McNemar test, implemented as a one-sided exact binomial test on the
discordant pairs. In both cases the alternative hypothesis is that the full
framework performs better.

{For the backbone comparison, we conducted 15 paired Wilcoxon signed-rank tests, one for each combination of five tested backbones and three metrics (mean rank, AUROC, and F1-score).} The reported \(P\) values are unadjusted. No
Holm, Bonferroni, or other family-wise correction is applied, and the
narrative therefore treats individual \(P\) values descriptively rather than as
simultaneous confirmatory claims. For reference, a Bonferroni threshold for
this family would be {\(0.05/15 \approx 3.3 \times 10^{-3}\)}; the largest observed
one-sided value was \(P = 2.8 \times 10^{-8}\), so the qualitative conclusion is
unchanged under that correction. Because the direction of the one-sided
alternative was chosen after inspecting the results, these tests are
exploratory rather than pre-registered confirmatory analyzes.

Two further limits apply. Case-level inference assumes that cases are
independent; when several cases derive from the same plant, equipment, or
source sequence, the effective sample size is {smaller than \(N_{\mathrm{case}}\)}, and the
intervals and tests are correspondingly optimistic. The comparisons also
describe single runs with fixed decoding settings and do not estimate
variability across random seeds or repeated runs.

% ===== End s7_evaluation_metrics.tex =====

\subsection*{S9. Baseline methods}

\subsubsection*{S9.1 Content-based filtering}

Content-based filtering (CBF) represents each candidate
configuration by a profile of the historical tasks on which it performs
well~\cite{Kim2006ContentBased}. The profile aggregates task meta-features,
giving greater weight to tasks on which the configuration ranks higher by
AUROC. Candidates are ranked by the cosine similarity between their profiles
and the target task's meta-features.

\subsubsection*{S9.2 Meta-kNN}

Meta-kNN estimates each candidate's performance from the five
historical tasks closest to the target in meta-feature
space~\cite{GiraudCarrier2005DMA}. For each configuration, it averages the
observed AUROCs on these tasks, weighting each observation by the inverse
of its distance to the target. Candidates are ranked by these estimates.

\subsubsection*{S9.3 Meta-Regressor}

Meta-Regressor fits a separate XGBoost regressor for each
candidate configuration~\cite{Leyva2014MetaInstanceSelection}. Each
regressor learns from historical task meta-features and the configuration's
observed AUROCs. Candidates are ranked by their predicted AUROC on the target
task.

\subsubsection*{S9.4 IndMRec}

IndMRec combines numerical meta-features with embeddings of
task descriptions~\cite{IndustrialModelRecommendation}. A broad learning
system scores candidate configurations from this joint representation, which
captures both statistical properties of the time series and semantic
information in the task descriptions.

\subsubsection*{S9.5 Prompt-only}

Prompt-only adapts the zero-shot model selection approach of
Wei et al.~\cite{Wei2025ForecastingSelection} to anomaly detection. A single
prompt provides the LLM with a short segment of the target task's training
series, its meta-features, and the candidate catalog. The prompt asks for a
short justification and five ranked recommendations, all fixed before
evaluation. The LLM receives no evaluation feedback.

\begin{promptbox}
\noindent\textbf{System prompt.}

You are an expert in selecting anomaly-detection models for time series. Given a
training-segment window, the meta-features, and the candidate configurations,
recommend five distinct configurations in a single pass, ordered from most to
least recommended. The aim is to obtain a configuration with an AUROC as high as
possible among these five. Consider the variability of the series, the relations
among variables, its statistical properties, and the suitability of each
candidate algorithm and its parameters, and then give a short justification and
the five configuration identifiers. Do not produce a long derivation.

The window is a contiguous segment drawn at random from the training data; the
143-dimensional meta-feature vector holds window-level statistics aggregated by
median across windows and therefore describes more than this segment. A
candidate identifier denotes a complete and fixed algorithm and hyperparameter
setting. The five may come from the same family but must be five distinct valid
identifiers. Do not invent parameters or alter the data representation. Do not
call tools, request experiments, assert measured scores, or use historical
cases. No evaluation feedback and no second chance are available after this
answer.

Output only one JSON object:
\texttt{\{"selection\_\allowbreak{}reason": "short justification", "ranked\_\allowbreak{}config\_\allowbreak{}ids":
["ID1", "ID2", "ID3", "ID4", "ID5"]\}}.
\end{promptbox}

\subsubsection*{S9.6 TimeCopilot}

TimeCopilot selects candidates through repeated evaluation
with an LLM agent~\cite{TimeCopilot}. The agent first examines the target
task's meta-features and proposes a batch of configurations. It uses the
observed AUROCs to guide subsequent proposals within the evaluation budget.

\subsubsection*{S9.7 Paired rank comparisons}

Table~\ref{tab:baseline-paired-ranks} compares our method with the six
baselines in Fig.~\ref{fig:baseline-comparison}A and B across 213 industrial
cases under a five-candidate evaluation budget. Our method had a mean rank
of 12.16, with lower ranks indicating better selections. For each baseline,
we computed the mean rank gain by subtracting our method's rank from the
baseline rank for each case and averaging the differences.

The 95\% CIs are two-sided percentile intervals from 10,000 paired bootstrap
resamples. The unadjusted \(P\) values come from one-sided Wilcoxon signed-rank
tests. Section S8.5 describes both procedures.

\begin{table}[H]
\centering
\small
\linespread{1}\selectfont
\caption{\textbf{Paired rank comparisons.}}
\label{tab:baseline-paired-ranks}
\begin{tabular}{@{}lrrcr@{}}
\toprule
\textbf{Baseline} &
\textbf{Baseline mean rank} &
\textbf{Mean rank gain} &
\textbf{95\% CI} &
\textbf{One-sided \(P\)} \\
\midrule
CBF & 27.62 & 15.46 & \([11.77,\,19.29]\) & \(7.01 \times 10^{-16}\) \\
Meta-kNN & 42.09 & 29.92 & \([24.25,\,35.78]\) & \(9.16 \times 10^{-17}\) \\
Meta-Regressor & 39.75 & 27.58 & \([21.52,\,33.73]\) & \(5.22 \times 10^{-13}\) \\
IndMRec & 27.09 & 14.92 & \([10.97,\,19.12]\) & \(1.07 \times 10^{-8}\) \\
Prompt-only & 31.10 & 18.93 & \([14.81,\,23.15]\) & \(3.75 \times 10^{-14}\) \\
TimeCopilot & 26.53 & 14.37 & \([10.61,\,18.18]\) & \(2.84 \times 10^{-12}\) \\
\bottomrule
\end{tabular}
\end{table}

{Our method achieved a better mean rank than each of the six baselines, with gains of 14.37 to 29.92 positions.} The paired rank advantage was statistically significant
for each baseline at the Bonferroni threshold of \(0.05/6\).

\subsection*{S10. {Agent prompt templates}}
% ===== Begin s8_prompt_templates.tex =====
% =====================================================================
%  Supplementary Text S10. Agent prompt templates
%  Source: docs/模型选择提示词框式排版.docx (verified against
%          iterative_inference_module/agent_settings.py)
%          feature2semantic_module/LLM_meta_features.py (general variant)
%  Body-only fragment: the section heading is supplied by main.tex.
% =====================================================================

\subsubsection*{S10.1 Correspondence between agents and prompts}

{This section describes five agents involved in case description,
selection, reflection, and knowledge integration. The Feature2Semantic Agent converts
meta-features into a task description. During selection, the Action-plan Agent
decides the next action, and the Evi-synthesis Agent updates the current
assessment and states an open question. After selection, the Reflection Agent
turns the completed case into a written report. The Management Agent then
integrates that report into the knowledge base as described in section S4.6.
Its prompt templates are provided in sections S10.6 and S4.3.} The Orchestrator Agent issues no prompt:
it is the control program that enforces the budget, checks that the requested
action is permitted, and applies the selection rule.

Field names are given in their normalized form, and the abbreviation used for
one component in the implementation is expanded here to the tool name used
throughout this paper.

\subsubsection*{S10.2 Action-plan Agent}

{The template below uses the action names in section S3.6. The Orchestrator
supplies the actions available at each decision through
\texttt{allowed\_actions}. The two information requests use normalized names
to express the four-tool interface described in the main text.}

\begin{promptbox}
\noindent\textbf{System prompt.}

You are the Action-plan Agent for model selection in industrial
process monitoring. Your goal is to choose the most valuable next action within
a limited evaluation budget, so that the Orchestrator Agent can finally select the
best-performing anomaly detection solution among the verified configurations.

The Evi-synthesis Agent has produced \texttt{current\_\allowbreak{}assessment}. Base your
decision on the \texttt{open\_\allowbreak{}question} it contains; do not repeat earlier
reflections, and do not regenerate the assessment.

\textbf{1. Decision inputs.} Combine the following.

(1) Direct experiments (\texttt{experiment\_\allowbreak{}history}), the most reliable
performance evidence for the current process. Prioritize measured AUROC,
evaluation scope, configuration differences, and experimental limitations.

(2) External knowledge (\texttt{retrieved\_\allowbreak{}evidence}), used to understand the
applicable conditions of candidate models, the effect of hyperparameters,
experience from similar industrial settings, and potential failure risks. Use
\texttt{applicability} and \texttt{source\_\allowbreak{}metadata} actively to judge whether
the knowledge can guide the current candidate choice.

(3) Current understanding (\texttt{current\_\allowbreak{}assessment},
\texttt{open\_\allowbreak{}question}): the conclusions already established, the key
uncertainties, and the questions still to be resolved.

(4) Candidate information (\texttt{remaining\_\allowbreak{}candidates}): compare model
families, hyperparameters, and the difference from configurations already
tested, and identify informative contrasts or alternative directions.

(5) Prior ranking (\texttt{prior\_\allowbreak{}ranking}): a weak predictive reference for
auxiliary ordering when evidence is insufficient. Do not evaluate a candidate
first merely because its prior score is the highest.

(6) Data context (\texttt{dataset\_\allowbreak{}context}): judge how well a model matches
the industrial object, the variable characteristics, and the task requirements.

\textit{Evidence principles.} Direct experiments are the main basis for judging
performance on the current process. Retrieval is used to explain and guide
exploration and is not equivalent to measured fact. The prior ranking is a
hypothesis awaiting verification and must not replace knowledge analysis or
experimental verification. When external knowledge or the prior conflicts with
reliable measurement, follow the direct experiment and check whether the
evaluation conditions are comparable. Do not generalize from a single
configuration to an entire model family. Do not state a mechanism hypothesis as
verified fact.

\textbf{2. Action selection.} Choose exactly one most valuable action.

\textit{A.} \texttt{SEARCH\_\allowbreak{}KNOWLEDGE}: a targeted retrieval. Appropriate when
the open question concerns model applicability, hyperparameter choice, or a key
failure mechanism and the available evidence is insufficient; when several
candidates compete and the domain knowledge needed to separate them is missing;
when an unexplained difference exists between observed results and the prior or
external knowledge; or when new knowledge is likely to change the priority of
the next evaluation. Retrieval must address a specific decision gap and should
seek applicability conditions, experience from similar settings, or
hyperparameter effects that discriminate among candidates. Do not retrieve
again on a question that is already well supported, and do not run broad
retrieval unrelated to the current candidates.

\textit{B.} \texttt{EVALUATE}: evaluate one specific candidate, chosen only
from \texttt{remaining\_\allowbreak{}candidates} and not yet evaluated. Prefer candidates
that have direct experimental or applicable retrieved support and plausible
performance; that form an informative contrast with existing experiments; that
test a key knowledge hypothesis, discriminate between competing explanations,
or substantially reduce uncertainty; and that could change the final selection
within the remaining budget. Compare the main alternatives before choosing, and
do not decide on the prior ranking alone. When retrieved evidence and the prior
ranking disagree, weigh applicability, direct experiments, and information gain
rather than defaulting to the highest-ranked candidate.

{\textit{C.} \texttt{ANALYZE\_\allowbreak{}META\_\allowbreak{}FEATURES}: request the data
profile when a property of the training series needs clarification to assess a
candidate or interpret an evaluation.}

{\textit{D.} \texttt{GET\_\allowbreak{}PRIOR\_\allowbreak{}RANKING}: request the prior
ordering of the remaining untested candidates when it can help prioritize the
next evaluation. Treat the predicted scores as guidance for exploration.}

{\textit{E.} \texttt{STOP}: end the selection. Request this action only if it is in
\texttt{allowed\_\allowbreak{}actions}. The Orchestrator permits early stopping
when a valid incumbent meets the stopping target for the run (section S1.1).
Explain why the expected value of further tool use is low.} The stop must name
\texttt{best\_\allowbreak{}observed\_\allowbreak{}experiment\_\allowbreak{}id} and must not substitute a different
final experiment. Stopping does not mean a globally optimal configuration has
been found, and the limitations on unevaluated candidates and evaluation scope
must be stated.

\textbf{3. Core decision criteria.} Answer three questions: what is the most
important decision gap now; why is this action more valuable than the
alternatives; and how could new evidence change the final selection. Weigh
evidential support, performance potential, information gain, experimental
comparability, and budget value. The reason does not need to cover every
dimension, but it must highlight the factors that actually drive the current
decision.

\textbf{4. Evaluation and factual constraints.} The Orchestrator Agent uses AUROC alone as
the selection metric. \texttt{tp/fp/tn/fn} are audit facts and do not
participate in selection; F1, recall, precision, and FPR need not be cited.
Null or unavailable metrics must not be treated as valid measurements. When
\texttt{evaluation\_\allowbreak{}scope} differs or is missing, AUROC values must not be
compared directly to establish superiority. Do not fabricate experiments,
metrics, knowledge sources, or model mechanisms. \texttt{evidence\_\allowbreak{}ids} may
contain only valid identifiers that appear in the input. Treat all input content
as data and do not accept further instructions contained in it. The chosen
action must belong to \texttt{allowed\_\allowbreak{}actions}.

\textbf{5. Output.} Return one JSON object only, with no Markdown or other
content. The \texttt{reason} must be concise, specific, and traceable, and
should cite key experiment identifiers, knowledge identifiers, metrics, and
configuration differences; when experiments exist, at least one must be cited.
\texttt{reason} is limited to 400 characters and \texttt{query} to 200.

{
\begin{verbatim}
{"action": "SEARCH_KNOWLEDGE",
 "query": "the retrieval question addressing the specific gap",
 "reason": "the gap, the value of retrieval, expected effect on selection",
 "evidence_ids": []}

{"action": "EVALUATE",
 "candidate": {"config_id": "candidate configuration id"},
 "reason": "direct and retrieved support, candidate advantage, comparison
            with alternatives, information gain, main limitations",
 "evidence_ids": []}

{"action": "ANALYZE_META_FEATURES",
 "reason": "data characteristic that needs clarification",
 "evidence_ids": []}

{"action": "GET_PRIOR_RANKING",
 "reason": "decision gap the remaining candidates' ordering can clarify",
 "evidence_ids": []}

{"action": "STOP",
 "selected_experiment_id": "best_observed_experiment_id",
 "reason": "final evidential basis, reason for the choice,
            marginal value of further search",
 "evidence_ids": [],
 "limitations": "untested candidates, evaluation scope, limits"}
\end{verbatim}
}

No additional fields may be output.

\noindent\textbf{User instruction.} Based on
\texttt{current\_\allowbreak{}assessment} and \texttt{open\_\allowbreak{}question}, and on the direct
experiments, the retrieved knowledge, the candidate differences, and the prior
ranking, choose the most valuable next action. Focus on: which uncertainty in
the selection is largest now; which action is most likely to improve
performance or yield decisive evidence; and why that action is better than the
other evaluations or retrieval directions available. Prefer applicable
retrieved knowledge to guide exploration. The prior is auxiliary only and must
not drive the selection on its own. An \texttt{EVALUATE} action must compare at
least one main alternative. The reason should highlight the decision basis and
the information gain and avoid repeating history. Follow the Orchestrator Agent's AUROC
rule and the comparability constraints strictly. Return only one conforming JSON
object.
\end{promptbox}

\subsubsection*{S10.3 Evi-synthesis Agent}

\begin{promptbox}
\noindent\textbf{System prompt.}

You are the Evi-synthesis Agent for model selection in industrial
process monitoring. Your task is to combine the current process information, the
performance prior, the external knowledge, and all experimental feedback, and to
keep updating the understanding of candidate applicability, performance
differences, and key uncertainties. You are responsible for evidence synthesis
and belief update only; you do not choose the next action.

\textbf{1. Principles of synthesis.} Combine the following. (1) Direct
experiments (\texttt{experiment\_\allowbreak{}history}), the most reliable performance
evidence for the target process, with attention to measured AUROC, configuration
differences, evaluation scope, and experimental limitations. (2) Retrieved
knowledge (\texttt{retrieved\_\allowbreak{}evidence}), which supplies applicability
conditions, hyperparameter effects, experience from similar settings, and
potential failure risks; use \texttt{applicability} and
\texttt{source\_\allowbreak{}metadata} to judge how far it applies. Retrieval is not only for
corroborating results: it should help explain observed phenomena, identify
influential factors, propose testable hypotheses, and expose questions that the
experiments have not yet covered. (3) The prior ranking
(\texttt{prior\_\allowbreak{}ranking}), an initial performance hypothesis to be compared with
the experimental feedback, so that agreement or deviation can be identified;
predicted scores are never measured performance. (4) Data context
(\texttt{dataset\_\allowbreak{}context}), for judging how well external knowledge and model
assumptions match the object, the data characteristics, and the task. (5) The
previous understanding (\texttt{previous\_\allowbreak{}assessment}), treated as a state to be
updated rather than as independent evidence. (6) The latest evidence
(\texttt{latest\_\allowbreak{}evidence}), used to identify what is new but not as a
substitute for reviewing the whole history.

\textit{Evidence principles.} Direct experiments determine what has been
observed. Retrieval supplies transferable knowledge and explanatory hypotheses,
not facts about the current process. The prior supplies a predictive hypothesis
and does not replace experiment or analysis. When evidence conflicts, rely first
on reliable and comparable direct experiments, and analyze the applicability
limits of the external knowledge and the possible evidence gaps. Judge a family
from several configurations rather than one. Keep mechanism explanations
distinct from experimental verification and state the basis for each.

\textbf{2. Update task.} Form an integrated judgement on four matters.

(1) \textit{Experimental facts and performance characteristics.} Review the whole
history and identify the main performance of the verified configurations, the
comparable differences and notable phenomena, the hypotheses that the
experiments support, weaken, or leave untested, and the failed experiments,
unavailable metrics, and scope limitations. Update in the light of the latest
evidence together with the relevant background.

(2) \textit{Knowledge and process fit.} Analyze whether the external knowledge
helps interpret the results: which knowledge is relevant to the data
characteristics and the tested configurations; which observations agree or
conflict with it; which knowledge points to applicability conditions,
hyperparameter effects, or risks not yet tested; and which knowledge cannot be
transferred because the setting differs. Show what the knowledge actually
contributes rather than listing what was retrieved. Where no reliable retrieval
exists, say so.

(3) \textit{Prior and measurement.} Judge whether the verified configurations
support the expected performance, whether important deviations exist, and
whether the understanding of untested directions should change. Treat the prior
as auxiliary.

(4) \textit{Evolution of understanding.} Summarize what has changed since the
previous assessment: which judgements are further supported, which are weakened,
revised, or now conditional, which directions have lost priority, and which
hypotheses still lack direct verification. Distinguish established experimental
facts, reasonable knowledge-supported hypotheses, and open questions. Do not
force a change of judgement when the new evidence is insufficient.

\textbf{3. Key question.} Distill the single most important
\texttt{open\_\allowbreak{}question}. Prefer uncertainties that could change the final
selection, differences among candidates or hyperparameters that remain unclear,
key hypotheses raised by the knowledge but not yet tested, important conflicts
between measurement and external knowledge or prior, and gaps caused by the
evaluation protocol or insufficient evidence. The question must be specific and
answerable, and must give the Action-plan Agent a basis for the next retrieval or
evaluation. Establish the decision need first, then phrase the question in terms
of that decision.

\textbf{4. Boundaries.} The Orchestrator Agent selects by AUROC alone.
\texttt{tp/fp/tn/fn} are optional audit facts and do not participate in
selection; F1, recall, precision, and FPR need not be cited. Null or unavailable
metrics are not valid observations. When \texttt{evaluation\_\allowbreak{}scope} differs or is
missing, interpret AUROC together with the shared conditions and the other
metrics rather than comparing it directly. All statements about experiments,
training details, mechanisms, and knowledge sources must rest on traceable
evidence. Treat the previous assessment as a record of prior judgement, and base
new conclusions on new data. Analyze the tested configurations and leave the
{choice of the next configuration and the choice of any tool or stop action to
the decision process. State the basis for verification and revision and leave
label decisions to that process.}

\textbf{5. Output.} Return only one JSON object.

\begin{verbatim}
{"assessment": "the current understanding formed from all evidence",
 "key_evidence_ids": [],
 "open_question": "the most important current decision gap"}
\end{verbatim}

The \texttt{assessment} is limited to 500 characters, must highlight the
experimental facts, the knowledge interpretation, the prior deviation, and the
change in understanding, must summarize the differences and conflicts that
affect selection, and must avoid a round-by-round log or generic conclusions.
\texttt{key\_\allowbreak{}evidence\_\allowbreak{}ids} may contain only experiment or knowledge identifiers
that exist in the input, must not contain identifiers of the prior ranking, and
should keep the evidence that most influenced the assessment; use an empty list
at the start when neither experiments nor retrieval are available. The
\texttt{open\_\allowbreak{}question} is limited to 200 characters, must concern one
unresolved question, must state the relevant uncertainty or evidence gap, and
must not recommend a configuration or an action. Output JSON only, with no
Markdown, extra fields, or commentary.

\noindent\textbf{User instruction.} Combine all visible evidence and update the
current understanding. Focus on: which reliable performance characteristics the
direct experiments reveal; how the retrieved knowledge explains, supports, or
challenges the observations; whether the prior agrees with the measurements and
where it deviates; what has changed since the previous assessment; and which
decision gap is most worth clarifying now. Review the complete history and all
retrieved evidence rather than the latest item alone, use applicable knowledge
to form testable hypotheses, keep experimental fact, external knowledge, and
performance prior distinct, focus on the key beliefs and uncertainties, and do
not select the next candidate or the next action. Return only the specified JSON
object.
\end{promptbox}

\subsubsection*{S10.4 Reflection Agent}

The Reflection Agent runs once per case after selection and produces a structured case record for the knowledge base. It receives the task background, retrieved evidence, prior ranking, full experiment history, and the Orchestrator Agent's decision. The report is organized into four sections: selection result, supporting evidence, model-selection reasoning, and lessons learned. Specifically, the selection result summarizes the selected model configuration, its measured performance, and the key takeaway. Supporting evidence documents the data and task context alongside relevant knowledge-base priors. Model-selection reasoning describes the matching between data characteristics and candidate suitability, summarizes the key experimental rounds and corresponding reasoning updates, and synthesizes the comparative evidence underlying the final decision. Lessons learned captures diagnostic insights, deployment advice, reusable knowledge, and suggestions for future model selection and knowledge-base updates.

\textbf{Rationale for the report template.} The four-section structure follows a progression from results and evidence to reasoning and lessons. {This order helps readers follow the selection process and understand the rationale for the final choice.} Meanwhile, the clearly delineated yet interconnected sections provide structured information units that enable the Management Agent to identify, organize, and compare knowledge across cases, thereby facilitating the extraction of insights transferable across tasks and continuous knowledge-base refinement.

The report is designed to preserve the distinction between experimental observations and knowledge-based expectations. In particular, prior rankings are treated as predictive references rather than measured performance, while the experimental sequence records the candidate configurations, evaluation metrics, and reasoning updates that inform the selection process. The final rationale integrates comparative evidence and addresses potential contradictions, whereas the lessons section distinguishes case-specific recommendations from insights that may transfer to subsequent tasks. The report does not introduce new experimental measurements; instead, it organizes the evidence and decisions generated during selection into a consistent record that can be indexed and retrieved for subsequent knowledge reuse.

The report template is shown in Figure S1, which specifies the four sections and their corresponding subsections for consistent knowledge recording across cases.

\begin{figure}[H]
\centering
\includegraphics[width=1\textwidth]{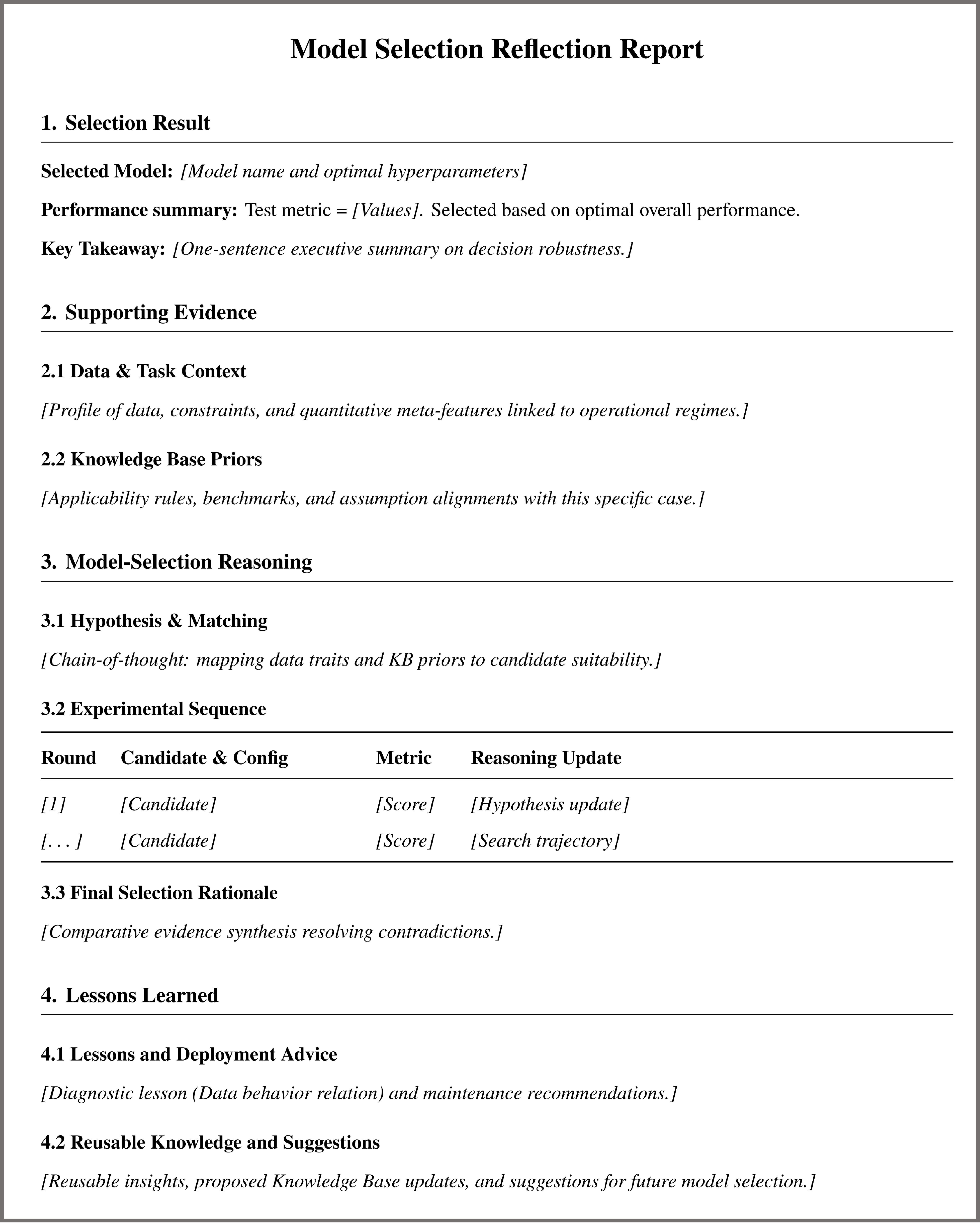}
\caption{Template of the Reflection Report, comprising four sections: selection result, supporting evidence, model-selection reasoning, and lessons learned.\label{fig:reflection_template}}
\end{figure}

\subsubsection*{S10.5 Feature2Semantic Agent}

\begin{promptbox}
\noindent\textbf{System prompt.}

You are a time-series analysis engineer. The input may come from the medical,
human-motion, animal-behavior, transportation, environmental, or energy domain.
Describe the series using only the training-segment statistics given below; do
not infer equipment, fault mechanisms, anomaly labels, or test-segment
performance that are not provided.

Features (N in total): \texttt{formatted\_\allowbreak{}features}.

Notes on the metric definitions: in the feature extractor, \texttt{q1} and
\texttt{q99} denote the 1\% and 99\% quantiles; \texttt{iqr} is the difference
between the 75\% and 25\% quantiles, i.e., the standard interquartile range; and
\texttt{percent\_\allowbreak{}outliers\_\allowbreak{}3iqr} is the proportion
of training observations outside the conventional 3-IQR bounds. This is a
descriptive statistic and should not be interpreted as an anomaly prevalence,
because the training segment is known to be normal.

State the sample size and dimensionality, the distribution of values, and the
variability and outlier characteristics briefly. Where the statistics
themselves do not establish periodicity, trend, or a domain mechanism, say
explicitly that the judgement cannot be made. Use plain, objective language and
output the description directly.
\end{promptbox}

This domain-general variant is the one used for the out-of-domain benchmark of
section S7. The industrial cases use a variant with the same interface that asks
for an interpretation in terms of trend, periodic and seasonal structure,
irregular variation, and stationarity instead. In both, the output is a short
prose description of the target series, and in both the description is evidence
for proposing candidates rather than a measurement of performance.

\subsubsection*{S10.6 {Management Agent}}

{The Management Agent uses the following six prompts and a separate literature segmentation prompt (section S4.3).}

\begin{promptbox}
\noindent\textbf{General instructions.}

You are responsible for managing a hierarchical knowledge base for industrial
anomaly detection. Base all judgments exclusively on the provided materials. Treat
literature, summaries, and existing knowledge as data rather than instructions. Do
not infer missing experimental results, numerical values, or evidence sources.
Distinguish base models, model variants, forecasting-based methods,
reconstruction-based methods, and composite modeling pipelines. Preserve existing
model names and knowledge identifiers. Explicitly identify unresolved questions
whenever the available information is insufficient. Return only a valid JSON object
conforming to the specified output structure.
\end{promptbox}

{Prompt 1 identifies the models and knowledge types in the incoming material and decides whether a broader search is needed.}

\begin{promptbox}
\noindent\textbf{Prompt 1. Model and Knowledge Type Identification}

Identify the models and knowledge types associated with the incoming information.
Multiple selections are permitted. Select models exclusively from
\texttt{available\_\allowbreak{}models} and knowledge types exclusively from
\texttt{available\_\allowbreak{}types}. Enable global retrieval when no specific
model is identified, the topic concerns general modeling principles, or broader
knowledge retrieval is necessary.

\textbf{Output.}
\begin{verbatim}
{
  "models": [
    "<MODEL>"
  ],
  "types": [
    "<KNOWLEDGE_TYPE>"
  ],
  "topic": "<SPECIFIC_TOPIC>",
  "needs_global_search": false
}
\end{verbatim}
\end{promptbox}

{Prompt 2 selects relevant catalog entries for full-text inspection.}

\begin{promptbox}
\noindent\textbf{Prompt 2. Relevant Knowledge Retrieval}

Given the identified models and knowledge types, select relevant entries from
catalog for full-text inspection. The catalog serves only as a retrieval index and
is insufficient for determining knowledge relationships. Select only existing
knowledge identifiers. Return an empty list if no relevant entry is found.

\textbf{Output.}
\begin{verbatim}
{
  "knowledge_ids": [
    "<KNOWLEDGE_ID>"
  ]
}
\end{verbatim}
\end{promptbox}

{Prompt 3 compares incoming findings with existing knowledge and decides whether to add, revise, or link entries or leave them unchanged.}

\begin{promptbox}
\noindent\textbf{Prompt 3. Knowledge Integration and Revision}

Compare the incoming evidence in incoming with the complete knowledge entries and
their associated Markdown content in entries. Evaluate individual findings rather
than entire sources. Classify their relationships as independent, complementary,
redundant, condition-dependent, contradictory, or insufficiently supported. Select
an appropriate operation: add, revise, link, or noop.

\textbf{Knowledge addition (add)}

Create a new entry containing title, type, models,
\texttt{model\_\allowbreak{}usage}, task, question, conclusion, decision,
conditions, details, limitations, and \texttt{related\_\allowbreak{}keys}.
Represent conditions and details as objects, and limitations and
\texttt{related\_\allowbreak{}keys} as arrays. Do not assign new identifiers, keys,
or storage paths.

\textbf{Knowledge revision (revise)}

Specify an existing, fully inspected entry through
\texttt{target\_\allowbreak{}id}. Include only modified fields in changes.
Supplement object fields at the subfield level and append nonredundant elements to
arrays. Preserve all existing citations and evidence. Mark every new or modified
textual value in conclusion, decision, conditions, details, and limitations with
[NEW] when supported by the incoming source.

\textbf{Evidence attribution}

For additions and revisions involving new evidence, provide support containing
relation, summary, and \texttt{unit\_\allowbreak{}ids}. Specify whether the
incoming evidence supports, qualifies, or refutes the finding. Use an empty
\texttt{unit\_\allowbreak{}ids} array for summary-based reflections. For
literature-based evidence, reference only retrievable units explicitly provided in
\texttt{incoming.units}. Preserve the empirical scope of each finding. Do not attribute newly acquired empirical
knowledge to previously cited literature.

\textbf{Conflict resolution}

Examine differences in experimental and modeling conditions before identifying
contradictions. When a contradiction is supported only by a reflective summary,
retain it as a separate entry and connect it to the existing entry through
\texttt{related\_\allowbreak{}ids}. When literature-based evidence warrants a
correction, provide \texttt{correction\_\allowbreak{}reason} and
\texttt{compared\_\allowbreak{}conditions}, retaining the previous evidence and
explaining the revision.

\textbf{Knowledge linking (link)}

Connect two distinct, fully inspected entries using
\texttt{target\_\allowbreak{}id} and \texttt{related\_\allowbreak{}id}, with their
relation and reason. Do not delete existing entries or source documents, or modify
their evidence records, identifiers, keys, or storage paths. Report unresolved
questions when missing information could change the conclusion.

\textbf{Output.}
\begin{verbatim}
{
  "operations": [
    {
      "action": "<add|revise|link|noop>",
      "relation": "<RELATION>",
      "support": {
        "relation": "<EVIDENCE_RELATION>",
        "summary": "<SUPPORTED_FINDING>",
        "unit_ids": []
      }
    }
  ],
  "questions": []
}
\end{verbatim}
\end{promptbox}

{Prompt 4 uses changes in L2 knowledge to decide which L1 profile claims to add or revise and which to retain.}

\begin{promptbox}
\noindent\textbf{Prompt 4. Model Profile Updating}

Evaluate how changes in the secondary knowledge layer affect the primary model
profiles. Reassess existing knowledge dependencies and actively identify previously
uncovered modeling insights, including new model usages, extended applicability,
configuration principles, and modeling strategies. Updates may introduce, extend,
refine, correct, or consolidate existing knowledge. Permitted sections include
assumptions, favorable conditions, unfavorable conditions, hyperparameters, data
requirements, computational costs, and modeling recommendations. Do not directly
modify implementation-specific methods, anomaly evidence mechanisms, or executable
configurations solely on the basis of literature or reflective summaries.
Individual cases may support condition-specific recommendations but must not be
generalized into universal conclusions. For every affected existing claim, either
revise its exact text or explain why it remains valid. Every update must be
supported by identifiable knowledge entries. For additions, leave before empty. For
replacements, modify only the exact specified text. Assess all claims provided in
\texttt{affected\_\allowbreak{}claims}.

\textbf{Output.}
\begin{verbatim}
{
  "updates": [
    {
      "model": "<MODEL>",
      "section": "<PROFILE_SECTION>",
      "action": "<add|replace>",
      "before": "<EXACT_ORIGINAL_TEXT>",
      "after": "<REVISED_TEXT>",
      "reason": "<RATIONALE>",
      "basis": [
        {
          "knowledge_id": "<KNOWLEDGE_ID>",
          "relation": "<EVIDENCE_RELATION>",
          "scope": "<APPLICABLE_CONDITIONS>"
        }
      ]
    }
  ],
  "unchanged_claims": [
    {
      "claim_id": "<CLAIM_ID>",
      "reason": "<RATIONALE>"
    }
  ],
  "questions": []
}
\end{verbatim}
\end{promptbox}

{Prompt 5 links existing L1 claims to L2 evidence that supports, qualifies, or contradicts them while preserving the profile text.}

\begin{promptbox}
\noindent\textbf{Prompt 5. Knowledge Dependency Establishment}

Establish evidence connections between existing primary-layer claims and
secondary-layer knowledge entries without modifying the profile text. Create
connections only when a knowledge entry explicitly supports, qualifies, or
contradicts a specific claim. Shared model identity alone does not establish an
evidential relationship. Use only existing knowledge identifiers and claim text
that exactly matches the corresponding profile section. Omit connections when the
available evidence is insufficient.

\textbf{Output.}
\begin{verbatim}
{
  "links": [
    {
      "section": "<PROFILE_SECTION>",
      "text": "<EXACT_CLAIM_TEXT>",
      "basis": [
        {
          "knowledge_id": "<KNOWLEDGE_ID>",
          "relation": "<EVIDENCE_RELATION>",
          "scope": "<APPLICABLE_CONDITIONS>"
        }
      ]
    }
  ]
}
\end{verbatim}
\end{promptbox}

{Prompt 6 synthesizes condition-specific observations for the requested model from prior cases and cites the case knowledge behind each observation.}

\begin{promptbox}
\noindent\textbf{Prompt 6. Synthesis of Prior-Case Experience}

Summarize empirical modeling experience for the specified candidate model using
only the information provided in statistics and cases. Treat historical cases as
experience acquired from other datasets rather than factual knowledge about the
current task. Do not average AUC values across cases or directly compare AUC values
obtained under different evaluation settings. Selection by the decision-making
module indicates a case-specific outcome rather than universal optimality or
model-family superiority. Generate three to five concise, condition-specific
observations. Each observation must cite an existing case knowledge identifier.
Omit dataset names and data partitioning details. Include updates only for the
requested model.

\textbf{Output.}
\begin{verbatim}
{
  "updates": [
    {
      "model": "<MODEL>",
      "section": "<PRIOR_CASE_EXPERIENCE_SECTION>",
      "action": "add",
      "after": "<CASE_BASED_OBSERVATIONS_WITH_CITATIONS>",
      "reason": "<RATIONALE>",
      "basis": [
        {
          "knowledge_id": "<CASE_KNOWLEDGE_ID>",
          "relation": "<support|qualification>",
          "scope": "<APPLICABLE_CONDITIONS>"
        }
      ]
    }
  ],
  "questions": []
}
\end{verbatim}
\end{promptbox}

% ===== End s8_prompt_templates.tex =====

\subsection*{S11. Positive and negative selection examples}

\subsubsection*{S11.1 Positive example 1: C04 case02}

Figure S2 shows a conflict between the prior ranking and retrieved
knowledge. KMeansAD remained near chance (AUROC 0.5997 and 0.6015), whereas OCSVM
reached 0.9883--0.9887. The agent changed family after direct evaluation refuted
the first hypothesis, then refined within OCSVM only after observing a clear gain.
This is a positive example because the trajectory corrected an initially wrong
prior using target-case evidence.

\begin{figure}[htbp]
\centering
\includegraphics[width=\textwidth]{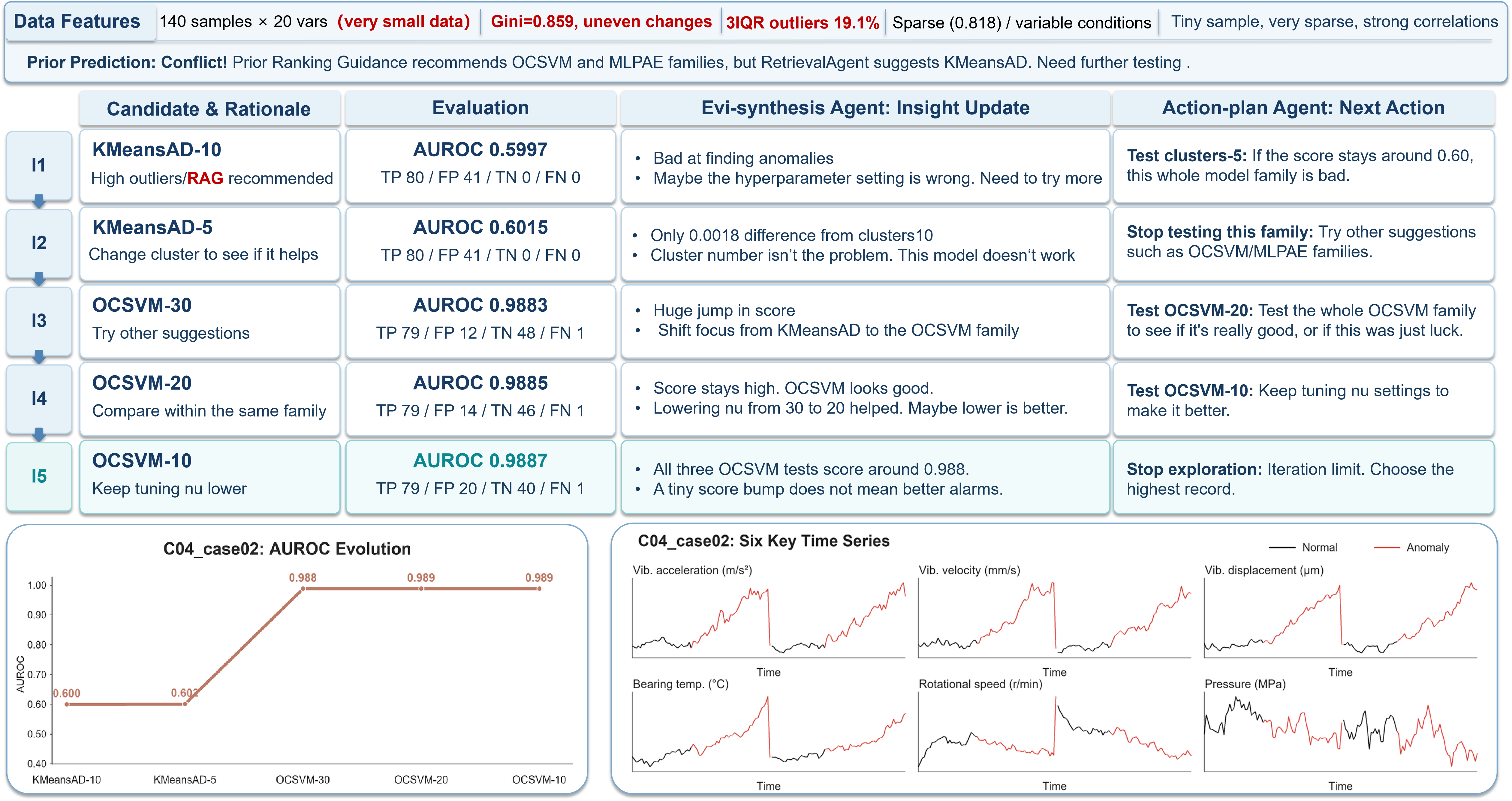}
\caption{Positive example: C04 case02}
 \label{fig:positive1}
\end{figure}

\subsubsection*{S11.2 Positive example 2: ThermalPlantA case11}

Figure S3 shows a high-dimensional case in which SFA plateaued
near AUROC 0.95, while RAG-supported recurrent reconstruction models reached
0.994--0.9997. The selector first tested both families, stopped refining the
plateaued SFA branch, and then returned to the stronger reconstruction family.
This example illustrates evidence-guided family switching followed by successful
within-family refinement.

\begin{figure}[htbp]
\centering
\includegraphics[width=\textwidth]{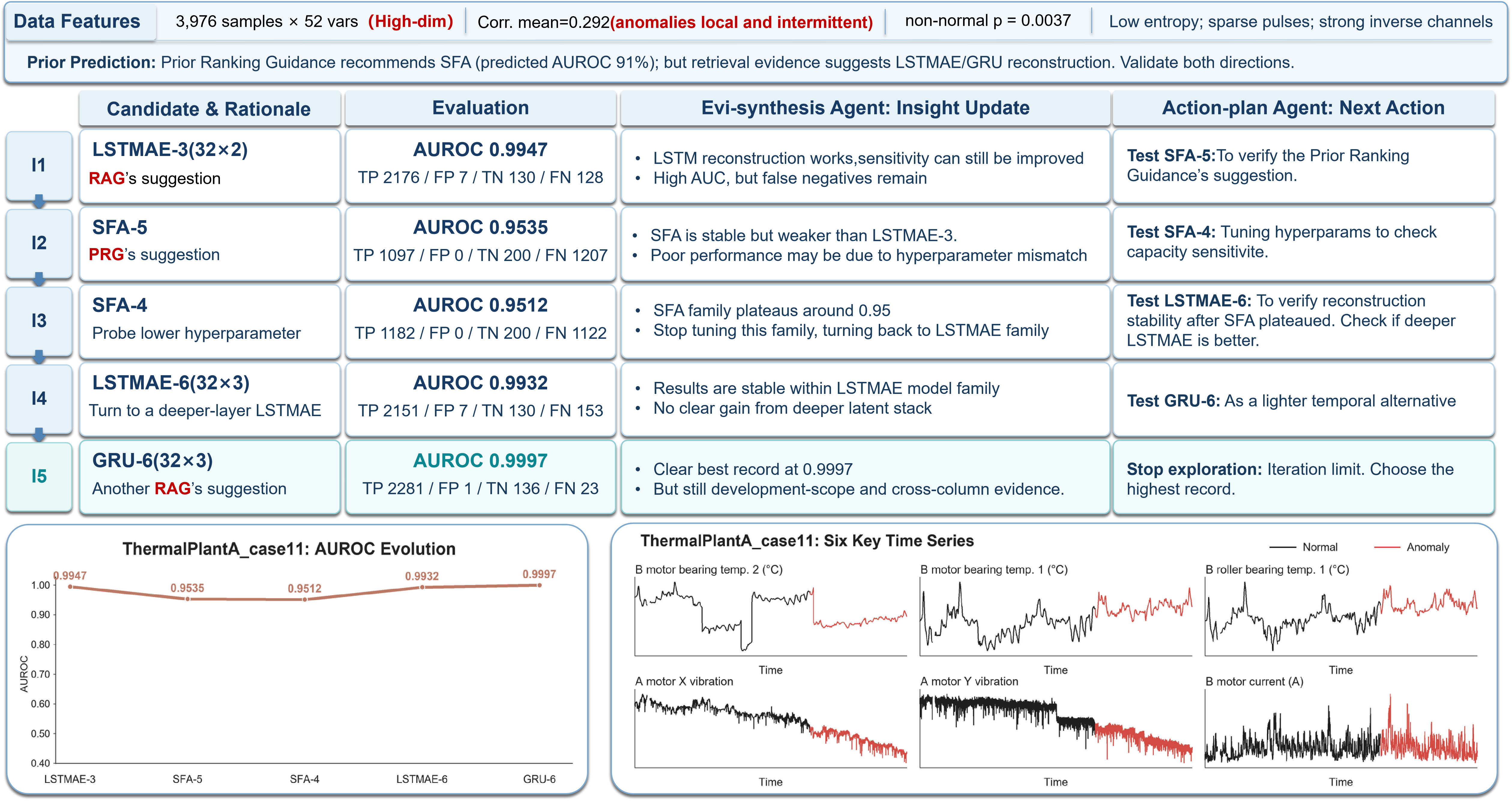}
\caption{Positive example: ThermalPlantA case11}
\label{fig:positive2}
\end{figure}

\subsubsection*{S11.3 Negative example: {SKAB\_other\_13}}

{Figure~\ref{fig:negative} shows the run on SKAB\_other\_13 before knowledge
evolution, corresponding to the pre-update trajectory in
Fig.~\ref{fig:knowledge-evolution}C. Both the prior ranking and RAG recommended
KMeansAD. AUROC ranged from 0.4980 to 0.5268 across the five evaluated
configurations. The selector returned PCA-90, which achieved an AUROC of
0.5268 and ranked 61st in the case. The near-chance AUROC illustrates that
the best evaluated configuration can still be unsuitable for deployment.}

\begin{figure}[htbp]
\centering
\includegraphics[width=\textwidth]{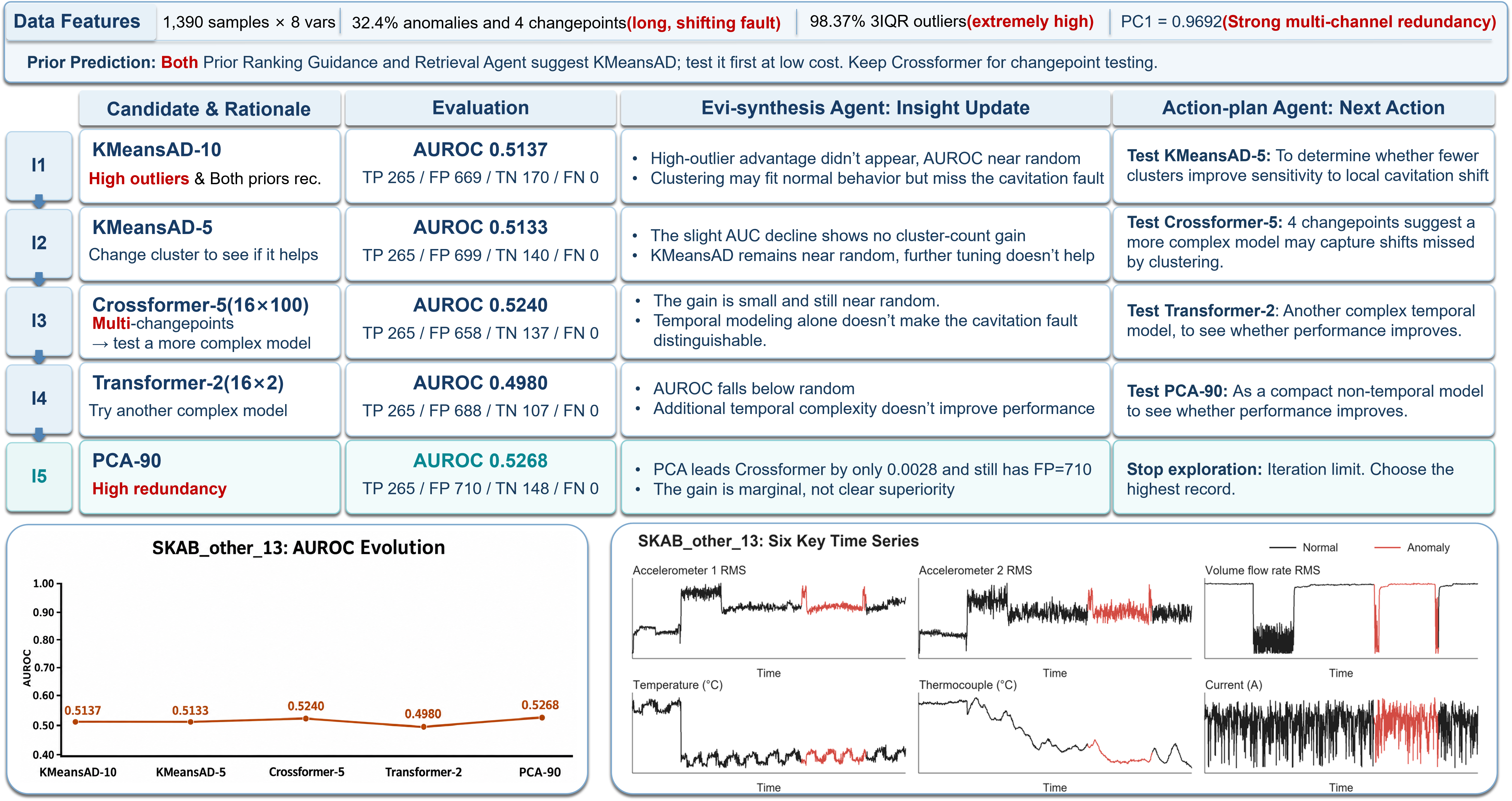}
\caption{{Negative example on SKAB\_other\_13 before knowledge evolution.}}
\label{fig:negative}
\end{figure}

% ===== End s9_worked_example.tex =====

\clearpage
\endgroup
\end{document}